\documentclass{article} 
\usepackage{iclr2027_conference,times}

\usepackage{amsmath,amsfonts,bm}

\def\eqref#1{equation~\ref{#1}}

\def\1{\bm{1}}

\DeclareMathAlphabet{\mathsfit}{\encodingdefault}{\sfdefault}{m}{sl}
\SetMathAlphabet{\mathsfit}{bold}{\encodingdefault}{\sfdefault}{bx}{n}

\DeclareMathOperator*{\argmin}{arg\,min}

\usepackage{hyperref}
\usepackage{url}

\usepackage{graphicx}
\usepackage[table]{xcolor}
\usepackage{subcaption}
\usepackage{cancel}
\usepackage{soul}
\sethlcolor{gray!15}
\usepackage{enumitem}
\usepackage{booktabs}
\usepackage{algorithm}
\usepackage{algpseudocode}
\usepackage{float}
\usepackage{wrapfig}
\usepackage{amsfonts, amsmath, amssymb, amsthm} 
\usepackage{dsfont}
\usepackage{multirow}
\usepackage{thmtools, thm-restate}
\newtheorem{theorem}{Theorem}
\newtheorem*{theorem*}{Theorem} 
\newtheorem*{assumption*}{Assumptions}
\newtheorem{proposition}{Proposition}
\newtheorem{lemma}{Lemma}
\newtheorem{remark}{Remark}
\newtheorem*{remark*}{Remark}
\newtheorem{definition}{Definition}

\newcommand{\diff}{\mathrm{d}}

\title{Diffusion Waltz: MCMC Posterior Sampling with Diffusion Priors in Three Steps}

\author{%
  So Takao, \quad Gregory David Bellchambers, \quad Daniel Owen-Lloyd, \quad Luke Ye, \\
  \textbf{Sanmitra Ghosh}\thanks{Joint senior authors.}, \quad 
  \textbf{Michalis Michaelides}\footnotemark[1] \\
  PhysicsX, London, UK \\
  \texttt{so.takao@physicsx.ai}
}

\iclrfinalcopy 
\begin{document}

\maketitle

\begin{abstract}
Pretrained diffusion models are powerful priors for inverse problems, but posterior sampling under nonlinear, and possibly non-differentiable, forward models remains challenging. We introduce \emph{diffusion waltz}, an MCMC method that uses SDEdit-style noising–denoising as a proposal, corrected via Metropolis–Hastings to sample exactly from the posterior. We show that this sampling mechanism strictly generalizes preconditioned Crank–Nicolson (pCN) to learned prior settings, and, like pCN, can sample from the posterior without ever evaluating the prior density. To accelerate convergence of data misfit, we further introduce \emph{conditional noising}, which injects observation information directly into the proposal while preserving exactness. Across a range of nonlinear inverse problems, with or without access to gradients, diffusion waltz matches or outperforms existing baselines in reconstruction accuracy and uncertainty calibration.
\end{abstract}

\section{Introduction}

Solving inverse problems is a central challenge across science and engineering, where the goal is to recover an unknown state $x_0$ from noisy, incomplete observations $y$. Such observations typically do not carry enough information to recover $x_0$ exactly, rendering the problem ill-posed. The Bayesian formulation of inverse problems resolves this by placing a prior $p_0(x_0)$ over the state and targeting the posterior \citep{stuart2010inverse}:
\begin{align}\label{eq:posterior}
    p(x_0 \mid y) \propto p(y \mid x_0) \, p_0(x_0).
\end{align}
A growing body of work seeks to use pretrained generative models as priors \citep{daras2024survey}, but posterior sampling remains elusive when the prior is accessible only through simulation, with no tractable density. Methods such as classifier and classifier-free guidance \citep{dhariwal2021diffusion, ho2022classifier} sample approximately from (\ref{eq:posterior}), although, they require additional training and cannot adapt to new forward models. Inference-time ``plug-and-play" guidance methods \citep{chung2022diffusion, song2023pseudoinverse, rozet2024learning, kim2025flowdps, zhang2025improving} adapt to new problems without retraining, but typically rely on approximations to the likelihood score, leading to biased posterior samples. For applications in computer vision, where many of these methods were devised, it suffices to achieve strong \emph{pointwise accuracy}; the Bayesian formulation exists merely to motivate method development, while actual evaluations are performed on pointwise metrics, such as PSNR, SSIM and LPIPS \citep{zhang2018unreasonable}\footnote{FID \citep{heusel2017gans}, another commonly used metric, is distributional. However, it measures the similarity between a cloud of ground truths and their reconstructions; not actually evaluating posterior accuracy.}. In contrast, scientific applications often demand accurate posterior estimation with well-calibrated uncertainties, requiring more careful consideration of these methods.
In addition, many of the plug-and-play methods require $\mathcal{A}$ to be differentiable, which may not be reasonable to assume for many realistic applications.

\begin{figure}[t]
    \centering
    \begin{subfigure}{0.55\textwidth}
        \centering
        \includegraphics[width=\linewidth]{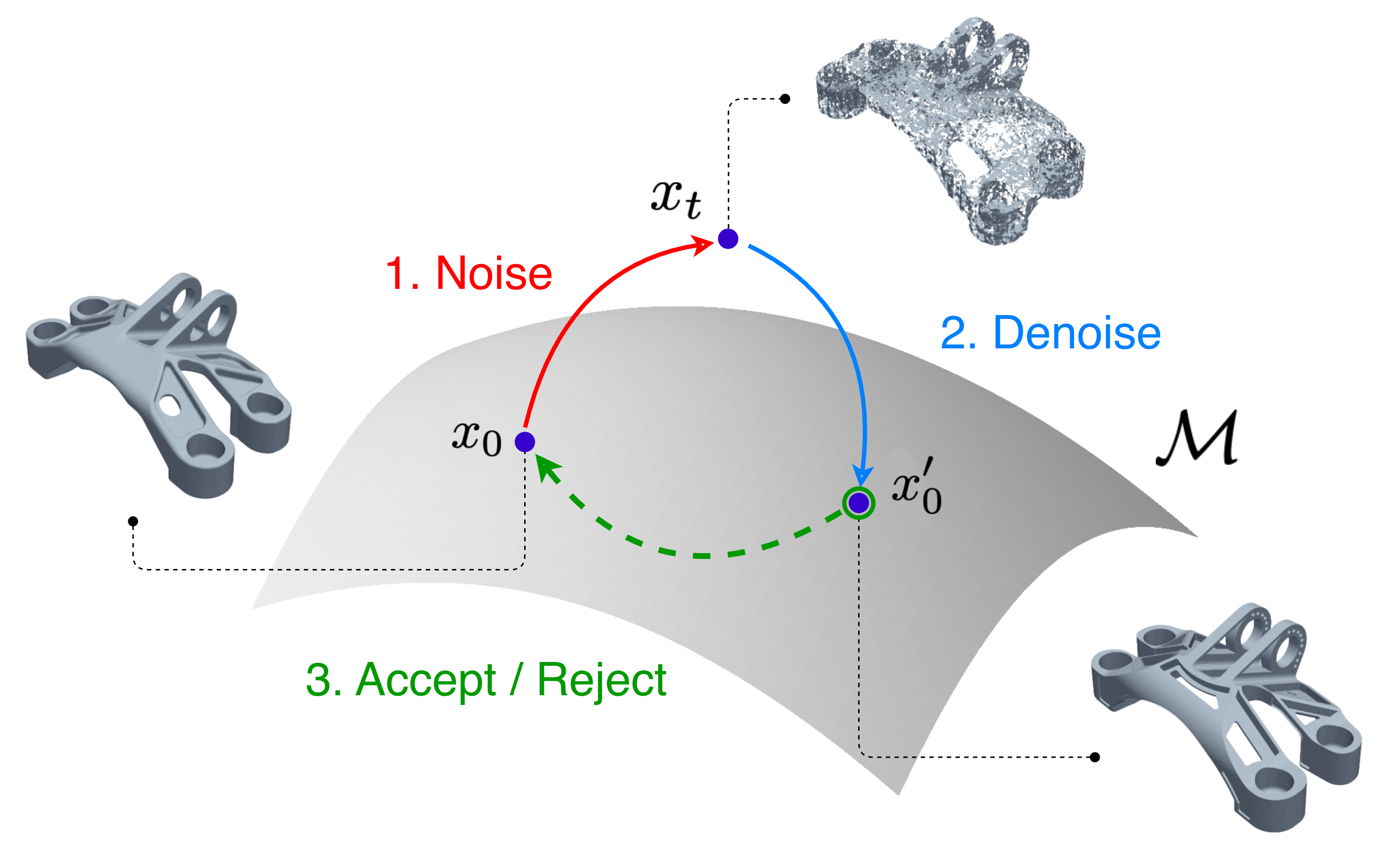}
        \caption{Diffusion waltz on 3D inverse design}
        \label{fig:waltz-illustration}
    \end{subfigure}
    \hfill
    \begin{subfigure}{0.4\textwidth}
        \centering
        \includegraphics[width=\linewidth]{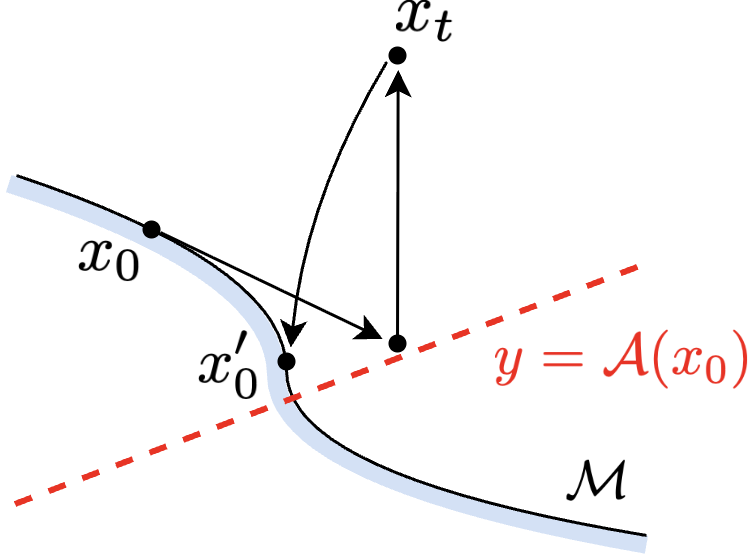}
        \caption{Conditional noising kernel}
        \label{fig:conditional-noising}
    \end{subfigure}
    \caption{\textbf{(a) Noise, Denoise, Correct.} Diffusion waltz proceeds by iterating over three steps: (i) adding noise to the current sample $x_0$, (ii) denoising to produce an on-manifold mutation $x_0'$ of $x_0$, (iii) a Metropolis-Hastings step to accept $x_0'$, or if rejected, start over from $x_0$ (green dashed arrow). \textbf{(b)} We can inject information about $y$ in the proposal by nudging $x_0$ towards the hyperplane $y = \mathcal{A}(x_0)$, pushing $x_0$ off-manifold, but subsequently projecting it back onto the manifold by noising/denoising.}
    \label{fig:combined}
\end{figure}

To address this, we propose {\bf Diffusion Waltz (DW)}, a three-step cycle to sample from (\ref{eq:posterior}) via Markov Chain Monte Carlo (MCMC), targeting the posterior exactly (in the asymptotic limit). Our proposal kernel $Q(x_0, x_0')$, inspired by SDEdit \citep{mengsdedit}, is constructed by (i) noising $x_0$ to an appropriate level $t<1$, then (ii) denoising back to $t=0$ to yield a new sample $x_0'$. This is followed by (iii) a Metropolis-Hastings (MH) accept/reject step, where the acceptance probability crucially does not depend on the prior density $p_0(x_0)$ (see Figure~\ref{fig:waltz-illustration}).
We prove that in the special case when $p_0(x_0)$ is Gaussian, this approach recovers exactly the preconditioned Crank-Nicolson (pCN) method \citep{cotter2013mcmc}, making DW a \emph{direct generalisation of pCN}. Moreover, we show a stability result, providing sufficient conditions when using an approximate denoiser retains this accuracy.
To further improve convergence of data misfit, we introduce \textbf{conditional noising}, a mechanism to inject information about $y$ into the proposal, such that the modified proposal yields an exact MH correction without involving the prior density (see Figure~\ref{fig:conditional-noising}). We propose two variants: a gradient-based variant that exploits gradients of the forward model, and a gradient-free variant that does not require them. This makes DW applicable to a broad range of scientific and engineering problems that demand accurate posterior sampling.
Altogether, our contributions are as follows.

\begin{enumerate}
    \item {\bf MCMC sampling of the posterior.} Diffusion waltz targets the posterior $p(x_0 \mid y)$ directly via MCMC with \emph{no ad hoc modifications}, e.g. DPS's likelihood score approximation that leads to the ``Jensen gap". At convergence, we obtain genuine samples from the posterior.
    \item {\bf Theoretical properties.} The basic variant of diffusion waltz includes the well-established pCN as a special case. Furthermore, under conditions for geometric ergodicity, the MCMC chain is robust to approximations, e.g., the SDE discretisation error.
    \item {\bf Conditional noising.} We introduce a new mechanism to inject information about $y$ in the proposal while retaining algorithmic soundness. We propose both a gradient-based and a gradient-free variant, permitting the use of non-differentiable forward models.
\end{enumerate}


\section{Background}
\paragraph{Bayesian inverse problems and MCMC.}
A Bayesian inverse problem (\cite{stuart2010inverse}) seeks to infer a distribution of plausible states $x_0$ from noisy measurements $y$ by computing the posterior (\ref{eq:posterior}). Except in very special cases, computing (\ref{eq:posterior}) is intractable. Thus, methods such as Markov Chain Monte Carlo (MCMC) \citep{hastings1970monte} are used to generate samples from the posterior to approximate it empirically. MCMC generates a Markov chain through a \emph{proposal kernel} $Q(x_0, x_0')$, i.e., a rule to propose a new sample $x_0'$ from $x_0$, and a \emph{Metropolis-Hastings (MH) correction} step that accepts $x_0'$ with probability $\alpha := \min\left\{1, \frac{p(y \mid x_0')Q(x_0, x_0')p_0(x_0)}{p(y \mid x_0)Q(x_0', x_0)p_0(x_0')}\right\}$, discarding it otherwise.

However, in many applications the prior density $p_0(x_0)$ cannot be evaluated, rendering the MH step intractable. In this case, a common strategy is to design $Q$ to be \emph{reversible} with respect to $p_0$, i.e., $p_0(x_0)Q(x_0, x_0') = p_0(x_0')Q(x_0', x_0)$, so that $\alpha$ reduces to a tractable likelihood ratio. This underlies preconditioned Crank-Nicolson (pCN) \cite{cotter2013mcmc}, which designs $Q$ to be reversible with respect to Gaussian $p_0$, enabling  MCMC on function space with Gaussian measure priors.


\paragraph{Stochastic interpolants for generative modelling.}
Let $p_0, p_1$ be two probability distributions, representing the data and reference distributions, respectively, and $\alpha_t, \beta_t$ be differentiable, monotonic functions satisfying $\alpha_0 = \beta_1 = 1$ and $\alpha_1 = \beta_0 = 0$, e.g., $\alpha_t = 1 - t$ and $\beta_t = t$. A {\em stochastic interpolant}~\citep{albergo2025stochastic} is defined as a stochastic process $x_t = \alpha_t x_0 + \beta_t x_1$, for $t \in [0, 1]$,
where $x_0 \sim p_0$ and $x_1 \sim p_1$. Then, by \cite[Corollary 18]{albergo2025stochastic}, for any non-negative $\{\sigma_t\}_{t \in [0,1]}$, we have that the SDE 
\begin{align}\label{eq:backward-sde-0}
    \mathrm{d} x'_t = \left(b(t, x'_t) - \frac{\sigma_t^2}{2} s(t, x'_t)\right) \mathrm{d} t + \sigma_t \mathrm{d}W_t,
\end{align}
solved backwards in time from $x'_1 \sim p_1$ shares the same marginal law $p_t(x_t)$ as the stochastic interpolant, i.e., $\mathrm{Law}(x_t) = \mathrm{Law}(x'_t)$ for all $t \in [0,1]$. Thus, (\ref{eq:backward-sde-0}) can be used as a generative model to sample data $x_0' \sim p_0$. Here, $b(t, x) := \mathbb{E}[\dot{x}_t | x_t=x]$ is the \emph{drift} and $s(t, x) := \nabla \log p_t(x)$ is the \emph{score function} of the interpolant; while these do not generally admit closed-form expressions, they can be estimated with neural networks using flow matching ($b_\theta \approx b$)~\citep{lipman2022flow} and score matching ($s_\theta \approx s$)~\citep{song2020score}, respectively (see Appendix~\ref{app:stochastic-interpolants}). In the standard case when the reference $p_1$ is Gaussian, the score $s$ can be expressed explicitly in terms of $b$, and vice versa (see Appendix~\ref{app:three-sides}), thus we only need to estimate one of these to be able to use (\ref{eq:backward-sde-0}).

\section{Method}

We now present our method {\em diffusion waltz} to sample from the posterior (\ref{eq:posterior}), when we have access to an interpolant-based generative model that transports a given reference $p_1$ to $p_0$. In general, we consider stochastic interpolants on a separable Hilbert space $\mathcal{H}$, to include learned priors over function spaces (see \cite{yu2026stochastic} for a formalisation). For ease of presentation, we adopt a shared notational convention for measures and densities.

\subsection{Random walk diffusion waltz}
We first describe the basic variant of diffusion waltz, which we refer to as \emph{Random Walk Metropolis Hastings (RWMH) waltz}. This proceeds as follows:
for a fixed $t \in (0, 1)$ and an initial sample $x_0 \sim p_0$, we cycle through three steps (Algorithm~\ref{alg:random-walk-waltz}):
\begin{enumerate}
    \item Add noise to $x_0$ via the interpolant $x_t = \alpha_t x_0 + \beta_t x_1$, where $x_1 \sim p_1$.
    \item Denoise $x_t$ to generate a new sample $x_0' \sim p(x_0 \mid x_t)$.
    \item Accept $x_0'$ with probability $\alpha(x_0, x_0') := \min\Big\{1, \,\frac{p(y \mid x_0')}{p(y \mid x_0)}\Big\}$. If accepted, set $x_0 \leftarrow x_0'$.
\end{enumerate}
The first two steps --- perturbing $x_0$ via noising/denoising to produce a new sample $x_0'$ that remains close to it on the data manifold --- is a common strategy in image editing, known as SDEdit \citep{mengsdedit}. Here we repurpose this idea to define a proposal kernel $Q(x_0, x_0')$ for MCMC, allowing random walk-like exploration of the data manifold. The third step is a Metropolis–Hastings (MH) correction, which guarantees that the resulting Markov chain converges to the posterior (\ref{eq:posterior}) as the number of iterations grows. Under some assumptions, we can show that this chain is geometrically ergodic and targets the posterior exactly (see Proposition~\ref{prop:waltz-is-geo-ergodic} in Appendix \ref{app:perturbation-theory}).

\vspace{-5pt}

\paragraph{Diffusion waltz generalises pCN.} Crucially, we find that the acceptance probability in step 3 of RWMH waltz depends {\em only} on the likelihood. Hence, we never have to evaluate the prior density $p_0$, which is either intractable, or non-existent (e.g. in the functional setting). Similar to pCN, this follows from a reversibility argument with respect to the prior, i.e., $p_0(x_0) Q(x_0, x_0') = p_0(x_0') Q(x_0', x_0)$, cancelling the prior terms in the acceptance ratio (see Appendix \ref{app:rwmh-acceptance}). In fact, we may even go further and claim that RWMH waltz is not only similar in spirit but {\em directly generalises pCN}, as we show in the next result.

\begin{restatable}{theorem}{pcniswaltz}
\label{thm:pcn-is-waltz}
  Let $\mathcal{C}$ be a positive-definite, self-adjoint, trace-class operator on a separable Hilbert space $\mathcal{H}$. Then, for any choice of $\alpha_t$ and $\beta_t$ satisfying the usual conditions for stochastic interpolants, RWMH waltz for the mirror interpolant $p_0 = p_1 = \mathcal{N}(0, \mathcal{C})$ is identical to pCN.
\end{restatable}
\begin{proof}
    Computing the proposal kernel $Q(x_0, x_0') = \int p(x_0' \mid x_t) p(\diff x_t \mid x_0)$ in closed form recovers exactly the pCN proposal.
    See Appendix \ref{app:pcn-is-waltz} for explicit computations.
\end{proof}

This result shows that we may understand RWMH waltz as a natural extension of pCN, where the fixed Gaussian is replaced by a data-driven prior. This is a key advantage when the true prior deviates strongly from Gaussianity, yet samples are available for learning.

\vspace{-5pt}

\paragraph{Choice of the denoiser.}
Step 2 in diffusion waltz requires sampling from a denoising kernel $p(x_0 \mid x_t) \propto p(x_t \mid x_0) \, p_0(x_0)$. While the forward noising process $p(x_t \mid x_0)$ is straightforward to implement, denoising requires care: the SDE (\ref{eq:backward-sde-0}) only guarantees to match the marginal laws $p_t(x_t)$ of the stochastic interpolant, but not necessarily the conditional laws $p(x_s \mid x_t)$. Fortunately, there exists a choice of the diffusion coefficient $\sigma_t$ that ensures correct sampling from $p(x_0 \mid x_t)$, as shown in \cite[Corollary C.1]{potaptchik2026meta}, paraphrased below.
\begin{proposition}[\cite{potaptchik2026meta}]
\label{prop:choice-of-diffusion}
    Choose $\sigma_t$ in \eqref{eq:backward-sde-0} such that
    \begin{align}\label{eq:memoryless}
        \frac{\sigma_t^2}{2} =\frac{\beta_t (\alpha_t \dot{\beta}_t - \dot{\alpha}_t \beta_t)}{\alpha_t}, \quad t \in (0, 1).
    \end{align}
    Then the terminal law of the reverse-time SDE (\eqref{eq:backward-sde-0}) integrated backwards from time $t$ to $0$ from initial condition $x_t$, is equivalent to the conditional law $p(x_0 \mid x_t)$ of the interpolant.
\end{proposition}

Thus, within the family of SDEs (\ref{eq:backward-sde-0}), only one ensures correct conditional sampling $p(x_0 \mid x_t)$, required for diffusion waltz.
The property (\ref{eq:memoryless}) is also known as {\em memoryless} \citep{domingo2025adjoint}, and includes standard diffusion denoisers such as DDPM \citep{ho2020denoising}, while excluding methods such as DDIM \citep{song2020denoising}, or the flow matching ODE, obtained by taking $\sigma_t \equiv 0$ in (\ref{eq:backward-sde-0}). We may also employ GLASS flow ODE \citep{holderrieth2025glass} or {\em stochastic flow maps} \citep{potaptchik2026meta, holderrieth2026diamond, mccallum2026strong, pan2026maps} during denoising, which learns to directly sample from the posterior $p(x_0 \mid x_t)$. In particular, the latter can denoise in a single step, dramatically reducing the number of function evaluations.

\vspace{-5pt}

\paragraph{Stability of RWMH waltz.} In principle, RWMH waltz samples exactly from the posterior (\ref{eq:posterior}). However in practice, implementing this requires various approximations. These include (i) neural network approximations to the drift and/or score in the generative SDE (\eqref{eq:backward-sde-0}), leading to an approximate prior $p_\theta(x_0) \approx p_0(x_0)$; (ii) approximations to the denoising kernel $q_\theta(x_0 \mid x_t) \approx p(x_0 \mid x_t)$ due to numerical discretisation of the SDE (\ref{eq:backward-sde-0}), or the neural network used in stochastic flow maps; (iii) approximations to the likelihood $p(y \mid x)$, e.g., the forward model is given by a PDE solver, which we solve numerically, or use a neural network surrogate. The following establishes a stability result for RWMH waltz under approximations (i) and (ii), denoting by $P^n_{\mathrm{true}}$, $P^n_\theta$ the laws of the true and approximate diffusion waltz Markov chains at step $n$, respectively.

\begin{theorem}[Informal]
\label{thm:perturbation-theory}
  Consider the Euclidean setting $\mathcal{H} = \mathbb{R}^d$ and define $V(x) := 1 + \|x\|^2$. Then, under assumptions (A1)--(A5) in Appendix~\ref{app:perturbation-theory}, required for geometric ergodicity, and provided the denoiser error is sufficiently small, there exist positive constants $C, \kappa, \gamma <\infty$ and $\rho < 1$, such that
  \begin{align}
      \|P^n_{\mathrm{true}} - P^n_\theta\|_V \leq C \left(\rho^n\|p_0 - p_\theta\|_V + (1-\rho^n) \frac{\gamma \kappa}{1-\rho}\right),
  \end{align}
  for any $n \in \mathbb{N}$, where $\|\cdot\|_V$ is the $V$-weighted total variation norm.
  Moreover, $\gamma$ is small if the denoiser error $\|p(\cdot \mid x_t) - q_\theta(\cdot \mid x_t)\|_{\mathrm{tv}}$ is small; here $\|\cdot\|_{\mathrm{tv}}$ is the standard total variation norm.
\end{theorem}
\begin{proof}
    See Appendix~\ref{app:perturbation-theory} for a more precise statement of the result and the full proof.
\end{proof}

Of the three error sources, the SDE discretisation error (ii) can, in principle, be corrected exactly by combining predictor–corrector-style sampling with further MH corrections \citep{lam2026metropolis}. In practice, however, this is usually unnecessary to obtain satisfactory results. Regarding the likelihood error (iii), this is a standard setting considered in {\em approximate MCMC} and one can deduce $V$-norm error bounds to likelihood perturbations, e.g., from \cite[Corollary 4.2]{rudolf2018perturbation}.

\begin{figure}[t]
\centering
\begin{minipage}[t]{0.46\textwidth}
\begin{algorithm}[H]
\caption{\small Diffusion waltz (random walk)}
\begin{algorithmic}[1]
\small
    \State Add noise $x_t \sim p(x_t \mid x_0)$ via interpolant
    \State Denoise $x_0' \sim p(x_0 \mid x_t)$
    \State Accept $x_0'$ with probability
    \Statex \qquad\qquad $\alpha = \min\left\{1, \dfrac{p(y \mid x_0')}{p(y \mid x_0)}\right\}$
    \Statex (Set $x_0 \leftarrow x_0'$ if accepted, else keep $x_0$)
\end{algorithmic}
\label{alg:random-walk-waltz}
\label{alg:rwmh-waltz}
\end{algorithm}
\end{minipage}
\hfill
\begin{minipage}[t]{0.52\textwidth}
\begin{algorithm}[H]
\caption{\small Diffusion waltz (conditional noising)}
\begin{algorithmic}[1]
\small
    \State Propose $x_t \sim q(x_t \mid x_0, y)$ for a chosen kernel $q$
    \State Denoise $x_0' \sim p(x_0 \mid x_t)$
    \State Accept $(x_t, x_0')$ with probability
    \Statex $\alpha = \min\left\{1, \dfrac{p(y \mid x_0')\,q(x_t \mid x_0', y)\,p(x_t \mid x_0)}{p(y \mid x_0)\,q(x_t \mid x_0, y)\,p(x_t \mid x_0')}\right\}$
    \Statex (Set $x_0 \leftarrow x_0'$ if accepted, else keep $x_0$)
\end{algorithmic}
\label{alg:conditional-noising-waltz}
\end{algorithm}
\end{minipage}
\end{figure}

\subsection{Diffusion waltz with conditional noising}

The RWMH diffusion waltz proposed above targets the posterior (\ref{eq:posterior}) exactly and is moreover stable to various approximations incurred during implementation. However, since its proposal $Q(x_0, x_0')$ only explores randomly around the current point $x_0$, it can be prone to low acceptance rates. To address this, we propose a novel extension that takes observation information into account during the proposal, which we refer to as {\em conditional noising waltz}. This guides chains toward high likelihood regions during the proposal, akin to MALA \citep{roberts1996exponential}.

In its most general form, the noising step of RWMH waltz (step 1 in Algorithm~\ref{alg:random-walk-waltz}) is replaced by $x_t \sim q(x_t \mid x_0, y)$ in conditional noising waltz, where $q$ is a noising kernel that is designed to depend on the observation $y$; the denoising step remains unchanged. The resulting Metropolis-Hastings acceptance probability can then be computed as (see Appendix~\ref{app:cn-waltz-acceptance} for the derivation)
\begin{align}\label{eq:cn-acc-prob}
\alpha = \min\left\{1, \dfrac{p(y \mid x_0')\,q(x_t \mid x_0', y)\,p(x_t \mid x_0)}{p(y \mid x_0)\,q(x_t \mid x_0, y)\,p(x_t \mid x_0')}\right\}
\end{align}
Remarkably, this acceptance probability still does not require evaluating the prior density $p_0$, making the method fully tractable as long as the noising kernel $q$ can be evaluated. We summarise the three steps of conditional noising diffusion waltz in Algorithm~\ref{alg:conditional-noising-waltz}.

Below, we provide two instances of the conditional noising kernel $q$: one that requires gradients of the forward model and one that is gradient-free. We assume that the likelihood takes the form $p(y \mid x) = \mathcal{N}(y \mid \mathcal{A}(x), \sigma_y^2 I)$, for some forward model $\mathcal{A} : \mathcal{H} \rightarrow \mathbb{R}^{d_y}$.

\paragraph{Gradient-based conditional noising.}
Suppose we have an update rule $x_{n+1} = x_n + g(x_n, y; h)$, for some step size $h > 0$ and descent direction $g(\cdot)$, that minimises the data misfit $\frac{1}{2}\|y - \mathcal{A}(x)\|^2 \propto -\log p(y \mid x)$. We consider a conditional noising kernel $x_t \sim q(x_t \mid x_0, y)$, given by
\begin{align}
x_t &= \alpha_t \big(x_0 + g(x_0, y; h)\big)+ \beta_t x_1, \quad x_1 \sim p_1,
\end{align}
which applies a single step of said learning rule, followed by noising via the interpolant. Combined with denoising and MH correction, we may understand the full conditional waltz procedure as cycling through (i) minimising the data misfit by taking a single gradient update on $x_0$, which may initially push it off the data manifold, (ii) applying an SDEdit loop (noise/denoise) to project it back onto the data manifold, and (iii) an MH step to ensure exactness (see Figure~\ref{fig:conditional-noising} for an illustration).

For the descent direction $g$, a practical choice is Levenberg-Marquardt (LM) \citep{hanke1997regularizing}:
\begin{align}\label{eq:levenberg-marquardt}
    g(x, y; h) = J_x^\top \left(J_xJ_x^\top + h^{-1}\sigma_y^2I\right)^{-1} (y - \mathcal{A}(x)),
\end{align}
where $J_x := D\mathcal{A}(x)$ is the Jacobian of the forward model. The cost of computing (\ref{eq:levenberg-marquardt}) directly is $\mathcal{O}(d_y^3 + d_xd_y^2)$, which is feasible for small enough observation dimension $d_y$. 
For large observation dimensions $d_y$, we may employ conjugate gradient to compute (\ref{eq:levenberg-marquardt}), which is possible provided access to both \texttt{jvp} ($J_x v$) and \texttt{vjp} ($v^\top J_x$) to evaluate $\left(J_xJ_x^\top + h^{-1}\sigma_y^2I\right)v$.
We note that, in contrast to common guidance methods such as diffusion posterior sampling (DPS) \citep{chung2022diffusion}, conditional noising waltz applies gradients directly at the level of clean data $x_0$ instead of on partially noised data $x_t$, avoiding the need to estimate $x_0$ from $x_t$, for example via Tweedie's formula.

\paragraph{Ensemble Kalman conditional noising.}
When gradients of $\mathcal{A}$ are not available, we can approximate the LM update (\ref{eq:levenberg-marquardt}) using statistical linearisation, defining our \emph{ensemble Kalman conditional noising (EKCN)} kernel. Precisely, we consider running $J$ chains $\{x_0^{(j)}\}_{j=1}^J$ in parallel, each initialised from an unconditional sample of $p_0$, and updated according to the conditional noising rule
\begin{align}
x_t^{(j)} &= \alpha_t \left(x_0^{(j)} +K(h) \big(y - \mathcal{A}(x_0^{(j)})\big)\right)+ \beta_t x_1^{(j)}, \quad x_1^{(j)} \stackrel{\mathrm{i.i.d.}}{\sim} p_1,
\end{align}
for $j=1, \ldots, J$. Here, $K(h) := C^{xy}(C^{yy} + h^{-1} \sigma_y^2I)^{-1}$ is the {\em Kalman gain}, where $C^{xy}$ is the empirical cross-covariance between variables $x_0$ and $\mathcal{A}(x_0)$, and $C^{yy}$ is the covariance of $\mathcal{A}(x_0)$ \citep{sanz2023inverse}. We may also invoke the push-through identity to reduce the cost of computing $K(h)v$ for $v \in \mathbb{R}^{d_y}$ from $\mathcal{O}(d_y^3 + d_xd_y^2)$ to $\mathcal{O}(J^3 + J^2 d_y + J d_x)$, making the computation tractable even when the observation dimension is large, provided $J \ll d_y$ (see Appendix~\ref{app:ekcn-kernel}). Strictly speaking, since $K(h)$ is computed using the full ensemble, the chains become dependent on one another, so we no longer preserve exact reversibility. This makes conditional noising waltz with this kernel inexact. Empirically, however, we find that it yields strong results, significantly accelerating convergence of chains to high likelihood regions compared to RWMH waltz and ultimately achieving better performance despite RWMH waltz's exactness guarantees.

\begin{remark}[Adaptive MCMC]
Following \cite{andrieu2008tutorial}, we find that adaptively tuning the hyperparameters $t, h$ instead of fixing them improves the performance of MCMC, especially for conditional noising waltz. We defer the details of our adaptive tuning strategy to Appendix~\ref{app:adaptive-tuning}.
\end{remark}

\section{Related works}
\paragraph{SDEdit proposals for MCMC.}
We note that the RWMH waltz proposal (Algorithm~\ref{alg:random-walk-waltz}) was arrived at independently in two concurrent works \citep{kang2026sampling, phunyaphibarn2026reward}. \citet{kang2026sampling} studies the ergodic properties of the Markov chain generated by the SDEdit-style proposal $Q(x_0, x_0')$; while the possibility of applying this proposal to MCMC is mentioned, it is not the core focus of the work. \cite{phunyaphibarn2026reward} is closer in spirit to ours, applying RWMH waltz to achieve reward alignment with discrete diffusion models. However, neither work explores mechanisms for injecting observation information into the proposal, establishes the concrete connection to pCN, nor provides a stability analysis justifying the use of an approximate denoising kernel. To our knowledge, the conditional noising mechanism is new, and makes the algorithm competitive in a wide range of inverse problems in science and engineering; we demonstrate this by benchmarking against competing methods in Section \ref{sec:experiments}.

\paragraph{Guidance-based posterior samplers.} A common class of posterior sampling methods that are based on classifier guidance~\citep{dhariwal2021diffusion} seeks to sample from $p(x_0 \mid y)$ by steering the denoising process via a likelihood score: at denoising step $t \in [0, 1]$, the score in the denoising SDE is modified as $s(t, x_t) \mapsto s(t, x_t) + \nabla_{x_t} \log \mathbb{E}_{x_0 \mid x_t}[p(y \mid x_0)]$. A challenge with this approach is that the guidance term $\nabla_{x_t} \log \mathbb{E}_{x_0 \mid x_t}[p(y \mid x_0)]$ is intractable, requiring approximations. For example, DPS~\citep{chung2022diffusion} approximates this as $\lambda_t \nabla_{x_t} \log p(y \mid \mathbb{E}[x_0 \mid x_t])$, for some tunable guidance strength $\lambda_t$. This necessarily introduces an irreducible bias to the sampling process (the ``Jensen gap"), thus undermining confidence in the accuracy of the posterior samples. While $\Pi$-GDM~\citep{song2023pseudoinverse} and MMPS~\citep{rozet2024learning} improve over DPS by matching moments up to second order, fundamentally, they face the same issues as DPS. In contrast, diffusion waltz targets the posterior $p(x_0 \mid y)$ directly without modifications, aside from controllable errors arising from denoiser approximations.

\paragraph{Iterative ``conditional denoising" methods.} 
Posterior sampling methods that employ SDEdit-style renoising/denoising have been considered in prior works such as DAPS~\citep{zhang2025improving}, RePS~\citep{ahmed2025solving} and Flower~\citep{pourya2026flower}. These methods may be understood as instances of ``conditional denoising" waltz, whereby information about $y$ is injected during the {\em denoising leg} of the SDEdit proposal in diffusion waltz. That is, they iterate over (i) $x_t \sim p(x_t \mid x_0)$, (ii) denoise conditionally $x_0' \sim p(x_0 \mid x_t, y)$, and (iii) accept $x_0'$ unconditionally. A challenge with this approach is that sampling from $p(x_0 \mid x_t, y)$ in step 2 requires heuristic approximations, e.g., DAPS uses an unadjusted Langevin algorithm targeting this kernel, and RePS uses MAP estimation. These sampling biases can compound, making errors prevalent, especially for PDE inverse problems. Our proposed conditional noising waltz fixes this by shifting observation conditioning to the noising leg of SDEdit, although it pays the price of requiring an extra MH step. We refer the reader to
Appendix~\ref{app:conditional-denoising} for more details on the distinctions between conditional noising and denoising waltz.

\paragraph{Asymptotically exact methods (SMC, Split-Gibbs, etc.).}

Various existing works have also drawn from MCMC to propose diffusion posterior samplers with asymptotic guarantees: TDS \citep{wu2023practical}, MCGDiff \citep{cardoso2024monte} and FK Steering \citep{singhal2025general} use sequential Monte Carlo (SMC) during the denoising process. While these are asymptotically exact in principle, they also inherit the curse-of-dimensionality of SMC, making them prone to collapsed samples. Methods based on split-Gibbs sampling \citep{coeurdoux2024plug, wu2024principled, zheng2025blade} overcome this issue, although the use of a Langevin sampler in the inner loop may lead to numerical instability, similar to DAPS, especially as the forward model is evaluated on noised samples. Moreover, these methods iteratively sample from a ``noised" posterior, which stops at a finite floor, never truly reaching the posterior. ESS-Flow \citep{kalaivanan2025ess} on the other hand, exploits Gaussianity to sample from the source-space posterior. However, it is non-trivial to incorporate gradients into this approach, and it requires many forward model evaluations during the shrinkage step, leading to higher cost. Diffusion waltz serves as a complementary approach that applies where these methods struggle or do not apply.

\section{Experiments}\label{sec:experiments}

\paragraph{Posterior accuracy.}
\begin{wrapfigure}[15]{r}{0.33\textwidth}
    \centering
    \includegraphics[width=\linewidth]{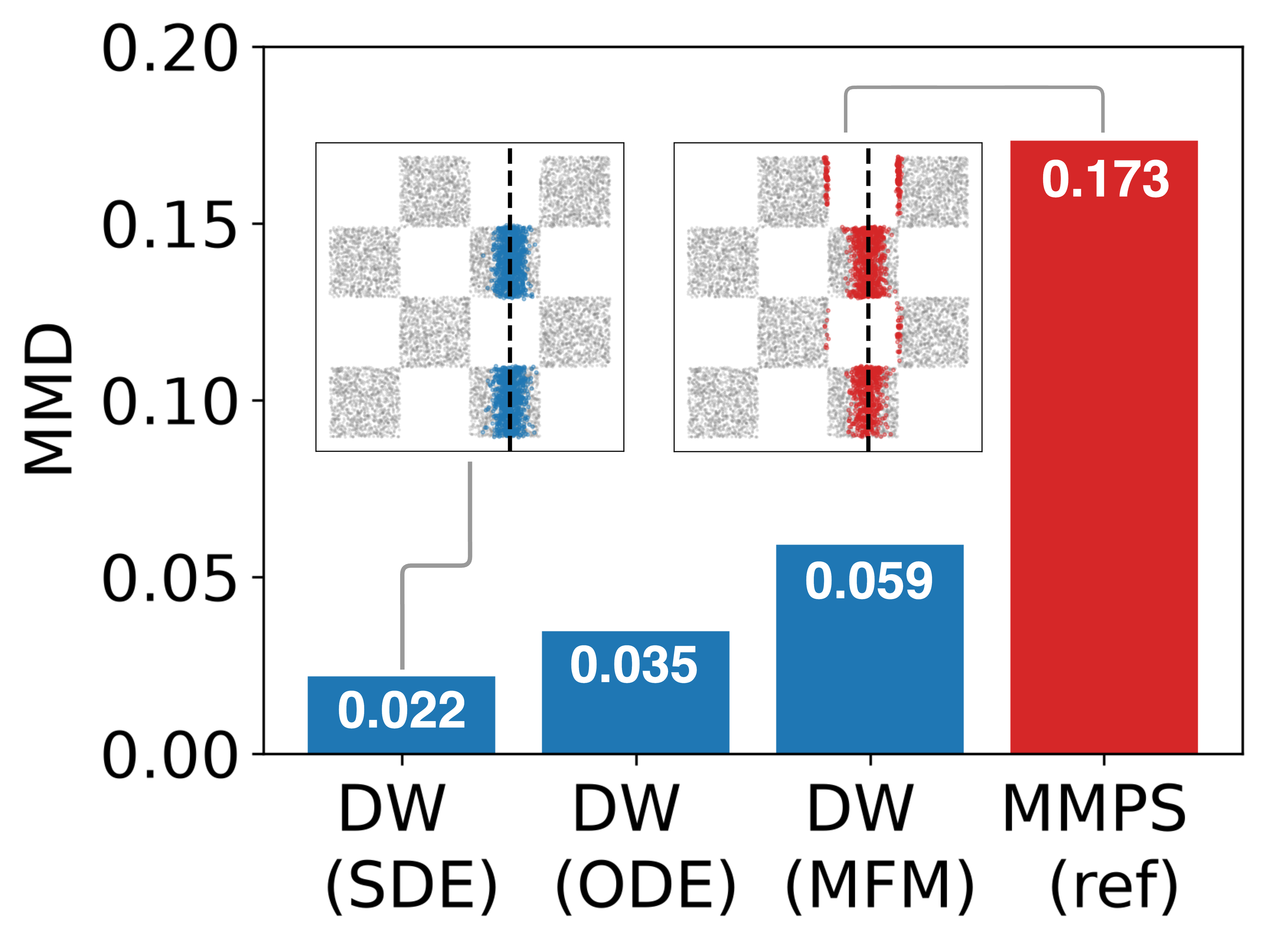}
    \caption{MMD comparisons of DW and MMPS on the checkerboard inverse problem.}
    \label{fig:checkerboard-comparisons}
\end{wrapfigure}

To test RWMH diffusion waltz (DW)'s ability to sample from the posterior accurately, we consider the checkerboard inverse problem in \cite{mammadov2026variational}; a $4 \times 4$ checkerboard pattern serves as the prior and the likelihood is given by observing the $x$-coordinate with additive Gaussian noise. We consider a ground truth posterior via rejection sampling and evaluate posterior sampling performance using maximum mean discrepancies (MMD) \citep{gretton2012kernel} against it. To isolate the performance of the method itself, we use a ``true" drift $b(t, x) := \mathbb{E}[\dot{x}_t | x_t=x]$, computed via Monte-Carlo (see Appendix \ref{app:checkerboard} for details).
For the denoising step, we consider (a) an SDE denoiser in Proposition~\ref{prop:choice-of-diffusion}, (b) an ODE denoiser, and (c) a single-step denoiser learned via meta flow map (MFM, \cite{potaptchik2026meta}).
We additionally include MMPS \citep{rozet2024learning} as a reference baseline.

Figure \ref{fig:checkerboard-comparisons} shows MMD against the ground truth posterior. All DW variants outperform MMPS by a large margin: visually, we see that a small but non-negligible fraction of MMPS samples fall in cells where the true posterior has vanishing mass, which we do not observe for DW. Among the DW variants, the SDE denoiser slightly outperforms the ODE denoiser, consistent with Proposition~\ref{prop:choice-of-diffusion}. We also observed that while the ODE denoiser has a higher acceptance rate ($\sim 33\%$ vs. $25\%$ for SDE), it has slightly lower effective sample size ($3.89\%$ vs. $4.39\%$). The MFM denoiser yields slightly worse MMD than both, but runs significantly faster ($\sim 70$s vs. $1200$s for SDE, for a chain of $100,000$ samples on a single A100 GPU); our SDE denoiser uses an accurate drift, leading to a tighter error bound in Theorem~\ref{thm:perturbation-theory}, explaining its better performance. For further verification, we also test the accuracy of conditional noising waltz on a Gaussian process regression problem in Appendix~\ref{app:gpr} and on a Gaussian mixture benchmark in Appendix~\ref{app:gmm}.

\vspace{-5pt}

\paragraph{Image benchmarks.} We evaluate the conditional noising waltz on three FFHQ $256\times256$ image inverse problems: $\times4$ super-resolution, box inpainting and phase retrieval. We follow the experimental protocol of DAPS~\citep{zhang2025improving}, with 100 test images and $\sigma_y = 0.05$. Our waltz proposals use a Levenberg--Marquardt (LM) update (\ref{eq:levenberg-marquardt}), where the required matrix inversion is computed exactly for the linear problems and conjugate gradients for phase retrieval. On super-resolution and inpainting, LM waltz beats DPS on every metric and is competitive with DAPS. On phase retrieval, it improves substantially over DPS but trails DAPS; see Appendix~\ref{app:ffhq} for details.

\vspace{-5pt}

\begin{figure}[t]
    \centering
    \begin{subfigure}{0.57\textwidth}
        \centering
        \includegraphics[width=\linewidth]{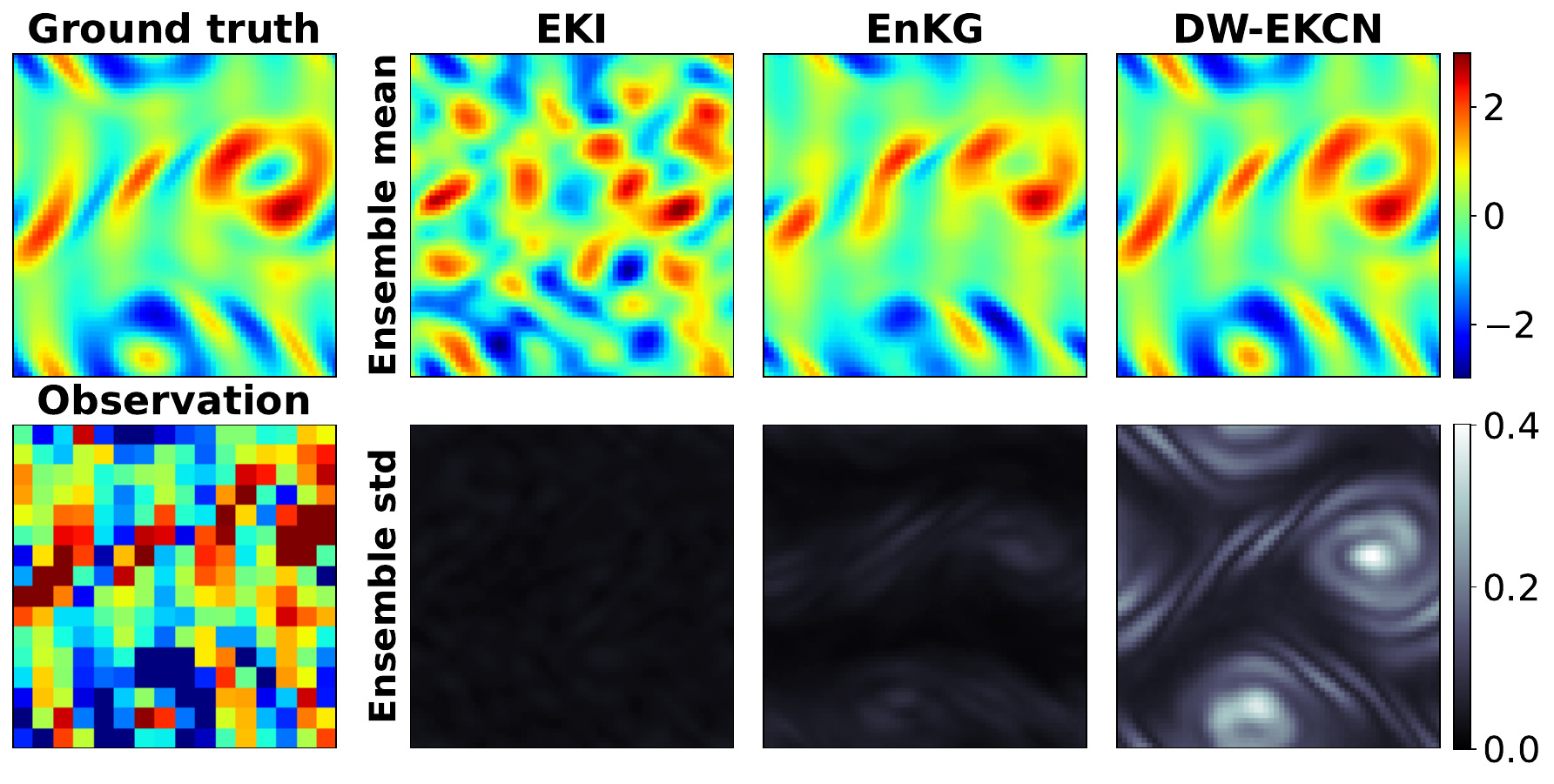}
        \caption{Comparisons on NS (high nonlinearity/low noise).}
        \label{fig:ns-baseline-comparisons}
    \end{subfigure}
    \hfill
    \begin{subfigure}{0.38\textwidth}
        \centering
        \includegraphics[width=\linewidth]{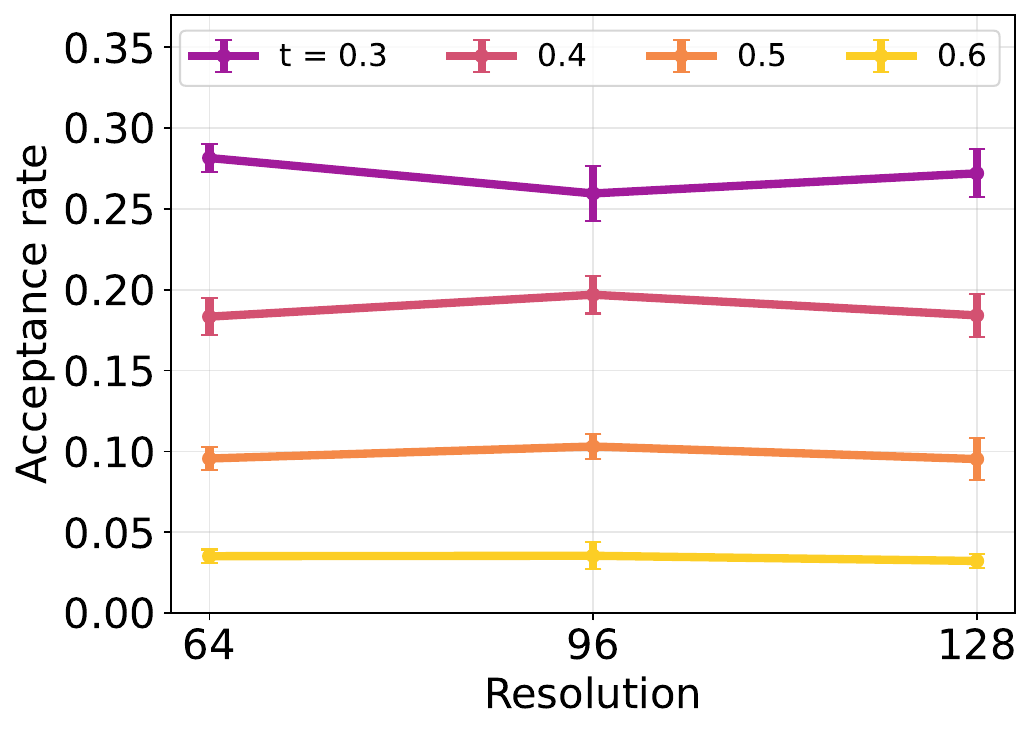}
        \caption{Resolution robustness.}
        \label{fig:resolution-robustness}
    \end{subfigure}
    \caption{\textbf{(a)} Ensemble mean and standard deviation for EKI, EnKG and DW-EKCN. DW-EKCN produces on-manifold reconstructions while maintaining meaningful ensemble spread. \textbf{(b)} RWMH waltz acceptance rates remain stable across resolutions for each fixed noising time $t$.}
    \label{fig:navier-stokes-results}
\end{figure}

\paragraph{Resolution robustness.}
In Theorem~\ref{thm:pcn-is-waltz}, we showed that RWMH waltz naturally extends pCN to learned prior settings. A key property of pCN is \emph{resolution robustness}, which allows it to maintain similar acceptance rates even as finer discretisations of functions in $\mathcal{H}$ are used \citep{cotter2013mcmc}. To test whether RWMH waltz retains this property, we consider the Navier-Stokes initial condition recovery problem, where an initial vorticity field $\omega_0$ is inferred from a noisy, coarse representation $y$ of the vorticity field $\omega_T$ at time $T$ (we set $T=1$ here). For the prior, we use functional flow matching (FFM) \citep{kerrigan2023functional}) trained on snapshots of the Navier-Stokes vorticity fields from \cite{li2022learning} at resolution $64 \times 64$, and fine-tuned on the same data at resolutions $96 \times 96$ and $128 \times 128$ (see Appendix \ref{app:navier-stokes} for experimental details). We compute running acceptance rates for chains ($5000$ steps with a $1000$-step burn-in) at each resolutions of $\omega_0$ using the same observation $y$ throughout. Figure~\ref{fig:resolution-robustness} shows acceptance rates for RWMH waltz chains at noising times $t = 0.3, 0.4, 0.5, 0.6$ (error bars indicate 1 std over ten initialisations). As expected, acceptance rates are similar across the three resolutions for each $t$, and increase as $t$ decreases, i.e., as the noising step becomes smaller.


\paragraph{Baseline comparisons on Navier-Stokes.}

\begin{table}[t]
\centering
\caption{\small Baseline comparisons on Navier-Stokes. We display the mean Rel-$\ell_2$, CRPS and SSR across ten unseen test examples. Best results in {\bf{bold}}, second best \underline{underlined}. Results for DW are \hl{highlighted}.}
\resizebox{\textwidth}{!}{%
\begin{tabular}{l ccc ccc ccc ccc}
\toprule
 & \multicolumn{6}{c}{Low nonlinearity ($T=1$)} & \multicolumn{6}{c}{High nonlinearity ($T=5$)} \\
\cmidrule(lr){2-7} \cmidrule(lr){8-13}
 & \multicolumn{3}{c}{Low noise} & \multicolumn{3}{c}{High noise} & \multicolumn{3}{c}{Low noise} & \multicolumn{3}{c}{High noise} \\
\cmidrule(lr){2-4} \cmidrule(lr){5-7} \cmidrule(lr){8-10} \cmidrule(lr){11-13}
\textbf{Methods} & Rel $\ell_2\downarrow$ & CRPS$\downarrow$ & SSR$\rightarrow 1$ & Rel $\ell_2\downarrow$ & CRPS$\downarrow$ & SSR$\rightarrow 1$ & Rel $\ell_2\downarrow$ & CRPS$\downarrow$ & SSR$\rightarrow 1$ & Rel $\ell_2\downarrow$ & CRPS$\downarrow$ & SSR$\rightarrow 1$ \\
\midrule
EKI                & 0.488 & -- & -- & 0.797 & -- & -- & 1.095 & -- & -- & 0.835 & -- & -- \\
EnKG               & 0.124 & 0.084 & 0.074 & 0.614 & 0.419 & 0.070 & \underline{0.320} & 0.211 & 0.118 & 0.759 & 0.486 & 0.083 \\
FK Steering        & 0.765 & 0.520 & 0.006 & 0.759 & 0.487 & 0.091 & 1.360 & 0.999 & 0.008 & 0.983 & 0.512 & 1.087 \\
ESS-Flow           & 0.173 & 0.076 & 1.453 & \underline{0.254} & \underline{0.119} & 1.109 & 0.503 & 0.237 & \bf{0.956} & 0.488 & 0.230 & \bf{0.969} \\
Blade              & \bf{0.065} & \bf{0.034} & 1.758 & 0.259 & 0.121 & \underline{1.076} & \underline{0.320} & \underline{0.182} & 2.486 & \bf{0.410} & \underline{0.204} & 1.346 \\
MFM-GF             & 0.422 & 0.194 & \underline{1.306} & 0.447 & 0.209 & 1.300 & 0.582 & 0.279 & 1.147 & 0.586 & 0.283 & 1.142 \\
\rowcolor{gray!15}
DW-RWMH & 0.724 & 0.322 & \bf{1.187} & 0.728 & 0.331 & 1.200 & 0.903 & 0.461 & 1.096 & 0.903 & 0.461 & 1.105 \\
\rowcolor{gray!15}
DW-EKCN            & \underline{0.085} & \underline{0.043} & 1.358 & \bf{0.232} & \bf{0.108} & \bf{1.017} & \bf{0.193} & \bf{0.108} & \underline{1.078} & \underline{0.428} & \bf{0.202} & \underline{0.942} \\
\bottomrule
\end{tabular}%
\label{tab:ns-results}
}
\end{table}

We compare diffusion waltz against various baselines on the Navier-Stokes initial condition recovery problem, across regimes varying in the level of nonlinearity (controlled by $T$) and noise intensity (controlled by $\sigma_y$) (see Appendix~\ref{app:navier-stokes}). Since we use a non-differentiable numerical solver to simulate Navier-Stokes, we restrict our comparisons to derivative-free approaches: EKI \citep{iglesias2013ensemble}, EnKG \citep{zheng2024ensemble}, FK Steering \citep{singhal2025general}, ESS-Flow \citep{kalaivanan2025ess}, Blade \citep{zheng2025blade} and MFM-GF \citep{potaptchik2026meta} (details are provided in Appendix \ref{app:navier-stokes}). For diffusion waltz, we consider RWMH waltz (DW-RWMH) and EKCN waltz (DW-EKCN), which are both derivative-free.

Table~\ref{tab:ns-results} reports the relative $\ell_2$ score (Rel-$\ell_2$), continuous ranked probability score (CRPS), and spread-skill ratio (SSR), giving a mix of reconstruction and probabilistic metrics (see Appendix~\ref{app:metricx} for details). DW-EKCN performs strongly across all metrics, significantly improving over EKI and EnKG, which also draw on ensemble Kalman methodology: EKI, being essentially a maximum likelihood estimator, fails to produce on-manifold samples, leading to poor Rel-$\ell_2$. EnKG resolves the off-manifold issue but produces low uncertainty, resulting in very low SSR. DW-EKCN resolves both issues, producing on-manifold samples while maintaining diversity (Figure~\ref{fig:ns-baseline-comparisons}). Among asymptotically exact methods, FK steering (based on SMC) suffers from weight collapse, giving poor results across all metrics; MFM-GF, on the other hand, shows underconfident predictions, as indicated by its high SSR. Blade and ESS-Flow are more competitive, with Blade outperforming DW-EKCN on Rel-$\ell_2$ and CRPS in the low noise / low nonlinearity regime, and ESS-Flow achieving slightly better SSR in the high nonlinearity regime. However, both methods (especially ESS-Flow) suffer from slow inference due to the many forward map passes required in their inner loops (see Table~\ref{tab:ns-timings}). DW-RWMH, while being asymptotically exact, also performs poorly due to the slow convergence of the chains (see Figure~\ref{fig:ns-mcmc-trace} for the trace plots). This highlights the importance of conditional noising in this problem to accelerate convergence.

\paragraph{Darcy flow inversion.}

\begin{figure}[t]
    \centering
    \begin{minipage}{0.49\textwidth}
        \centering
        \includegraphics[width=\linewidth]{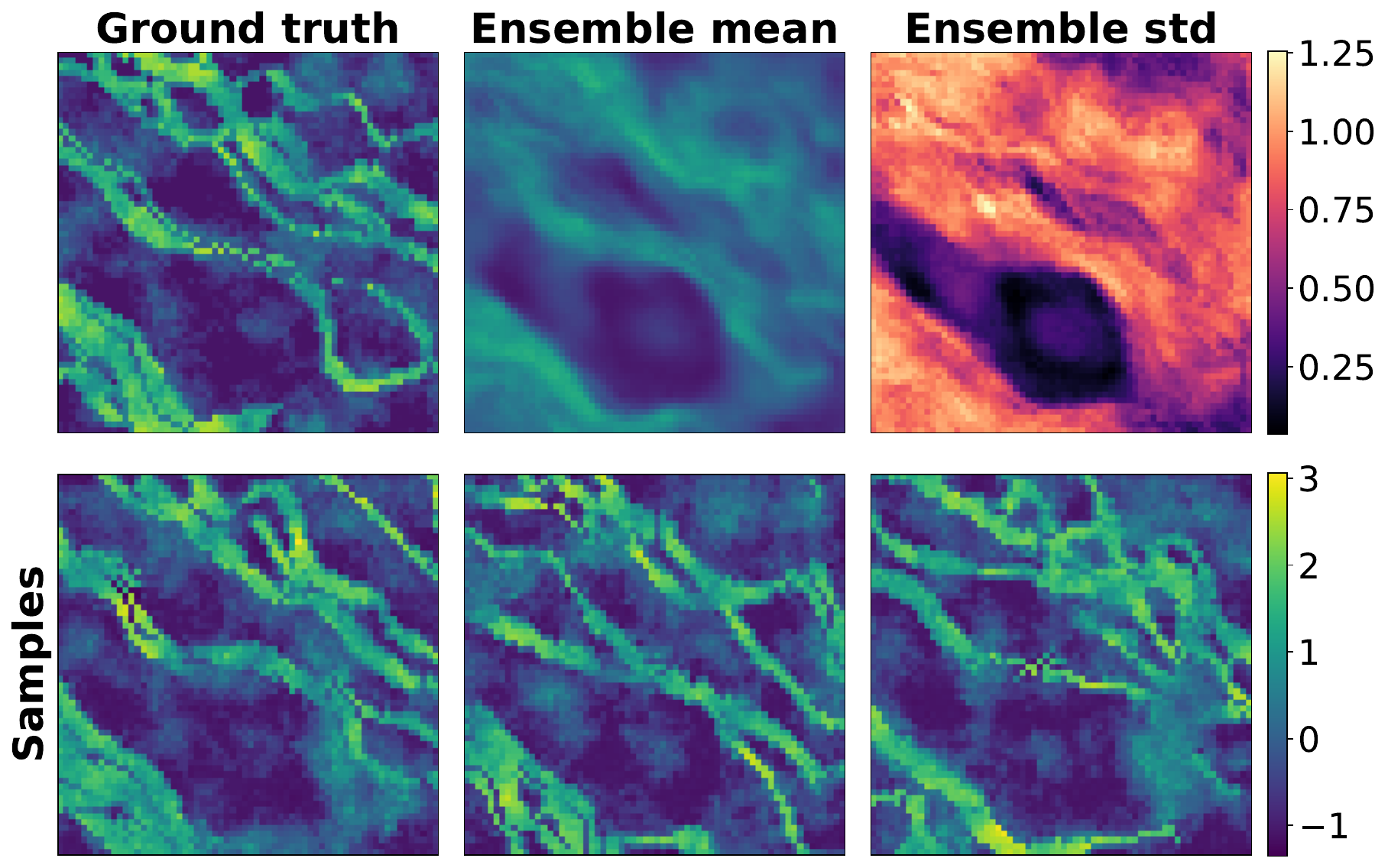}
        \captionof{figure}{Results for DW-AdCN on Darcy flow inversion shows accurate, on-manifold reconstructions with sound diversity.}
        \label{fig:placeholder}
    \end{minipage}
    \hfill
    \begin{minipage}{0.46\textwidth}
        \centering
        \resizebox{\linewidth}{!}{%
        \begin{tabular}{l ccc}
        \toprule
        Methods & Rel $\ell_2\downarrow$ & CRPS$\downarrow$ & SSR$\rightarrow 1$ \\
        \midrule
        \color{gray} Traditional & & & \\
        LM & 1.493 (0.083) & -- & -- \\
        EKI* & 1.475 (0.087) & -- & -- \\
        pCN-Langevin & 0.901 (0.052) & 0.586 (0.051) & 0.275 (0.046) \\
        \midrule
        \color{gray} Plug-and-play & & & \\
        DPS & \underline{0.811 (0.045)} & \underline{0.415 (0.033)} & \underline{0.925 (0.065)} \\
        DAPS & 1.005 (0.014) & 0.555 (0.025) & 0.842 (0.041) \\
        PnP-DM & 1.062 (0.039) & 0.675 (0.041) & 0.473 (0.022) \\
        Blade* & 1.007 (0.009) & 0.558 (0.023) & 1.106 (0.058) \\
        TDS & 1.061 (0.105) & 0.726 (0.127) & 0.281 (0.273) \\
        \midrule
        \color{gray} Diffusion waltz & & & \\
        \rowcolor{gray!15}
        DW-EKCN* & 0.822 (0.062) & 0.425 (0.041) & 0.723 (0.062) \\
        \rowcolor{gray!15}
        DW-AdCN & \textbf{0.766 (0.050)} & \textbf{0.388 (0.034)} & \textbf{0.996 (0.069)} \\
        \bottomrule
        \end{tabular}%
        }
        \captionof{table}{Baseline comparisons on Darcy flow inversion. * indicates derivative-free methods. We report mean (std) on ten unseen examples.
        }
        \label{tab:darcy}
    \end{minipage}
\end{figure}

We now consider the inverse Darcy flow problem, where the goal is to infer the permeability field of subsurface flow from noisy point observations of the corresponding pressure field (details in Appendix \ref{app:darcy-details}). The standard Darcy flow benchmark used in, e.g., \cite{li2020fourier, yao2026guided} uses Gaussian process-derived permeability fields, which is solvable using classical methods such as pCN. Thus, we opt for a more complex dataset in \cite{seabra2026integrating}, whose permeability fields follow a highly non-Gaussian distribution (see Figure~\ref{fig:darcy-samples} for example fields). We assume access to gradients through the adjoint model, and consider a mix of derivative-based and derivative-free baselines, including classical methods (Levenberg-Marquardt (LM), ensemble Kalman inversion (EKI), pCN-Langevin), and recent plug-and-play diffusion samplers for inverse problems (DPS, DAPS, PnP-DM, Blade, and TDS). For diffusion waltz, in addition to EKCN, we consider gradient-based conditional noising using the adjoint model (DW-AdCN).

Table~\ref{tab:darcy} shows our results: among traditional methods, LM and EKI, being pure optimisers, produce poor results, indicating the need for a prior for accurate reconstruction. pCN-Langevin, which uses a Gaussian process prior, reconstructs better, but its uncertainty is poorly calibrated (low SSR) due to prior mismatch. Among the plug-and-play baselines, methods relying on Langevin samplers (DAPS, PnP-DM, Blade) struggle, consistent with observations made in \cite{zheng2025inversebench}, which reports similar instability for DAPS and PnP-DM on a similar waveform inversion problem. PnP-DM and Blade further require evaluating the forward model on noisy versions of clean data, further promoting instability. TDS \citep{wu2023practical}, based on SMC, performs poorly due to particle collapse.
DPS performs surprisingly strongly on this problem despite its algorithmic bias. Our derivative-free DW-EKCN matches its accuracy without access to gradients, and clearly beats the other derivative-free methods, although its ensemble is overconfident (SSR $\approx 0.72$), likely due to the inexactness of the algorithm. DW-AdCN does not share this limitation and performs best across all metrics with uncertainty that is well-calibrated (SSR $\approx 1$).


\paragraph{3D inverse design.}

In our final experiment, we consider an application to \emph{3D inverse design}, where the goal is to generate 3D geometries with target physical properties. For our prior we use TRELLIS.2 \citep{xiang2026native} fine-tuned on the SimJEB dataset \citep{whalen2021simjeb}, consisting of diverse jet engine bracket designs. We consider the task of generating brackets from the ``beam'' category with target mass $y = 0.3$\,kg and tolerance $\sigma_y = 0.01$\,kg, formulated as a Bayesian inverse problem (\ref{eq:posterior}), where the forward operator $\mathcal{A}$ evaluates the mass of a geometry $x$. As output meshes are non-manifold, evaluating $\mathcal{A}$ requires non-differentiable postprocessing. A further challenge is that TRELLIS.2 generates geometry in two-stages, first sampling a latent variable $z$, before generating a mesh $x \sim p(x \mid z)$, a common paradigm in frontier 3D generative models that is not well supported by existing plug-and-play methods. RWMH waltz, on the other hand, extends naturally to two-stage generation while preserving exactness, as we show in Appendix \ref{app:3d-inv-design}.

{
Results are shown in Table~\ref{tab:simjeb}, where each method is compared to a reference posterior obtained via rejection sampling. We evaluate posterior accuracy by computing the Fréchet Distance (FD) between samples from each method and the reference, using features obtained via InceptionV3 (\cite{szegedy2016rethinking}) embeddings of 2D renders from 10 canonical views, as well as 3D features from PointBERT (\cite{yu2022point}). Bias, calibration and MMD are computed on the resulting mass distributions. We evaluate the MCMC methods under equal budget by running 96 parallel chains for 250 likelihood evaluations and taking the final states as samples. Though commonly used for inverse design, CFG doesn't target the posterior so performs poorly on distributional metrics. EnKG and ESS-Flow necessitate modifications for two step sampling, described in Appendix \ref{app:3d-inv-design}. The former is challenging to tune, often suffering from mode collapse or under-confidence. ESS-Flow performs stronger, but noise introduced by the two stage modifications ultimately impact performance. RWMH waltz requires no such approximations, and despite its simplicity performs best across accuracy metrics.

\begin{figure}[t]
    \begin{minipage}{0.48\textwidth}
        \centering
        \includegraphics[width=\linewidth]{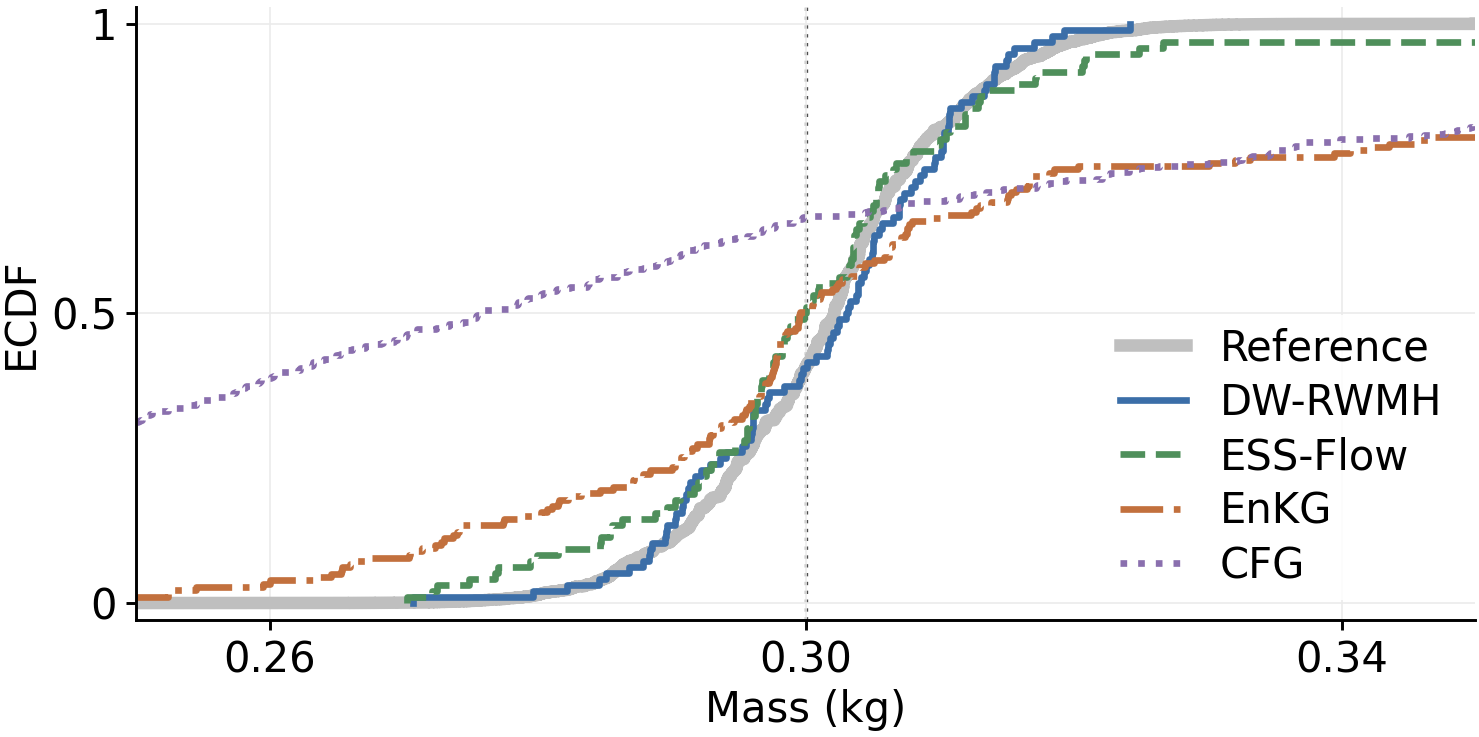}
        {\captionof{figure}{Empirical CDF of posterior mass samples against importance weighted reference.}}
        \label{fig:simjeb-ecdf}
        \hspace{0.25cm}
        \resizebox{\linewidth}{!}{%
        {
        \setlength{\tabcolsep}{4pt}
        \begin{tabular}{l ccccc}
        \toprule
        Method & FD$_{\text{Incep}}$ & FD$_{\text{Point}}$~$/10^{-2}$ & Bias~$/10^{-3}$ & $\hat{\sigma}_y/\sigma_y$ & MMD~$/10^{-2}$ \\
               & $\downarrow$ & $\downarrow$ & $\to 0$ & $\to 1$ & $\to 0$ \\
        \midrule
        \color{gray} Guidance & & & & & \\
        CFG  & 32.37 & 7.32 & \underline{$-1.3$} & 10.75 & 46.71 \\
        EnKG & 22.24 & 2.63 & $+18.7$ & 6.42 & 11.68 \\
        \midrule
        \color{gray} MCMC & & & & & \\
        ESS-Flow & \textbf{13.46} & \underline{2.00} & $+2.8$ & \underline{3.22} & \underline{0.83} \\
        \rowcolor{gray!15}
        DW-RWMH & \underline{14.50} & \textbf{1.97} & $\mathbf{-0.2}$ & \textbf{1.03} & $\mathbf{-0.10}$ \\
        \bottomrule
        \end{tabular}%
        }}
        {\captionof{table}{Comparisons on 3D inverse design.}\label{tab:simjeb}}
    \end{minipage}
    \hfill
    \begin{minipage}{0.48\textwidth}
        \centering
        \includegraphics[width=\linewidth]{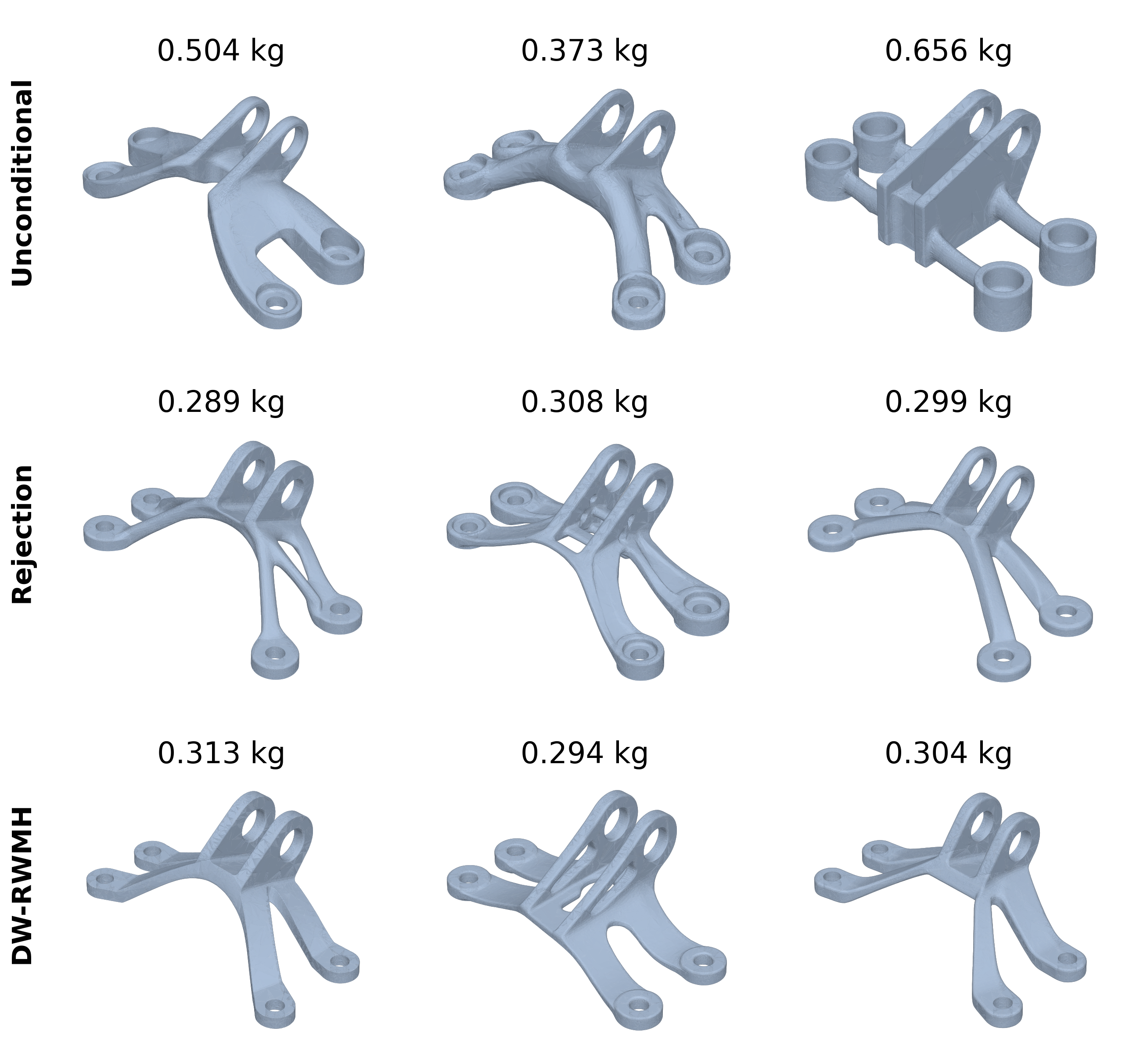}
        \captionof{figure}{Random prior samples (top row) and posterior samples from rejection sampling (middle row) \& DW-RWMH (bottom row).}
        \label{fig:simjeb-samples}
    \end{minipage}
\end{figure}

\vspace{-5pt}

\section{Conclusion}
Diffusion waltz provides a simple, flexible framework for accurate posterior sampling with pretrained diffusion priors, applicable to inverse problems with differentiable or non-differentiable forward models. Our new conditional noising mechanism injects observation information into the proposal, either via gradient-based or ensemble Kalman updates, substantially accelerating convergence while retaining an exact (or near-exact, in the case of ensemble Kalman) correction. Across problems ranging from PDE-constrained inversion to 3D inverse design, diffusion waltz matches or outperforms existing baselines in both reconstruction accuracy and uncertainty calibration.

\vspace{-5pt}

\paragraph{Limitations.}
While diffusion waltz targets the posterior exactly, verifying the geometric ergodicity assumptions (A1)--(A5) in Appendix~\ref{app:perturbation-theory}, which also underpin the stability result (Theorem~\ref{thm:perturbation-theory}), is challenging in general. In practice, conditional noising gives fast convergence of the data misfit but not necessarily fast mixing: once chains relax, accepted moves are small perturbations. We therefore run many short chains in parallel rather than one long chain, which performs better at lower cost (Table~\ref{tab:sampling_comparison}). For peaky likelihoods, acceptance rates can also drop to near zero after convergence, often signalling poorly converged results. Adaptive tuning of $t$ and $h$ helps (Appendix~\ref{app:adaptive-tuning}), but more robust tuning strategies are needed. Finally, the coupling between chains in EKCN breaks exactness. Splitting particles into two groups, as in \citet{goodman2010ensemble}, restores exactness, however, did not improve results (Table~\ref{tab:ekcn_comparison}). Hence, better de-biasing of EKCN remains an open problem.

\subsection*{AI use statement}

In this work, we used generative AI tools to implement methods, assist with the mathematical proofs and generate feedbacks on the methodology/experiments.
We have not used generative AI tools to propose hypotheses and develop the core conceptual ideas. Use of generative AI to generate synthetic datasets, provide translations and reformatting datasets is not applicable in this work.
Additionally, we used generative AI tools to help create the figures, assist with the writing and help identify the relevant literature. We have reviewed all AI-assisted work: LLM-generated code was verified and tested extensively by the authors, and AI-assisted mathematical claims were carefully checked by proof-reading and consulting the original sources. We take responsibility for the final content of this work,
including text, claims or artifacts produced with the aid of generative AI.

\subsubsection*{Author Contributions}
\href{https://credit.niso.org}{CRediT} author statement: \textbf{So Takao:} Conceptualization, Methodology, Software, Investigation,
Writing - original draft, Visualization. \textbf{Gregory David Bellchambers:} Software, Investigation, Writing - review \& editing. \textbf{Daniel Owen-Lloyd:} Software, Investigation, Writing - review \& editing, Visualization. \textbf{Luke Ye:} Software, Investigation. \textbf{Sanmitra Ghosh}: Conceptualization, Resources, Writing - review \& editing,
Supervision, Project administration. \textbf{Michalis Michaelides}: Conceptualization, Resources, Writing - review \& editing,
Supervision, Project administration.

\subsubsection*{Acknowledgments}
The authors thank Martin Accou, Andrew Boardman, Thomas Gessey-Jones, Ayush Jain, James-Michael Leahy, Albert Matveev, Amir Ali Panahi, Bassel Saleh, and Pengyu Zhang for the insightful discussions and careful review of the manuscript. ST also thanks Martin Andrae for making us aware of the ESS-Flow work and its similarities.

\bibliography{iclr2027_conference}

\begin{thebibliography}{63}
\providecommand{\natexlab}[1]{#1}
\providecommand{\url}[1]{\texttt{#1}}
\expandafter\ifx\csname urlstyle\endcsname\relax
  \providecommand{\doi}[1]{doi: #1}\else
  \providecommand{\doi}{doi: \begingroup \urlstyle{rm}\Url}\fi

\bibitem[Ahmed \& Makin(2026)Ahmed and Makin]{ahmed2025solving}
Bilal Ahmed and Joseph~G Makin.
\newblock Solving diffusion inverse problems with restart posterior sampling.
\newblock \emph{European Conference on Computer Vision}, 2026.

\bibitem[Albergo et~al.(2025)Albergo, Boffi, and Vanden-Eijnden]{albergo2025stochastic}
Michael Albergo, Nicholas~M Boffi, and Eric Vanden-Eijnden.
\newblock Stochastic interpolants: {A} unifying framework for flows and diffusions.
\newblock \emph{Journal of Machine Learning Research}, 26\penalty0 (209):\penalty0 1--80, 2025.

\bibitem[Andrieu \& Thoms(2008)Andrieu and Thoms]{andrieu2008tutorial}
Christophe Andrieu and Johannes Thoms.
\newblock A tutorial on adaptive {MCMC}.
\newblock \emph{Statistics and Computing}, 18\penalty0 (4):\penalty0 343--373, 2008.

\bibitem[Bonneel et~al.(2015)Bonneel, Rabin, Peyr{\'e}, and Pfister]{bonneel2015sliced}
Nicolas Bonneel, Julien Rabin, Gabriel Peyr{\'e}, and Hanspeter Pfister.
\newblock Sliced and radon {W}asserstein barycenters of measures.
\newblock \emph{Journal of Mathematical Imaging and Vision}, 51\penalty0 (1):\penalty0 22--45, 2015.

\bibitem[Cardoso et~al.(2024)Cardoso, Le~Corff, Moulines, et~al.]{cardoso2024monte}
Gabriel Cardoso, Sylvain Le~Corff, Eric Moulines, et~al.
\newblock Monte carlo guided denoising diffusion models for {B}ayesian linear inverse problems.
\newblock \emph{International Conference on Learning Representations}, 2024.

\bibitem[Chung et~al.(2023)Chung, Kim, Mccann, Klasky, and Ye]{chung2022diffusion}
Hyungjin Chung, Jeongsol Kim, Michael~T Mccann, Marc~L Klasky, and Jong~Chul Ye.
\newblock Diffusion posterior sampling for general noisy inverse problems.
\newblock \emph{International Conference on Learning Representations}, 2023.

\bibitem[Coeurdoux et~al.(2024)Coeurdoux, Dobigeon, and Chainais]{coeurdoux2024plug}
Florentin Coeurdoux, Nicolas Dobigeon, and Pierre Chainais.
\newblock Plug-and-play split {G}ibbs sampler: embedding deep generative priors in {B}ayesian inference.
\newblock \emph{IEEE Transactions on Image Processing}, 33:\penalty0 3496--3507, 2024.

\bibitem[Cotter et~al.(2013)Cotter, Roberts, Stuart, and White]{cotter2013mcmc}
Simon~L Cotter, Gareth~O Roberts, Andrew~M Stuart, and David White.
\newblock {MCMC} methods for functions: modifying old algorithms to make them faster.
\newblock \emph{Statistical Science}, pp.\  424--446, 2013.

\bibitem[Daras et~al.(2024)Daras, Chung, Lai, Mitsufuji, Ye, Milanfar, Dimakis, and Delbracio]{daras2024survey}
Giannis Daras, Hyungjin Chung, Chieh-Hsin Lai, Yuki Mitsufuji, Jong~Chul Ye, Peyman Milanfar, Alexandros~G Dimakis, and Mauricio Delbracio.
\newblock A survey on diffusion models for inverse problems.
\newblock \emph{arXiv preprint arXiv:2410.00083}, 2024.

\bibitem[Dhariwal \& Nichol(2021)Dhariwal and Nichol]{dhariwal2021diffusion}
Prafulla Dhariwal and Alexander Nichol.
\newblock Diffusion models beat {GANs} on image synthesis.
\newblock \emph{Advances in Neural Information Processing Systems}, 2021.

\bibitem[Domingo-Enrich et~al.(2025)Domingo-Enrich, Drozdzal, Karrer, and Chen]{domingo2025adjoint}
Carles Domingo-Enrich, Michal Drozdzal, Brian Karrer, and Ricky~TQ Chen.
\newblock Adjoint matching: Fine-tuning flow and diffusion generative models with memoryless stochastic optimal control.
\newblock \emph{International Conference on Learning Representations}, 2025.

\bibitem[Evensen(2003)]{evensen2003ensemble}
Geir Evensen.
\newblock The ensemble {K}alman filter: Theoretical formulation and practical implementation.
\newblock \emph{Ocean Dynamics}, 53\penalty0 (4):\penalty0 343--367, 2003.

\bibitem[Goodman \& Weare(2010)Goodman and Weare]{goodman2010ensemble}
Jonathan Goodman and Jonathan Weare.
\newblock Ensemble samplers with affine invariance.
\newblock \emph{Communications in Applied Mathematics and Computational Science}, 5\penalty0 (1):\penalty0 65--80, 2010.

\bibitem[Gretton et~al.(2012)Gretton, Borgwardt, Rasch, Sch{\"o}lkopf, and Smola]{gretton2012kernel}
Arthur Gretton, Karsten~M Borgwardt, Malte~J Rasch, Bernhard Sch{\"o}lkopf, and Alexander Smola.
\newblock A kernel two-sample test.
\newblock \emph{Journal of Machine Learning Research}, 13:\penalty0 723--773, 2012.

\bibitem[Hanke(1997)]{hanke1997regularizing}
Martin Hanke.
\newblock A regularizing {L}evenberg-{M}arquardt scheme, with applications to inverse groundwater filtration problems.
\newblock \emph{Inverse Problems}, 13\penalty0 (1):\penalty0 79--95, 1997.

\bibitem[Hastings(1970)]{hastings1970monte}
W~Keith Hastings.
\newblock Monte {C}arlo sampling methods using {M}arkov chains and their applications.
\newblock \emph{Biometrika}, 1970.

\bibitem[Heusel et~al.(2017)Heusel, Ramsauer, Unterthiner, Nessler, and Hochreiter]{heusel2017gans}
Martin Heusel, Hubert Ramsauer, Thomas Unterthiner, Bernhard Nessler, and Sepp Hochreiter.
\newblock {GAN}s trained by a two time-scale update rule converge to a local nash equilibrium.
\newblock \emph{Advances in Neural Information Processing Systems}, 2017.

\bibitem[Ho \& Salimans(2022)Ho and Salimans]{ho2022classifier}
Jonathan Ho and Tim Salimans.
\newblock Classifier-free diffusion guidance.
\newblock \emph{arXiv preprint arXiv:2207.12598}, 2022.

\bibitem[Ho et~al.(2020)Ho, Jain, and Abbeel]{ho2020denoising}
Jonathan Ho, Ajay Jain, and Pieter Abbeel.
\newblock Denoising diffusion probabilistic models.
\newblock \emph{Advances in Neural Information Processing Systems}, 2020.

\bibitem[Holderrieth et~al.(2026{\natexlab{a}})Holderrieth, Chen, Eyring, Shah, Anantharaman, He, Akata, Jaakkola, Boffi, and Simchowitz]{holderrieth2026diamond}
Peter Holderrieth, Douglas Chen, Luca Eyring, Ishin Shah, Giri Anantharaman, Yutong He, Zeynep Akata, Tommi Jaakkola, Nicholas~Matthew Boffi, and Max Simchowitz.
\newblock Diamond maps: {E}fficient reward alignment via stochastic flow maps.
\newblock \emph{International Conference on Machine Learning}, 2026{\natexlab{a}}.

\bibitem[Holderrieth et~al.(2026{\natexlab{b}})Holderrieth, Singer, Jaakkola, Chen, Lipman, and Karrer]{holderrieth2025glass}
Peter Holderrieth, Uriel Singer, Tommi Jaakkola, Ricky~TQ Chen, Yaron Lipman, and Brian Karrer.
\newblock {GLASS} flows: Transition sampling for alignment of flow and diffusion models.
\newblock \emph{International Conference on Learning Representations}, 2026{\natexlab{b}}.

\bibitem[Hu et~al.(2022)Hu, Shen, Wallis, Allen-Zhu, Li, Wang, Wang, and Chen]{hu2021lora}
Edward~J Hu, Yelong Shen, Phillip Wallis, Zeyuan Allen-Zhu, Yuanzhi Li, Shean Wang, Lu~Wang, and Weizhu Chen.
\newblock Lo{RA}: Low-rank adaptation of large language models.
\newblock \emph{International Conference on Learning Representations}, 2022.

\bibitem[Iglesias et~al.(2013)Iglesias, Law, and Stuart]{iglesias2013ensemble}
Marco~A Iglesias, Kody~JH Law, and Andrew~M Stuart.
\newblock Ensemble {K}alman methods for inverse problems.
\newblock \emph{Inverse Problems}, 29\penalty0 (4):\penalty0 045001, 2013.

\bibitem[Kalaivanan et~al.(2026)Kalaivanan, Zhao, Sj{\"o}lund, and Lindsten]{kalaivanan2025ess}
Adhithyan Kalaivanan, Zheng Zhao, Jens Sj{\"o}lund, and Fredrik Lindsten.
\newblock {ESS-Flow}: {T}raining-free guidance of flow-based models as inference in source space.
\newblock \emph{Advances in Neural Information Processing Systems}, 2026.

\bibitem[Kang et~al.(2026)Kang, Levi, Wegner, Korchinski, and Wyart]{kang2026sampling}
Hyunmo Kang, Noam~Itzhak Levi, Corinna~Elena Wegner, Daniel~J Korchinski, and Matthieu Wyart.
\newblock Sampling data with chains of forward-backward diffusion steps.
\newblock \emph{arXiv preprint arXiv:2605.27006}, 2026.

\bibitem[Karan et~al.(2025)Karan, Shah, and Chen]{karan2025reguidance}
Aayush Karan, Kulin Shah, and Sitan Chen.
\newblock Reguidance: A simple diffusion wrapper for boosting sample quality on hard inverse problems.
\newblock \emph{arXiv preprint arXiv:2506.10955}, 2025.

\bibitem[Kerrigan et~al.(2024)Kerrigan, Migliorini, and Smyth]{kerrigan2023functional}
Gavin Kerrigan, Giosue Migliorini, and Padhraic Smyth.
\newblock Functional flow matching.
\newblock \emph{International Conference on Artificial Intelligence and Statistics}, 2024.

\bibitem[Kim et~al.(2025)Kim, Kim, and Ye]{kim2025flowdps}
Jeongsol Kim, Bryan~Sangwoo Kim, and Jong~Chul Ye.
\newblock Flow{DPS}: Flow-driven posterior sampling for inverse problems.
\newblock \emph{International Conference on Computer Vision}, 2025.

\bibitem[Lam et~al.(2026)Lam, Farghly, Williams, Yang, Teh, and Doucet]{lam2026metropolis}
Kevin~H Lam, Tyler Farghly, Christopher Williams, Jun Yang, Yee~Whye Teh, and Arnaud Doucet.
\newblock Metropolis-adjusted diffusion models.
\newblock \emph{Advances in Neural Information Processing Systems}, 2026.

\bibitem[Li et~al.(2021)Li, Kovachki, Azizzadenesheli, Liu, Bhattacharya, Stuart, and Anandkumar]{li2020fourier}
Zongyi Li, Nikola Kovachki, Kamyar Azizzadenesheli, Burigede Liu, Kaushik Bhattacharya, Andrew Stuart, and Anima Anandkumar.
\newblock Fourier neural operator for parametric partial differential equations.
\newblock \emph{International Conference on Learning Representations}, 2021.

\bibitem[Li et~al.(2022)Li, Liu-Schiaffini, Kovachki, Azizzadenesheli, Liu, Bhattacharya, Stuart, and Anandkumar]{li2022learning}
Zongyi Li, Miguel Liu-Schiaffini, Nikola Kovachki, Kamyar Azizzadenesheli, Burigede Liu, Kaushik Bhattacharya, Andrew Stuart, and Anima Anandkumar.
\newblock Learning chaotic dynamics in dissipative systems.
\newblock \emph{Advances in Neural Information Processing Systems}, 2022.

\bibitem[Lipman et~al.(2023)Lipman, Chen, Ben-Hamu, Nickel, and Le]{lipman2022flow}
Yaron Lipman, Ricky~TQ Chen, Heli Ben-Hamu, Maximilian Nickel, and Matt Le.
\newblock Flow matching for generative modeling.
\newblock \emph{International Conference on Learning Representations}, 2023.

\bibitem[Mammadov et~al.(2026)Mammadov, Takao, Chen, Baptista, Mardani, Teh, and Berner]{mammadov2026variational}
Abbas Mammadov, So~Takao, Bohan Chen, Ricardo Baptista, Morteza Mardani, Yee~Whye Teh, and Julius Berner.
\newblock Variational flow maps: Make some noise for one-step conditional generation.
\newblock \emph{International Conference on Machine Learning}, 2026.

\bibitem[McCallum et~al.(2026)McCallum, Blasingame, Herschell, Rindtorff, Tong, and Foster]{mccallum2026strong}
Sam McCallum, Zander~W Blasingame, Timothy Herschell, Niklas Rindtorff, Alexander Tong, and James Foster.
\newblock Strong stochastic flow maps.
\newblock \emph{International Conference on Machine Learning}, 2026.

\bibitem[Meng et~al.(2022)Meng, He, Song, Song, Wu, Zhu, and Ermon]{mengsdedit}
Chenlin Meng, Yutong He, Yang Song, Jiaming Song, Jiajun Wu, Jun-Yan Zhu, and Stefano Ermon.
\newblock {SDE}dit: Guided image synthesis and editing with stochastic differential equations.
\newblock \emph{International Conference on Learning Representations}, 2022.

\bibitem[Mengersen \& Tweedie(1996)Mengersen and Tweedie]{mengersen1996rates}
Kerrie~L Mengersen and Richard~L Tweedie.
\newblock Rates of convergence of the {H}astings and {M}etropolis algorithms.
\newblock \emph{The Annals of Statistics}, 24\penalty0 (1):\penalty0 101--121, 1996.

\bibitem[Pan et~al.(2026)Pan, Potaptchik, Yao, Albergo, and Pidstrigach]{pan2026maps}
Zhengkai Pan, Peter Potaptchik, Wenxi Yao, Michael~S Albergo, and Jakiw Pidstrigach.
\newblock It\^o maps for any-step {SDEs}.
\newblock \emph{arXiv preprint arXiv:2606.11156}, 2026.

\bibitem[Phunyaphibarn \& Sung(2026)Phunyaphibarn and Sung]{phunyaphibarn2026reward}
Prin Phunyaphibarn and Minhyuk Sung.
\newblock Reward-guided discrete diffusion via clean-sample {M}arkov chain for molecule and biological sequence design.
\newblock \emph{arXiv preprint arXiv:2602.09424}, 2026.

\bibitem[Potaptchik et~al.(2026)Potaptchik, Saravanan, Mammadov, Prat, Albergo, and Teh]{potaptchik2026meta}
Peter Potaptchik, Adhi Saravanan, Abbas Mammadov, Alvaro Prat, Michael~S Albergo, and Yee~Whye Teh.
\newblock Meta flow maps enable scalable reward alignment.
\newblock \emph{International Conference on Machine Learning}, 2026.

\bibitem[Pourya et~al.(2026)Pourya, El~Rawas, and Unser]{pourya2026flower}
Mehrsa Pourya, Bassam El~Rawas, and Michael Unser.
\newblock Flower: A flow-matching solver for inverse problems.
\newblock \emph{International Conference on Learning Representations}, 2026.

\bibitem[Roberts \& Tweedie(1996)Roberts and Tweedie]{roberts1996exponential}
Gareth~O Roberts and Richard~L Tweedie.
\newblock Exponential convergence of {L}angevin distributions and their discrete approximations.
\newblock \emph{Bernoulli}, 1996.

\bibitem[Rozet et~al.(2024)Rozet, Andry, Lanusse, and Louppe]{rozet2024learning}
Fran{\c{c}}ois Rozet, G{\'e}r{\^o}me Andry, Fran{\c{c}}ois Lanusse, and Gilles Louppe.
\newblock Learning diffusion priors from observations by expectation maximization.
\newblock \emph{Advances in Neural Information Processing Systems}, 2024.

\bibitem[Rudolf \& Schweizer(2018)Rudolf and Schweizer]{rudolf2018perturbation}
Daniel Rudolf and Nikolaus Schweizer.
\newblock Perturbation theory for {M}arkov chains via {W}asserstein distance.
\newblock \emph{Bernoulli}, pp.\  2610--2639, 2018.

\bibitem[Sanz-Alonso et~al.(2023)Sanz-Alonso, Stuart, and Taeb]{sanz2023inverse}
Daniel Sanz-Alonso, Andrew Stuart, and Armeen Taeb.
\newblock \emph{Inverse problems and data assimilation}, volume 107.
\newblock Cambridge University Press, 2023.

\bibitem[Seabra et~al.(2026)Seabra, M{\"u}cke, Santos~Silva, Emerick, Voskov, and Vossepoel]{seabra2026integrating}
Gabriel~Serr{\~a}o Seabra, Nikolaj~T M{\"u}cke, Vinicius~Luiz Santos~Silva, Alexandre~A Emerick, Denis Voskov, and Femke~C Vossepoel.
\newblock Integrating score-based diffusion models with machine learning-enhanced localization for advanced data assimilation in geological carbon storage.
\newblock \emph{Computational Geosciences}, 30\penalty0 (4):\penalty0 68, 2026.

\bibitem[Singhal et~al.(2025)Singhal, Horvitz, Teehan, Ren, Yu, McKeown, and Ranganath]{singhal2025general}
Raghav Singhal, Zachary Horvitz, Ryan Teehan, Mengye Ren, Zhou Yu, Kathleen McKeown, and Rajesh Ranganath.
\newblock A general framework for inference-time scaling and steering of diffusion models.
\newblock \emph{International Conference on Machine Learning}, 2025.

\bibitem[Song et~al.(2021{\natexlab{a}})Song, Meng, and Ermon]{song2020denoising}
Jiaming Song, Chenlin Meng, and Stefano Ermon.
\newblock Denoising diffusion implicit models.
\newblock \emph{International Conference on Learning Representations}, 2021{\natexlab{a}}.

\bibitem[Song et~al.(2023)Song, Vahdat, Mardani, and Kautz]{song2023pseudoinverse}
Jiaming Song, Arash Vahdat, Morteza Mardani, and Jan Kautz.
\newblock Pseudoinverse-guided diffusion models for inverse problems.
\newblock \emph{International Conference on Learning Representations}, 2023.

\bibitem[Song et~al.(2021{\natexlab{b}})Song, Sohl-Dickstein, Kingma, Kumar, Ermon, and Poole]{song2020score}
Yang Song, Jascha Sohl-Dickstein, Diederik~P Kingma, Abhishek Kumar, Stefano Ermon, and Ben Poole.
\newblock Score-based generative modeling through stochastic differential equations.
\newblock \emph{International Conference on Learning Representations}, 2021{\natexlab{b}}.

\bibitem[Stuart(2010)]{stuart2010inverse}
Andrew~M Stuart.
\newblock Inverse problems: a {B}ayesian perspective.
\newblock \emph{Acta Numerica}, 19:\penalty0 451--559, 2010.

\bibitem[Szegedy et~al.(2016)Szegedy, Vanhoucke, Ioffe, Shlens, and Wojna]{szegedy2016rethinking}
Christian Szegedy, Vincent Vanhoucke, Sergey Ioffe, Jon Shlens, and Zbigniew Wojna.
\newblock Rethinking the inception architecture for computer vision.
\newblock \emph{Conference on Computer Vision and Pattern Recognition}, 2016.

\bibitem[Whalen et~al.(2021)Whalen, Beyene, and Mueller]{whalen2021simjeb}
Eamon Whalen, Azariah Beyene, and Caitlin Mueller.
\newblock Sim{JEB}: simulated jet engine bracket dataset.
\newblock In \emph{Computer Graphics Forum}, volume~40, pp.\  9--17. Wiley Online Library, 2021.

\bibitem[Wu et~al.(2023)Wu, Trippe, Naesseth, Blei, and Cunningham]{wu2023practical}
Luhuan Wu, Brian Trippe, Christian Naesseth, David Blei, and John~P Cunningham.
\newblock Practical and asymptotically exact conditional sampling in diffusion models.
\newblock \emph{Advances in Neural Information Processing Systems}, 2023.

\bibitem[Wu et~al.(2024)Wu, Sun, Chen, Zhang, Yue, and Bouman]{wu2024principled}
Zihui Wu, Yu~Sun, Yifan Chen, Bingliang Zhang, Yisong Yue, and Katherine~L Bouman.
\newblock Principled probabilistic imaging using diffusion models as plug-and-play priors.
\newblock \emph{Advances in Neural Information Processing Systems}, 2024.

\bibitem[Xiang et~al.(2026)Xiang, Chen, Xu, Wang, Lv, Deng, Zhu, Dong, Zhao, Yuan, et~al.]{xiang2026native}
Jianfeng Xiang, Xiaoxue Chen, Sicheng Xu, Ruicheng Wang, Zelong Lv, Yu~Deng, Hongyuan Zhu, Yue Dong, Hao Zhao, Nicholas~Jing Yuan, et~al.
\newblock Native and compact structured latents for 3{D} generation.
\newblock \emph{Conference on Computer Vision and Pattern Recognition}, 2026.

\bibitem[Yao et~al.(2026)Yao, Mammadov, Berner, Kerrigan, Ye, Azizzadenesheli, and Anandkumar]{yao2026guided}
Jiachen Yao, Abbas Mammadov, Julius Berner, Gavin Kerrigan, Jong~Chul Ye, Kamyar Azizzadenesheli, and Animashree Anandkumar.
\newblock Guided diffusion sampling on function spaces with applications to {PDE}s.
\newblock \emph{Advances in Neural Information Processing Systems}, 2026.

\bibitem[Yu et~al.(2026)Yu, OuYang, Horwood, and Hern{\'a}ndez-Lobato]{yu2026stochastic}
James~Boran Yu, RuiKang OuYang, Julien Horwood, and Jos{\'e}~Miguel Hern{\'a}ndez-Lobato.
\newblock Stochastic interpolants in {H}ilbert spaces.
\newblock \emph{arXiv preprint arXiv:2602.01988}, 2026.

\bibitem[Yu et~al.(2022)Yu, Tang, Rao, Huang, Zhou, and Lu]{yu2022point}
Xumin Yu, Lulu Tang, Yongming Rao, Tiejun Huang, Jie Zhou, and Jiwen Lu.
\newblock Point-{BERT}: Pre-training 3{D} point cloud transformers with masked point modeling.
\newblock \emph{Conference on Computer Vision and Pattern Recognition}, 2022.

\bibitem[Zhang et~al.(2025)Zhang, Chu, Berner, Meng, Anandkumar, and Song]{zhang2025improving}
Bingliang Zhang, Wenda Chu, Julius Berner, Chenlin Meng, Anima Anandkumar, and Yang Song.
\newblock Improving diffusion inverse problem solving with decoupled noise annealing.
\newblock \emph{Conference on Computer Vision and Pattern Recognition}, 2025.

\bibitem[Zhang et~al.(2018)Zhang, Isola, Efros, Shechtman, and Wang]{zhang2018unreasonable}
Richard Zhang, Phillip Isola, Alexei~A Efros, Eli Shechtman, and Oliver Wang.
\newblock The unreasonable effectiveness of deep features as a perceptual metric.
\newblock \emph{Conference on Computer Vision and Pattern Recognition}, 2018.

\bibitem[Zheng et~al.(2025{\natexlab{a}})Zheng, Chu, Wang, Kovachki, Baptista, and Yue]{zheng2024ensemble}
Hongkai Zheng, Wenda Chu, Austin Wang, Nikola Kovachki, Ricardo Baptista, and Yisong Yue.
\newblock Ensemble {K}alman diffusion guidance: A derivative-free method for inverse problems.
\newblock \emph{Transactions on Machine Learning Research}, 2025{\natexlab{a}}.

\bibitem[Zheng et~al.(2025{\natexlab{b}})Zheng, Chu, Zhang, Wu, Wang, Feng, Zou, Sun, Kovachki, Ross, et~al.]{zheng2025inversebench}
Hongkai Zheng, Wenda Chu, Bingliang Zhang, Zihui Wu, Austin Wang, Berthy Feng, Caifeng Zou, Yu~Sun, Nikola Kovachki, Zachary Ross, et~al.
\newblock Inverse{B}ench: Benchmarking plug-and-play diffusion priors for inverse problems in physical sciences.
\newblock \emph{International Conference on Learning Representations}, 2025{\natexlab{b}}.

\bibitem[Zheng et~al.(2026)Zheng, Wang, Wu, Huang, Baptista, and Yue]{zheng2025blade}
Hongkai Zheng, Austin Wang, Zihui Wu, Zhengyu Huang, Ricardo Baptista, and Yisong Yue.
\newblock Blade: A derivative-free {B}ayesian inversion method using diffusion priors.
\newblock \emph{Transactions on Machine Learning Research}, 2026.

\end{thebibliography}
\bibliographystyle{iclr2027_conference}

\appendix
\section{Background on stochastic interpolants}\label{app:stochastic-interpolants}
Given measures $p_0$ and $p_1$, a stochastic interpolant is defined by the stochastic process
\begin{align}\label{eq:stochastic-interpolant}
    x_t = \alpha_t x_0 + \beta_t x_1,
\end{align}
where $x_0 \sim p_0$, $x_1 \sim p_1$, and $\alpha_t, \beta_t$ for $t \in [0, 1]$ are arbitrary  monotonic $C^2$ functions satisfying the endpoint conditions $\alpha_0 = \beta_1 = 1$ and $\alpha_1 = \beta_0 = 0$. By a slight extension of \cite[Corollary 18]{albergo2025stochastic}, for any positive definite $\{C_t\}_{t \in [0,1]}$, we have that the SDE 
\begin{align}\label{eq:backward-sde}
    \mathrm{d} x_t = \left(b(t, x_t) - \frac{1}{2} C_t s(t, x_t)\right) \mathrm{d} t + \sqrt{C_t} \mathrm{d}W_t,
\end{align}
solved backwards in time from $x_1 \sim p_1$ shares the same marginal law $p(x_t)$ as the forward interpolant (\ref{eq:stochastic-interpolant}). Here, $b(t, x_t) := \mathbb{E}[\dot{x}_t | x_t]$ is the marginal velocity (as used in flow matching) and $s(t, x_t) := \nabla_{x_t} \log p(x_t)$ is the score function. While both $b(t, x_t)$ and $s(t, x_t)$ are intractable, these can be approximated by neural networks $b_\theta(t, x_t)$, $s_\theta(t, x_t)$, respectively, by minimizing the losses
\begin{align}
    \mathcal{L}_b(\theta)&= \mathbb{E}_{x_0 \sim p_0, x_1 \sim p_1, t\sim\mathcal{U}([0,1])}\Big[\|b_\theta(t, x_t) - 
    (\dot{\alpha}_t x_0 + \dot{\beta}_t x_1)\|^2\Big],  \label{eq:fm-objective}\\
    \mathcal{L}_s(\theta) &= \mathbb{E}_{x_0 \sim p_0, x_1 \sim p_1, t\sim\mathcal{U}([0,1])}\Big[\|s_\theta(t, x_t) - 
    \nabla_{x_t} \log p(x_t \mid x_0)\|^2\Big].
    \label{eq:sm-objective}
\end{align}

\subsection{Three-sides of the same coin}\label{app:three-sides}
In the special case when the reference is given by a Gaussian $p_1 = \mathcal{N}(0, C)$\footnote{We consider a general covariance $C$ here to adapt to the functional flow matching (FFM) architecture \cite{kerrigan2023functional} used in our Navier-Stokes experiments. FFM uses a Mat\'ern GP covariance $C$ instead of white noise ($C = I$).}, we can show that the drift $b(t, x_t)$, the score $s(t, x_t)$ and the clean sample estimate $\mathbb{E}[x_0 \mid x_t]$ are all related linearly. First, we can easily check the relation between $s(t, x_t)$ and $\mathbb{E}[x_0 \mid x_t]$, noting that $p(x_t \mid x_0) = \mathcal{N}(x_t \mid \alpha_t x_0, \beta_t^2 C)$:
\begin{align}
    s(t, x_t) &:= \nabla_{x_t} \log p(x_t) \\
    &= \int \nabla_{x_t} \log p(x_t \mid x_0) p(x_0 \mid x_t) \mathrm{d} x_0 \\
    &= -\beta_t^{-2} C^{-1} \big(x_t - \alpha_t \mathbb{E}[x_0 \mid x_t]\big). \label{eq:score-explicit}
\end{align}

Re-arranging this expression gives us Tweedie's formula:
\begin{align}\label{eq:tweedie-formula}
    \mathbb{E}[x_0 \mid x_t] = \frac{x_t + \beta_t^2 C s(t, x_t)}{\alpha_t}
\end{align}

On the other hand, using the fact that $x_t = \alpha_t x_0 + \beta_t x_1$ implies $x_t = \alpha_t \mathbb{E}[x_0 \mid x_t] + \beta_t \mathbb{E}[x_1 \mid x_t]$ and $b(t, x_t) := \mathbb{E}[\dot{x}_t \mid x_t] = \dot{\alpha}_t \mathbb{E}[x_0 \mid x_t] + \dot{\beta}_t \mathbb{E}[x_1 \mid x_t]$, a simple algebra yields the relation between the drift $b(t, x_t)$ and the Tweedie estimate $\mathbb{E}[x_0 \mid x_t]$:
\begin{align}\label{eq:xo|xt-formula}
    \mathbb{E}[x_0 \mid x_t] = \frac{\beta_t b(t, x_t) - \dot{\beta}_t x_t}{\dot{\alpha}_t \beta_t - \alpha_t \dot{\beta}_t}.
\end{align}
Finally, combining \eqref{eq:tweedie-formula} and \eqref{eq:xo|xt-formula} gives us the relation between the drift $b(t, x)$ and the score $s(t, x_t)$:
\begin{align}\label{eq:drift-score-relation}
    Cs(t, x_t) &= \frac{\alpha_t b(t, x_t) - \dot{\alpha}_t x_t}{\beta_t(\dot{\alpha}_t\beta_t - \alpha_t\dot{\beta}_t)}.
\end{align}

\subsection{Choice of SDE to sample from $p(x_0 \mid x_t)$}\label{eq:sde-choice}
Given particular choices of $C_t$, we can show that the SDE \eqref{eq:backward-sde} not only samples the interpolant marginals $p(x_t)$ {\em but also the conditional $p(x_0 \mid x_t)$}, which is what we need in the denoising step of diffusion waltz. This follows from the following result.

\begin{proposition}
    Let $p_1 = \mathcal{N}(0, C)$ for some positive definite $C$. Then, setting $C_t := \sigma_t^2 C$ in \eqref{eq:backward-sde} with $\{\sigma_t\}_{t \in (0, 1)}$ satisfying
    \begin{align}\label{eq:consistent-noise-schedule}
        \frac{\sigma_t^2}{2} =\frac{\beta_t (\alpha_t \dot{\beta}_t - \dot{\alpha}_t \beta_t)}{\alpha_t}, \quad t \in (0, 1),
    \end{align}
    the terminal law of the reverse-time SDE (\eqref{eq:backward-sde}) integrated backwards from time $t$ to $0$ from initial condition $x_t$, is equivalent to the conditional law $p(x_0 \mid x_t)$ of the interpolant.
\end{proposition}
\begin{proof}
    The proof is a slight adaptation of \cite[Proposition C.1]{potaptchik2026meta}.
\end{proof}

Using this result, we can further simplify the expression for our denoising SDE \eqref{eq:backward-sde}. First, by the relation \eqref{eq:drift-score-relation}, the drift of \eqref{eq:backward-sde} reads
\begin{align}
    b(t, x_t) - \frac{\sigma_t^2}{2} C s(t, x_t) &= b(t, x_t) - \frac{\sigma_t^2}{2} \frac{\alpha_t b(t, x_t) - \dot{\alpha}_t x_t}{\beta_t(\dot{\alpha}_t\beta_t - \alpha_t\dot{\beta}_t)} \\
    &\stackrel{(\ref{eq:consistent-noise-schedule})}{=}b(t, x_t) + \left(b(t, x_t) - \frac{\dot{\alpha}_t}{\alpha_t}x_t\right) \\
    &= 2b(t, x_t) - \frac{\dot{\alpha}_t}{\alpha_t}x_t
\end{align}
or equivalently,
\begin{align}
    b(t, x_t) - \frac{\sigma_t^2}{2} C s(t, x_t) = \frac{\dot{\alpha}_t}{\alpha_t}x_t - \sigma_t^2 Cs(t, x_t).
\end{align}

Thus, the denoising SDE \eqref{eq:backward-sde} simplifies to
\begin{align}\label{eq:consistent-backward-sde-b}
    \mathrm{d} x_t = \left(2b(t, x_t) - \frac{\dot{\alpha}_t}{\alpha_t}x_t\right) \mathrm{d} t + \sigma_t \mathrm{d}W_t^C,
\end{align}
or equivalently, using the score instead, we have
\begin{align}\label{eq:consistent-backward-sde-s}
    \mathrm{d} x_t = \left(\frac{\dot{\alpha}_t}{\alpha_t}x_t - \sigma_t^2 Cs(t, x_t)\right) \mathrm{d} t + \sigma_t \mathrm{d}W_t^C,
\end{align}
where $W_t^C := \sqrt{C} W_t$ is the $C$-Brownian motion.

\section{Proofs of the main results}
\subsection{Diffusion waltz generalises preconditioned Crank-Nicolson (pCN)} \label{app:pcn-is-waltz}

\begin{lemma}[\cite{stuart2010inverse}, Theorem 6.20]\label{lemma:conditional}
    For a separable Hilbert space $\mathcal{H}$ with inner product $\left<\cdot, \, \cdot \right>_{\mathcal{H}}$, let $(x_1, x_2) \in \mathcal{H} \oplus \mathcal{H}$ be a Gaussian random variable with mean $m := (m_1, m_2) \in \mathcal{H} \oplus \mathcal{H}$ and positive definite covariance operator $\mathcal{C} \in \mathcal{L}(\mathcal{H} \oplus \mathcal{H},  \mathcal{H} \oplus \mathcal{H})$. Define the cross-covariance operators $\mathcal{C}_{ij} \in \mathcal{L}(\mathcal{H}, \mathcal{H})$ for $i, j \in \{1, 2\}$ by $\mathcal{C}_{ij} := \mathbb{E}\big[(x_i - m_i) \otimes (x_j - m_j)\big]$, or equivalently,
    \begin{align}
        \left<f, \mathcal{C}_{ij} g\right>_{\mathcal{H}} = \mathbb{E}\big[\left<f, (x_i - m_i)\right>_{\mathcal{H}} \left<g, (x_j - m_j) \right>_{\mathcal{H}} \big], \quad \forall f, g \in \mathcal{H}.
    \end{align}
    Then, the conditional distribution of $x_1$ given $x_2$ is Gaussian with mean
    \begin{equation}
        m' = m_1 + \mathcal{C}_{12}\mathcal{C}_{22}^{-1}(x_2 - m_2) \in \mathcal{H} \label{eq:6.11}
    \end{equation}
    and covariance
    \begin{equation}
        \mathcal{C}' = \mathcal{C}_{11} - \mathcal{C}_{12}\mathcal{C}_{22}^{-1}\mathcal{C}_{21} \in \mathcal{L}(\mathcal{H}, \mathcal{H}) . \label{eq:6.12}
    \end{equation}
\end{lemma}

\pcniswaltz*

\begin{proof}
    Given $x_0 \in \mathcal{H}$ and some $\gamma \in (0, 1)$, we recall that the pCN proposal with respect to a Gaussian measure $\mathcal{N}(0, \mathcal{C})$ is given by \citep{cotter2013mcmc}:
    \begin{align}\label{eq:pcn-proposal}
        x_0' \mid x_0 \sim \mathcal{N}\Big(\sqrt{1 - \gamma^2} \, x_0, \,\, \gamma^2 \mathcal{C}\Big).
    \end{align}
    We claim that the diffusion waltz proposal with $p_0 = p_1 = \mathcal{N}(0, \mathcal{C})$ reduces to this form, with a one-to-one relation between the noising time $t \in (0, 1)$ and the pCN proposal step size $\gamma$.

    To this end, for a Gaussian random variable $x_t \in \mathcal{H}$ given by $x_t = \alpha_{t} x_0' + \beta_t \varepsilon'$ for some  $x_0' \sim \mathcal{N}(0, \mathcal{C})$ and $\varepsilon' \sim \mathcal{N}(0, \mathcal{C})$ with $x_0' \perp \varepsilon$, we can deduce that
    \begin{align}
        x_0' \sim \mathcal{N}(0, \mathcal{C}), \quad x_t \sim \mathcal{N}\big(0,\,  (\alpha_t^2 + \beta_t^2) \mathcal{C}\big),
    \end{align}
    and the cross-covariances between them are given by
    \begin{align}
        \mathbb{E}[x_0' \otimes x_t] = \mathbb{E}[x_t \otimes x_0'] = \alpha_t \mathcal{C}.
    \end{align}
    Then, by Lemma \ref{lemma:conditional}, we can compute
    \begin{align}\label{eq:exact-denoiser}
        x_0' \mid x_t \sim  \mathcal{N}\big(
        m'_{0 | t}, \mathcal{C}'_{0 | t}\big),
    \end{align}
    where
    \begin{align}
        m_{0 | t}' := \frac{\alpha_t}{\alpha_t^2 + \beta_t^2} x_t, \qquad \mathcal{C}_{0 | t}' := \frac{\beta_t^2}{\alpha_t^2 + \beta_t^2} \mathcal{C}.
    \end{align}
    Thus, we can equivalently express the random variable $x_0'$ as
    \begin{align}\label{eq:x_0-alt-expression}
        x_0' = \frac{\alpha_t}{\alpha_t^2 + \beta_t^2} x_t + \sqrt{\frac{\beta_t^2}{\alpha_t^2 + \beta_t^2}} \, \eta,
    \end{align}
    for some $\eta \sim \mathcal{N}(0, \mathcal{C})$, which gives us the explicit form for the second step of diffusion waltz, under this special case. As a sanity check, we can verify that marginalizing $x_0'$, given by \eqref{eq:x_0-alt-expression}, over $x_t \sim \mathcal{N}\big(0,\,  (\alpha_t^2 + \beta_t^2) \mathcal{C}\big)$ gives us $x_0' \sim \mathcal{N}(0, \mathcal{C})$ as expected.
    Now, combining with the first step of diffusion waltz, written as
    \begin{align}
        x_t = \alpha_t x_0 + \beta_t \varepsilon,
    \end{align}
    for $x_0 \sim \mathcal{N}(0, \mathcal{C})$ and $\varepsilon \sim \mathcal{N}(0, \mathcal{C})$ with $x_0 \perp \varepsilon$, $x_0 \perp \eta$ and $\varepsilon \perp \eta$, we can deduce that
    \begin{align}
        \mathbb{E}[x_0 \otimes x_0'] = \mathbb{E}[x_0' \otimes x_0] = \frac{\alpha_t^2}{\alpha_t^2 + \beta_t^2} \mathcal{C}.
    \end{align}
    Applying Lemma \ref{lemma:conditional} again, this time to the joint distribution between $x_0$ and $x_0'$, with the intermediate variable $x_t$ marginalized out, we find
    \begin{align}\label{eq:mirror-waltz-proposal}
        x_0' \mid x_0 \sim \mathcal{N}\big(
        m_{0 | 0}', \, \mathcal{C}_{0 | 0}'\big),
    \end{align}
    where
    \begin{align}
        m_{0 | 0}' := \frac{\alpha_t^2}{\alpha_t^2 + \beta_t^2} x_0, \qquad \mathcal{C}_{0 | 0}' := \frac{\beta_t^2(2 \alpha_t^2 + \beta_t^2)}{(\alpha_t^2 + \beta_t^2)^2} \mathcal{C}.
    \end{align}
    Now, setting
    \begin{align}
    \gamma := \sqrt{\frac{\beta_t^2(2 \alpha_t^2 + \beta_t^2)}{(\alpha_t^2 + \beta_t^2)^2}},
    \end{align}
    we have
    \begin{align}
        1 - \gamma^2 &= 1 - \frac{\beta_t^2(2 \alpha_t^2 + \beta_t^2)}{(\alpha_t^2 + \beta_t^2)^2} \\
        &= \frac{(\alpha_t^4 + \cancel{2\alpha_t^2 \beta_t^2 +\beta_t^4}) - (\cancel{2 \alpha_t^2 \beta_t^2 + \beta_t^4})}{(\alpha_t^2 + \beta_t^2)^2} \\
        &= \frac{\alpha_t^4}{(\alpha_t^2 + \beta_t^2)^2}.
    \end{align}
    This implies that $m_{0 | 0}' = \sqrt{1 - \gamma^2} x_0$ and $\mathcal{C}_{0|0}' = \gamma^2 \,\mathcal{C}$, and comparing with \eqref{eq:pcn-proposal}, we conclude that the diffusion waltz proposal (\eqref{eq:mirror-waltz-proposal}), is equivalent to pCN.
\end{proof}

\subsection{Stability of RWMH waltz}
\label{app:perturbation-theory}

In this section, we prove the stability of RWMH diffusion waltz to various approximations that are invoked in practice (neural network approximations, SDE discretisation, etc...). For simplicity, we  only consider chains on finite-dimensional Euclidean space $\mathbb{R}^d$ in this section.

Denote by $p_0(x_0)$ our true data measure and $p_\theta(x_0)$ the neural network approximation defined via a generative model. Given a forward noising kernel $p(x_t \mid x_0) = \mathcal{N}(x_t \mid \alpha_t x_0, \beta_t^2 I)$, we have:
\begin{itemize}
    \item A true denoiser $p(x_0 \mid x_t) \propto p(x_t \mid x_0) p_0(x_0)$, and
    \item An approximate denoiser $q_\theta(x_0 \mid x_t) \approx p_\theta(x_0 \mid x_t) \propto p(x_t \mid x_0) p_\theta(x_0)$,
\end{itemize}
where the approximation in the latter may be due to discretisation of the backward SDE, or approximation by a stochastic flow map \citep{holderrieth2026diamond, potaptchik2026meta}. Our true and approximate proposal kernels are given by
\begin{align}
    Q(x_0, x_0') &:= \int_{\mathbb{R}^d} p(x_0' \mid x_t) p(x_t \mid x_0) \diff x_t,  \quad \text{and} \label{eq:proposal-kernel}\\
    Q_\theta(x_0, x_0') &:= \int_{\mathbb{R}^d} q_\theta(x_0' \mid x_t) p(x_t \mid x_0) \diff x_t, \label{eq:proposal-kernel-approx}
\end{align}
respectively, and the corresponding Metropolis-Hastings kernel reads
\begin{align}
    K(x_0, x_0') &:= \alpha(x_0, x_0') Q(x_0, x_0') + \left(1 - \int_{\mathbb{R}^d} \alpha(x_0, z) Q(x_0, z) \diff z \right)\delta(x_0 - x_0') \label{eq:mh-kernel}\\
    K_\theta(x_0, x_0') &:= \alpha(x_0, x_0') Q_\theta(x_0, x_0') + \left(1 - \int_{\mathbb{R}^d} \alpha(x_0, z) Q_\theta(x_0, z) \diff z \right)\delta(x_0 - x_0'), \label{eq:mh-kernel-approx}
\end{align}
where $\alpha(x_0, x_0')$ is the acceptance probability. Finally, define the Markov operators
\begin{align}\label{eq:markov-operators}
    \mathcal{P}\nu := \int_{\mathbb{R}^d} K(x, \cdot)\nu(\diff x), \quad \mathcal{P}_\theta\nu := \int_{\mathbb{R}^d} K_\theta(x, \cdot)\nu(\diff x)
\end{align}
and for any $n \in \mathbb{N}$,
\begin{align}
    P^n_{\mathrm{true}} := \underbrace{(\mathcal{P} \circ \cdots \circ \mathcal{P})}_{n \text{ times}} p_0, \quad P_\theta^n := \underbrace{(\mathcal{P}_\theta \circ \cdots \circ \mathcal{P}_\theta)}_{n \text{ times}} p_\theta,
\end{align}
are the marginal laws of the MCMC chain at step $n$ using the exact and approximate RWMH diffusion waltz, respectively. We are interested in investigating how much $P_\theta^n$ deviates from $P^n$ under the approximations $p_\theta(x_0) \approx p_0(x_0)$ and $q_\theta(x_0 \mid x_t) \approx p(x_0 \mid x_t)$.

To make this precise, we introduce some notions of distance on the space of probability densities.

\begin{definition}[Total variation distance]
    Given a measurable space $(\Omega, \mathcal{F})$ and two probability densities $p, q$, we define the total variation (TV) distance by
    \begin{align}
        \|p - q\|_{\mathrm{tv}} := \frac12 \int_{\Omega} \big|p(x) - q(x)\big| \diff x.
    \end{align}
\end{definition}

\begin{definition}[$V$-weighted TV norm]\label{def:V-norm}
    Given a measurable space $(\Omega, \mathcal{F})$ and a measurable function $V : \Omega \rightarrow [1, \infty]$, we define the $V$-norm by
    \begin{align}
        \|p - q\|_V := \sup_{|f| \leq V} \left\{\left|\int_\Omega f(x) (p(x) - q(x)) \diff x\right|\right\}.
    \end{align}
\end{definition}

We prove the following stability result:
\begin{assumption*}
    Let $V(x) := 1 + \|x\|^2$. For $t \in (0,1)$, assume
    \begin{enumerate}[label=(A\arabic*)]
      \item (Assumptions on prior and likelihood) $p_0(x_0), p_\theta(x_0)$ are continuous, has full-support on $\mathbb{R}^d$ with strictly positive densities and bounded moments. $p(y \mid x_0)$ is positive everywhere and continuous in $x_0$.
      \item (Linear growth of the mean) There exists $A_t, B_t \geq 0$ satisfying $A_t \alpha_t < 1$ such that
      \begin{align}
          \big\|\mathbb{E}[x_0 \mid x_t] \big\| \leq A_t \|x_t\| + B_t,
      \end{align}
      where $\mathbb{E}[x_0 \mid x_t]$ is the mean of the true denoising kernel $p(x_0 \mid x_t)$.
      \item (Covariance bound) There exists $C_t > 0$ such that
      \begin{align}
          \mathrm{Cov}[x_0 \mid x_t] \preceq C_t I,
      \end{align}
      where $\mathrm{Cov}[x_0 \mid x_t]$ is the covariance of the true denoising kernel $p(x_0 \mid x_t)$.
      \item (Fourth-moment bounds) We have 
      \begin{align}
          \sup_{x_0 \in \mathbb{R}^d}\left\{\mathbb{E}_\bullet\big[V(x_0')^2 \mid x_0\big] / V(x_0)^2\right\} < \infty, \quad \text{for} \quad \bullet \in \{Q, Q_\theta\},
      \end{align}
      where $\mathbb{E}_Q[x_0' \mid x_0]$ and  $\mathbb{E}_{Q_\theta}[x_0' \mid x_0]$ denote the conditional expectation with respect to the true and approximate proposals $Q(x_0, x_0'), Q_\theta(x_0, x_0')$, respectively.
      \item (Control on the rejection rate) Defining the average acceptance rate $\bar{\alpha}(x_0) := \mathbb{E}_Q[\alpha(x_0, \cdot)]$ of the true proposal $Q(x_0, \cdot)$, there exists $R^* > 0$ and $0 \leq r < 1-(A_t \alpha_t)^2$ such that $1 - \bar{\alpha}(x_0) \leq r$ whenever $|x_0| \geq R^*$. That is, the average rejection rate starting at any point $x_0$ beyond a ball of radius $R^*$ is at most $r$.   
  \end{enumerate}
\end{assumption*}

\begin{theorem*}[Rigorous restatement of Theorem~\ref{thm:perturbation-theory}]
  Under assumptions (A1)--(A5), there exist $\gamma_0 > 0$ and positive constants $C, \kappa, \gamma < \infty$ and $\rho < 1$, such that, whenever $\gamma < \gamma_0$, the bound
  \begin{align}\label{eq:waltz-stability}
      \|P^n_{\mathrm{true}} - P^n_\theta\|_V \leq C \left(\rho^n\|p_0(\cdot) - p_\theta(\cdot)\|_V + (1-\rho^n) \frac{\gamma \kappa}{1-\rho}\right),
  \end{align}
  holds for any $n \in \mathbb{N}$, where $\gamma > 0$ is further controlled by
  \begin{align}
   \gamma &\lesssim \sup_{x_0 \in \mathbb{R}^d} \left\{\sqrt{E(x_0)} + E(x_0)\right\},
\end{align}
where
\begin{align}
    E(x_0) := \int_{\mathbb{R}^d} p(x_t \mid x_0) \big\|p(\cdot \mid x_t) - q_\theta(\cdot \mid x_t)\big\|_{\mathrm{tv}} \diff x_t.
\end{align}
\end{theorem*}

To prove this statement, we use the following results
\begin{definition}
    A Markov chain $\{x^{(n)}\}_{n \in \mathbb{N}}$ is said to be geometrically ergodic if there exists a function $V : \mathbb{R}^d \rightarrow [1, \infty]$, constants $C > 0$, $0 < \rho < 1$ and a measure $\pi$ such that
    \begin{align}
        \|\mathrm{Law}(x^{(n)}) - \pi\|_V \leq C V(x) \rho^n.
    \end{align}
\end{definition}

The result below is a well-known characterisation of geometric ergodicity.
\begin{lemma}[Theorem 1.4 in \cite{mengersen1996rates}]\label{lemma:geo-erg}
    An irreducible, aperiodic Markov chain $\{x^{(n)}\}_{n \in \mathbb{N}}$ with Markov operator $\mathcal{P}$ is geometrically ergodic if and only if it satisfies the ``geometric drift condition": there exists a function $V : \mathbb{R}^d \rightarrow [1, \infty]$, a small set $S$, and positive constants $\lambda_S < 1, b_S < \infty$ such that
    \begin{align}\label{eq:drift-condition}
        (\mathcal{P} V)(x) \leq \lambda_S V(x) + b_S \mathds{1}_S(x),
    \end{align}
    holds for all $x \in \mathbb{R}^d$, where $(\mathcal{P} V)(x) := \int_{\mathbb{R}^d} V(x') \mathcal{P}\delta_{x}(\diff x')$.
\end{lemma}

We refer the readers to \cite{mengersen1996rates} for the proof and precise definition of irreduciblity, aperiodicity and small sets. The result below shows that the RWMH waltz Markov chains are indeed irreducible and aperiodic, and moreover contains all compact sets as small sets.
\begin{proposition}\label{prop:irreducible-etc}
    Under assumption (A1), the Markov chain induced by the exact RWMH diffusion waltz is irreducible and aperiodic. Moreover, every compact set $S$ with positive Lebesgue measure is a small set of the chain.
\end{proposition}
\begin{proof}
    By Bayes' rule, we can rewrite the RWMH waltz proposal kernel as
    \begin{align}
        Q(x_0, x_0') = \int_{\mathbb{R}^d} p(x_0' \mid x_t) p(x_t \mid x_0) \diff x_t = p_0(x_0') \int_{\mathbb{R}^d} \frac{p(x_t \mid x_0') p(x_t \mid x_0)}{p_t(x_t)} \diff x_t.
    \end{align}
    By our assumption that $p_0(x_0)$ has full support and since both $p(x_t \mid x_0)$ and $p(x_t \mid x_0')$ are Gaussians, we have that $Q(x_0, x_0')$ is positive for all $x_0, x_0' \in \mathbb{R}^d$. Moreover, we can use the continuity of $p_0, p(\cdot \mid x_0)$ and the dominated convergence theorem using a standard Gaussian tail bound on the integrand to show continuity of $Q$ in $x_0, x_0'$.
    Then by Lemmas 1.1 and 1.2 in \cite{mengersen1996rates}, the RWMH waltz Markov chain is irreducible, aperiodic, and contains all compact sets with positive Lebesgue measure as small sets.
\end{proof}

Next, we establish that under our assumptions in the main theorem, the RWMH waltz Markov chain is geometrically ergodic. First, we prove the following technical lemma.

\begin{lemma}\label{lemma-to-geometric-ergodicity}
    Assume (A1) and (A5). For $V(x) := 1 + \|x\|^2$, let $\mathbb{E}[V(x_0') \mid x_0] \leq \delta V(x_0) + C$ for some positive constants $\delta < 1$ and $C > 0$ with $\delta + r < 1$, where $r$ is the constant appearing in (A5) and the conditional expectation is defined with respect to the transition kernel $Q(x_0, x_0')$ of the RWMH waltz Markov chain. Then, said Markov chain is geometrically ergodic. 
\end{lemma}
\begin{proof}
    By \eqref{eq:mh-kernel} and \eqref{eq:markov-operators}, we have
    \begin{align}
        (\mathcal{P} V)(x_0) &:= \int_{\mathbb{R}^d} V(x_0') \mathcal{P}\delta_{x_0}(\diff x_0') = \int_{\mathbb{R}^d} V(x_0') K(x_0, x_0')\diff x_0' \\
        &= \int_{\mathbb{R}^d} V(x_0') \Big(\alpha(x_0, x_0') Q(x_0, x_0') + \big(1 - \bar{\alpha}(x_0)\big)\delta(x_0 - x_0')\Big)\diff x_0' \\
        &\leq  \mathbb{E}[V(x_0') \mid x_0] + V(x_0)\big(1 - \bar{\alpha}(x_0)\big) \\
        &\leq \big(\delta + (1 - \bar{\alpha}(x_0))\big) V(x_0) + C,
    \end{align}
    where we used the fact that $\alpha(x_0, x_0') \leq 1$ for all $x_0, x_0'$ in the third line, since it is a probability.
    Now, for arbitrary $\eta > 0$ such that $\delta + r + \eta < 1$, choose $R \geq R^*$ such that $C \leq \eta (1 + R^2)$, where the constants $r, R^*$ come from Assumption (A5). Then, given a compact set $S := \{x_0 \in \mathbb{R}^d : \|x_0\| \leq R\}$, we have that $C \leq \eta V(x_0)$ on $x_0 \in \mathbb{R}^d \backslash S$ and therefore by Assumption (A5), we have
    \begin{align}
        (\mathcal{P} V)(x_0) \leq 
        \begin{cases}
            &(\delta + 1)(1 + R^2) + C, \quad \text{on} \quad x_0 \in S, \\
            &(\delta + r + \eta) V(x_0), \quad \text{on} \quad x_0 \in \mathbb{R}^d \backslash S.
        \end{cases}
    \end{align}
    
    Thus, setting $\lambda_S := \delta + \eta + r < 1$ and $b_S := (\delta + 1)(1 + R^2) + C < \infty$, we see that $\mathcal{P}$ satisfies the geometric drift condition (\ref{eq:drift-condition}) and moreover, by Proposition \ref{prop:irreducible-etc}, the chain is irreducible, aperiodic and contains $S$ as a small set. Hence, by Lemma \ref{lemma:geo-erg}, the chain is geometrically ergodic.
\end{proof}

The following result establishes the geometric ergodicity of RWMH waltz under our assumptions.
\begin{proposition}[Geometric ergodicity of RWMH waltz]\label{prop:waltz-is-geo-ergodic}
    Under assumptions (A1)--(A5), the RWMH waltz Markov chain is geometrically ergodic with $V(x) = 1 + \|x\|^2$.
\end{proposition}
\begin{proof}
    By the law of total variance and using that $x_t \mid x_0 \sim \mathcal{N}\big(\alpha_t x_0, \beta_t^2 I\big)$, we have
    \begin{align}
        \mathbb{E}\big[\|x_t\|^2 \mid x_0\big] &= \big\|\mathbb{E}[x_t \mid x_0]\big\|^2 + \mathrm{tr}\big(\mathrm{Cov}[x_t \mid x_0]\big) \\
        &= \alpha_t^2 \|x_0\|^2 + d\beta_t^2.
    \end{align}
    Thus, from $V(x) = 1 + \|x\|^2$, we have
    \begin{align}
        \mathbb{E}\big[V(x_t) \mid x_0\big] = \alpha_t^2 V(x_0) + (1 - \alpha_t^2) + d\beta_t^2. \label{eq:E[V(x_t)|x_0]}
    \end{align}
    Note that $1 - \alpha_t^2 > 0$ since $\alpha_t \in (0,1)$. Similarly, we have
    \begin{align}
        \mathbb{E}\big[\|x_0'\|^2 \mid x_t\big] &= \big\|\mathbb{E}[x_0' \mid x_t]\big\|^2 + \mathrm{tr}\big(\mathrm{Cov}[x_0' \mid x_t]\big) \\
        &\stackrel{(A2,3)}{\leq} \big(A_t \|x_t\| + B_t\big)^2 + dC_t \\
        &= A_t^2 \|x_t\|^2 + 2A_t B_t \|x_t\| + B_t^2 + dC_t. \label{eq:cond-variance-bound}
    \end{align}
    Using the Peter-Paul inequality $ab \leq \frac{\varepsilon a^2}{2} + \frac{b^2}{2\varepsilon}$ for arbitrary $\varepsilon > 0$, we have
    \begin{align}
        (\ref{eq:cond-variance-bound}) &\leq A_t^2 \|x_t\|^2 + \left(\varepsilon A_t^2 \|x_t\|^2 + \frac{B_t^2}{\varepsilon}\right) + B_t^2 + dC_t \\
        &\leq (1 + \varepsilon) A_t^2 \|x_t\|^2 + \left(dC_t + (1 + \varepsilon^{-1})B_t^2\right).
    \end{align}
    Therefore we get
    \begin{align}
        \mathbb{E}\big[V(x_0') \mid x_t\big] \leq (1 + \varepsilon) A_t^2 V(x_t) + C_t', \label{eq:E[V(x_0')|x_t]}
    \end{align}
    where $C_t' := dC_t + (1 + \varepsilon^{-1})B_t^2 + (1 - (1 + \varepsilon) A_t^2)$, which is positive for small enough $\varepsilon$. Now, by the law of conditional expectation, we find that
    \begin{align}
        \mathbb{E}\big[V(x_0') \mid x_0\big] &= \mathbb{E}\big[\mathbb{E}\big[V(x_0') \mid x_t\big] \mid x_0\big] \\
        &\stackrel{(\ref{eq:E[V(x_0')|x_t]})}{\leq} (1 + \varepsilon) A_t^2 \mathbb{E}\big[V(x_t) \mid x_0\big] + C_t' \\
        &\stackrel{(\ref{eq:E[V(x_t)|x_0]})}{=} \underbrace{(1 + \varepsilon)(A_t \alpha_t)^2}_{=: \delta} V(x_0) + C_t'',
    \end{align}
    where $C_t'' := C_t' + (1 + \varepsilon) A_t^2 \big((1 - \alpha_t^2) + d\beta_t^2\big) > 0$.  By assumption (A2), we have $A_t \alpha_t < 1$ so we can set $\varepsilon$ arbitrarily small such that $\delta < 1$. Geometric ergodicity of the chain then follows from Lemma \ref{lemma-to-geometric-ergodicity}.
\end{proof}

The following result, paraphrased from \cite[Corollary 3.4]{rudolf2018perturbation}, establishes the stability of a geometrically ergodic Markov chain with respect to perturbations.
\begin{lemma}[Corollary 3.4 in \cite{rudolf2018perturbation}]\label{lemma:perturbation-bound}
    Let $\{x^{(n)}\}$ be a Metropolis-Hastings Markov chain with Markov operator $\mathcal{P}\nu := \int_{\mathbb{R}^d} K(x, \cdot) \nu(\diff x)$ that is geometric ergodic with constants $\rho < 1$, $C > 0$ and measurable function $V : \mathbb{R}^d \rightarrow [1, \infty]$. For a given measure $p_0$ define $P^n := \mathcal{P}^{(n)}p_0$. Likewise, for another measure $\tilde{p}_0$, possibly different from $p_0$, and a ``perturbed" operator $\widetilde{\mathcal{P}}\nu := \int_{\mathbb{R}^d} \widetilde{K}(x, \cdot) \nu(\diff x)$, define $\widetilde{P}^n := \widetilde{\mathcal{P}}^{(n)}\tilde{p}_0$. Then, letting
    \begin{align}
        \gamma := \sup_{x \in \mathbb{R}^d} \frac{\|K(x, \cdot) - \widetilde{K}(x, \cdot)\|_V}{V(x)} \quad \text{and} \quad \kappa := \max\Big\{\tilde{p}_0(V), \frac{b_S}{1-\lambda_S - \gamma}\Big\},
    \end{align}
    where $\tilde{p}_0(V) := \int_{\mathbb{R}^d} V(x) \tilde{p}_0(x) \diff x$ and $b_S, \lambda_S$ are coefficeints of the geometric drift condition (\ref{eq:drift-condition}), and assuming that $\lambda_S + \gamma < 1$, we have the perturbation bound
    \begin{align}
        \|P^n - \widetilde{P}^n\|_V \leq C \left(\rho^n\|p_0(\cdot) - \tilde{p}_0(\cdot)\|_V + (1-\rho^n) \frac{\gamma \kappa}{1-\rho}\right).
    \end{align}
\end{lemma}

We are now ready to prove our main theorem.

\paragraph{Proof of Theorem \ref{thm:perturbation-theory}.} First we note that the Markov chain generated by RWMH waltz under assumptions (A1)--(A5) is geometric ergodic with $V(x) = 1 + \|x\|^2$, by Proposition \ref{prop:waltz-is-geo-ergodic}. Thus, by Lemma \ref{lemma:perturbation-bound}, we have that the perturbation bound (\ref{eq:waltz-stability}) holds. Next, we relate $\gamma$ to approximation errors in the denoiser with respect to the total variation distance. By (\ref{eq:mh-kernel})--(\ref{eq:mh-kernel-approx}), we have
\begin{align}
    &\|K(x_0, \cdot) - K_\theta(x_0, \cdot)\|_V \\
    &\leq \Big\|\alpha(x_0, \cdot) \big(Q(x_0, \cdot) - Q_\theta(x_0, \cdot)\big)\Big\|_V + V(x_0)\left|\int_{\mathbb{R}^d} \alpha(x_0, z) \Big(Q(x_0, z) - Q_\theta(x_0, z)\Big) \diff z\right|.
\end{align}
For the first term, using the definition of the $V$-norm (Definition \ref{def:V-norm}) and using the fact that $\alpha(x_0, \cdot) < 1$, we have
\begin{align}
    &\Big\|\alpha(x_0, \cdot) \big(Q(x_0, \cdot) - Q_\theta(x_0, \cdot)\big)\Big\|_V \leq \left|\int_{\mathbb{R}^d} V(z) \big|Q(x_0, z) - Q_\theta(x_0, z)\big| \diff z\right| \\
    &\leq \left(\int_{\mathbb{R}^d} V(z)^2 \big|Q(x_0, z) - Q_\theta(x_0, z)\big| \diff z\right)^{\frac12} \left(\int_{\mathbb{R}^d} \big|Q(x_0, z) - Q_\theta(x_0, z)\big| \diff z\right)^{\frac12} \\
    &\leq \underbrace{\sqrt{\mathbb{E}_{Q}[V(\cdot)^2 \mid x_0] + \mathbb{E}_{Q_\theta}[V(\cdot)^2 \mid x_0]}}_{=: C(x_0)} \Big(2 \big\|Q(x_0, \cdot)- Q_\theta(x_0, \cdot)\big\|_{\mathrm{tv}}\Big)^{\frac12} ,
\end{align}
where we used H\"older's inequality in the second line. By assumption (A4), we have that $C(x_0) / V(x_0)$ is uniformly bounded. Similarly, we can bound the second term by
\begin{align}
    \left|\int_{\mathbb{R}^d} \alpha(x_0, z) \Big(Q(x_0, z) - Q_\theta(x_0, z)\Big) \diff z\right| &\leq \int_{\mathbb{R}^d} \Big|Q(x_0, z) - Q_\theta(x_0, z)\Big| \diff z \\
    &= 2 \big\|Q(x_0, \cdot)- Q_\theta(x_0, \cdot)\big\|_{\mathrm{tv}}.
\end{align}
Now, by the expressions (\ref{eq:proposal-kernel})--(\ref{eq:proposal-kernel-approx}) of the proposals $Q$ and $Q_\theta$, we have
\begin{align}
    \big\|Q(x_0, \cdot)- Q_\theta(x_0, \cdot)\big\|_{\mathrm{tv}} &= \frac12 \int_{\mathbb{R}^d} \big|Q(x_0, x_0') - Q_\theta(x_0, x_0')\big| \diff x_0' \\
    &= \frac12\int_{\mathbb{R}^d} \left|\int_{\mathbb{R}^d} p(x_t \mid x_0) \Big(p(x_0' \mid x_t) - q_\theta(x_0' \mid x_t)\Big) \diff x_t \right| \diff x_0' \\
    &\leq \int_{\mathbb{R}^d} p(x_t \mid x_0) \left(\frac12\int_{\mathbb{R}^d} \big|p(x_0' \mid x_t) - q_\theta(x_0' \mid x_t)\big| \,\diff x_0'\right) \diff x_t \\
    &= \int_{\mathbb{R}^d} p(x_t \mid x_0) \big\|p(\cdot \mid x_t)- q_\theta(\cdot \mid x_t)\big\|_{\mathrm{tv}} \diff x_t \\
    &=: E(x_0).
\end{align}
Putting this together, we establish the bound
\begin{align}
   \gamma &=  \sup_{x_0 \in \mathbb{R}^d} \left\{\frac{\|K(x_0, \cdot) - K_\theta(x_0, \cdot)\|_V}{V(x_0)}\right\} \lesssim \sup_{x_0 \in \mathbb{R}^d} \left\{\sqrt{E(x_0)} + E(x_0)\right\}.
\end{align}
Now set $\gamma_0 := 1-\lambda_S$.
By assumption (A1), we have $p_\theta(V) := \int_{\mathbb{R}^d} V(x) p_\theta(x) \diff x < \infty$, and since $\gamma < \gamma_0$, we have that $\lambda_S + \gamma < 1$, which implies $\kappa := \max\Big\{p_\theta(V), \frac{b_S}{1-\lambda_S - \gamma}\Big\} < \infty$. This completes the proof. \hfill \qedsymbol

\subsection{Acceptance probability computations}
\label{app:acceptance-probabilities}

Given a proposal kernel $Q(x_0, x_0')$, the Metropolis-Hastings accept/reject probability to sample from the posterior $p(x_0' \mid y)$ is given by
\begin{align}\label{eq:mh-prob}
    \alpha = \min\left\{1, \dfrac{p(x_0' \mid y)Q(x_0', x_0)}{p(x_0 \mid y)Q(x_0, x_0')}\right\}.
\end{align}
In this appendix, we derive the Metropolis/Hastings acceptance probabilities for diffusion waltz as it appears in Algorithms \ref{alg:random-walk-waltz} and \ref{alg:conditional-noising-waltz}.

\subsubsection{RWMH diffusion waltz}\label{app:rwmh-acceptance}

We first show that for RWMH diffusion waltz, as described in Algorithm \ref{alg:random-walk-waltz}, this acceptance probability reduces to a simple likelihood ratio, avoiding the need to evaluate prior densities. To show this, we use the following result.

\begin{lemma}
\label{lemma:reversibility}
  The RWMH diffusion waltz proposal kernel $Q(x_0, x_0')$ is reversible with respect to the prior $p_0(x_0)$, i.e.,
  \begin{align}\label{eq:reversibility}
        p_0(x_0) Q(x_0, x_0') = p_0(x_0') Q(x_0', x_0).
  \end{align}
\end{lemma}
\begin{proof}
    The RWMH diffusion waltz proposal kernel (steps 1\&2 of Algorithm \ref{alg:random-walk-waltz}) can be expressed as
    \begin{align}
        Q(x_0, x_0') := \int p(x_0' \mid x_t) p(x_t \mid x_0) \mathrm{d}x_t.
    \end{align}
    Thus, we have
    \begin{align}
        p_0(x_0) Q(x_0, x_0') &= \int p(x_0' \mid x_t) p(x_t \mid x_0) p(x_0) \mathrm{d}x_t \\
        &=  \int \frac{p(x_t \mid x_0')p(x_0')}{p_t(x_t)} p(x_t \mid x_0) p_0(x_0) \mathrm{d}x_t \\
        &= \int p(x_t \mid x_0')p_0(x_0') \frac{p(x_t \mid x_0) p_0(x_0)}{p_t(x_t)} \mathrm{d}x_t \\
        &= \int p(x_0 \mid x_t) p(x_t \mid x_0')p_0(x_0') \mathrm{d}x_t \\
        &= p_0(x_0') Q(x_0', x_0),
    \end{align}
    which establishes the reversibility of the diffusion waltz proposal kernel with respect to $p_0$.
\end{proof}

From this, we can simplify the ratio in \eqref{eq:mh-prob} as
\begin{align}\label{eq:rwmh-waltz-acceptance}
    \dfrac{p(x_0' \mid y)Q(x_0', x_0)}{p(x_0 \mid y)Q(x_0, x_0')} = \frac{p(y \mid x_0') p_0(x_0') Q(x_0', x_0)}{p(y \mid x_0) p_0(x_0)Q(x_0, x_0')} = \frac{p(y \mid x_0')}{p(y \mid x_0)},
\end{align}
proving our claim, where the first equality follows from Bayes' rule and the second follows from the reversibility property (\ref{eq:reversibility}).

\subsubsection{Conditional noising waltz}\label{app:cn-waltz-acceptance}
The conditional waltz kernel is given in full by:
\begin{align}
    &K(x_0, x_0') = P_{\text{accept}}(x_0, x_0') + P_{\text{reject}}(x_0, x_0')\delta(x_0 - x_0').
\end{align}
where
\begin{align}
    P_{\text{accept}}(x_0, x_0') &:= \int p(x_0' \mid x_t)q(x_t \mid x_0, y) \min\left\{1, \dfrac{p(y \mid x_0')\,q(x_t \mid x_0', y)\,p(x_t \mid x_0)}{p(y \mid x_0)\,q(x_t \mid x_0, y)\,p(x_t \mid x_0')}\right\} \diff x_t, \\
    P_{\text{reject}}(x_0, x_0') &:= 1 - P_{\text{accept}}(x_0, x_0').
\end{align}
We show that this kernel is reversible with respect to the posterior $p_\theta(x_0 \mid y)$, that is,
\begin{align}\label{eq:cn-kernel-reversible}
    p(x_0 \mid y)K(x_0, x_0') = p(x_0' \mid y)K(x_0', x_0).
\end{align}

To show this, we use the following lemma
\begin{lemma}
\label{lemma:pointwise-detailed-balance}
    The following identity holds for any $(x_0, x_0', x_t)$:
    \begin{align}\label{eq:pointwise-detailed-balance}
        \begin{split}
        &\left(p(x_0' \mid x_t)q(x_t \mid x_0, y) \min\left\{1, \dfrac{p(y \mid x_0')\,q(x_t \mid x_0', y)\,p(x_t \mid x_0)}{p(y \mid x_0)\,q(x_t \mid x_0, y)\,p(x_t \mid x_0')}\right\}\right) p(x_0 \mid y) \\
        &\quad = \left(p(x_0 \mid x_t)q(x_t \mid x_0', y) \min\left\{1, \dfrac{p(y \mid x_0)\,q(x_t \mid x_0, y)\,p(x_t \mid x_0')}{p(y \mid x_0')\,q(x_t \mid x_0', y)\,p(x_t \mid x_0)}\right\}\right) p(x_0' \mid y).
        \end{split}
    \end{align}
\end{lemma}
\begin{proof}
    For simplicity, let
    \begin{align}\label{eq:r1}
        r := \dfrac{p(y \mid x_0')\,q(x_t \mid x_0', y)\,p(x_t \mid x_0)}{p(y \mid x_0)\,q(x_t \mid x_0, y)\,p(x_t \mid x_0')}.
    \end{align}
    When $r < 1$, the left hand side and right hand side of \eqref{eq:pointwise-detailed-balance} reads, respectively,
    \begin{align}
        \text{LHS} &= p(x_0' \mid x_t)q(x_t \mid x_0, y) p(x_0 \mid y) \, r \\
        \text{RHS} &= p(x_0 \mid x_t)q(x_t \mid x_0', y) p(x_0' \mid y).
    \end{align}
    Thus, for equality (\ref{eq:pointwise-detailed-balance}) to hold, we need
    \begin{align}\label{eq:r2}
        r = \frac{p(x_0 \mid x_t)q(x_t \mid x_0', y) p(x_0' \mid y)}{p(x_0' \mid x_t)q(x_t \mid x_0, y) p(x_0 \mid y)}.
    \end{align}
    Now, we have
    \begin{align}
    p(x_0 \mid x_t) = \frac{p(x_t \mid x_0) p_0(x_0)}{p_t(x_t)}, \qquad p(x_0' \mid y) = \frac{p(y \mid x_0') p_0(x_0')}{p(y)},
    \end{align}
    by Bayes' rule and substituting this into \eqref{eq:r2}, we get
    \begin{align}
        (\ref{eq:r2}) &= \frac{p(x_t \mid x_0) p_0(x_0) \cancel{p_t(x_t)}}{p(x_t \mid x_0') p_0(x_0') \cancel{p_t(x_t)}} \times \frac{q(x_t \mid x_0', y)}{q(x_t \mid x_0, y)} \times 
        \frac{p(y \mid x_0') p_0(x_0') \cancel{p(y)}}{p(y \mid x_0) p_0(x_0) \cancel{p(y)}} \\
        &=  \frac{p(x_t \mid x_0) q(x_t \mid x_0', y) p(y \mid x_0') \cancel{p_0(x_0) p_0(x_0')}}{p(x_t \mid x_0') q(x_t \mid x_0, y) p(y \mid x_0) \cancel{p_0(x_0') p_0(x_0)}},
    \end{align}
    which agrees with the expression in \eqref{eq:r1}, and therefore the equality (\ref{eq:pointwise-detailed-balance}) holds. By symmetry, (\ref{eq:pointwise-detailed-balance}) also holds in the case $r \geq 1$.
\end{proof}

By Lemma \ref{lemma:pointwise-detailed-balance}, since identity (\ref{eq:pointwise-detailed-balance}) holds pointwise in $x_t$, it also holds when we integrate this out, which gives us
\begin{align}
    p(x_0 \mid y)P_{\text{accept}}(x_0, x_0') = p(x_0' \mid y)P_{\text{accept}}(x_0', x_0).
\end{align}
Trivially, we also have
\begin{align}
    \delta(x_0 - x_0') p_\theta(x_0 \mid y) P_{\text{reject}}(x_0, x_0') = \delta(x_0' - x_0) p_\theta(x_0' \mid y)P_{\text{reject}}(x_0', x_0),
\end{align}
thus combining this, we have that the conditional waltz kernel $K(x_0, \cdot)$ is reversible with respect to $p(x_0 \mid y)$, i.e., \eqref{eq:cn-kernel-reversible} holds.

\begin{remark}
As a sanity check, the RWMH waltz acceptance probability (\ref{eq:rwmh-waltz-acceptance}) follows from the conditional noising waltz acceptance probability (\ref{eq:r1}), by setting $q(x_t \mid x_0, y) = p(x_t \mid x_0)$.
\end{remark}

\section{Conditional denoising waltz}\label{app:conditional-denoising}
A key modelling choice in diffusion waltz when adding information about the observation $y$ is whether to add it in the noising leg of SDEdit, or the denoising leg. In conditional noising waltz, we added this information in the noising leg of SDEdit. Hence naturally, we may ask what happens when we add it in the denoising leg, which leads to what we call the {\em conditional denoising waltz} (Algorithm~\ref{alg:appendix-conditional-denoising}).
We note however, that this framework is not new: instances of this approach have appeared in the literature, e.g. DAPS~\citep{zhang2025improving},  RePS~\citep{ahmed2025solving} and Flower~\citep{pourya2026flower}, may all be understood as being derived from this general framework. Below, we clarify the advantages and disadvantages of conditional noising vs denoising.

\paragraph{Where conditional denoising wins over conditional noising.} Unlike RWMH or conditional noising waltz, one can show that the conditional denoising proposal (Steps 1--2 in Algorithm~\ref{alg:appendix-conditional-denoising}) is itself reversible with respect to the posterior $p(x_0 \mid y)$, so acceptance is automatic and no MH correction is required. On the other hand, since conditional noising waltz requires an MH step to ensure posterior correctness, not all samples are accepted, leading to sample inefficiency. In particular, this can be problematic when the posterior is highly peaked, which may lead to low acceptance rates and very slow mixing.

\paragraph{Where conditional denoising loses over conditional noising.}
A key challenge with conditional denoising, is precisely how to propose a sample from the intractable conditional denoising kernel $p(x_0 \mid x_t, y)$ in Step 2 of Algorithm~\ref{alg:appendix-conditional-denoising}. Taking DAPS as an example, it uses the unadjusted Langevin algorithm to sample from $p(x_0 \mid x_t, y)$, which requires its score, decomposed as:
\begin{align}
    \nabla_{x_0} \log p(x_0 \mid x_t, y) = \nabla_{x_0} \log p(y \mid x_0) + \nabla_{x_0} \log p(x_0 \mid x_t).
\end{align}
This leads to several problems, in particular,
\begin{itemize}
    \item The term $\nabla_{x_0} \log p(x_0 \mid x_t)$ is intractable and therefore requires a heuristic approximation of the form $p(x_0 \mid x_t) \approx \mathcal{N}\big(\hat{x}_0(x_t) \mid x_t, r_t^2 I\big)$, where $\hat{x}_0(x_t)$ is an estimate of $x_0$ from $x_t$, e.g., using Tweedie's formula or solving the flow matching ODE, and $r_t^2$ is an ad-hoc variance hyperparameter that is tuned using validation data.
    \item In practice, using the true observation variance in the term $\nabla_{x_0} \log p(y \mid x_0)$ makes the Langevin algorithm unstable, leading to the introduction of a ``pseudo" observation variance hyperaparameter, also to be tuned with the validation data (see Appendix F.2 in \cite{zhang2025improving}).
    \item Moreover, the likelihood score $\nabla_{x_0} \log p(y \mid x_0)$ requires gradients through the forward operator.
\end{itemize}

Altogether, these approximations (i) compound to prevent sampling from the posterior accurately, and (ii) introduce many hyperparameters to tune. This limitation is known in the literature, e.g., \cite{zheng2025inversebench} observes that DAPS performs poorly on some PDE inverse problems, which we also observe in our Darcy problem. \cite{karan2025reguidance} further observes that DAPS is prone to producing highly off-manifold samples on inpainting problems.

In contrast, conditional noising waltz does not need any heuristics that change the target distribution, allows non-differentiable forward operators, and ensures correctness (up to SDE discretisation error) due to the MH step.

\begin{figure}[t]
\centering
\begin{minipage}[t]{0.52\textwidth}
\begin{algorithm}[H]
\caption{\small Conditional noising waltz (ours)}
\begin{algorithmic}[1]
\small
    \State Propose $x_t \sim q(x_t \mid x_0, y)$ for a chosen kernel $q$
    \State Denoise $x_0' \sim p(x_0 \mid x_t)$
    \State Accept $(x_t, x_0')$ with probability
    \Statex $\alpha = \min\left\{1, \dfrac{p(y \mid x_0')\,q(x_t \mid x_0', y)\,p(x_t \mid x_0)}{p(y \mid x_0)\,q(x_t \mid x_0, y)\,p(x_t \mid x_0')}\right\}$
    \Statex (Set $x_0 \leftarrow x_0'$ if accepted, else keep $x_0$)
\end{algorithmic}
\label{alg:appendix-conditional-noising}
\end{algorithm}
\end{minipage}
\hfill
\begin{minipage}[t]{0.46\textwidth}
\begin{algorithm}[H]
\caption{\small Conditional denoising waltz}
\begin{algorithmic}[1]
\small
    \State Add noise $x_t \sim p(x_t \mid x_0)$ via interpolant
    \State Denoise $x_0' \sim p(x_0 \mid x_t, y)$
    \State Accept $x_0'$ unconditionally and set $x_0 \leftarrow x_0'$
\end{algorithmic}
\label{alg:appendix-conditional-denoising}
\label{alg:rwmh-waltz}
\end{algorithm}
\end{minipage}
\end{figure}

\section{Statistical linearisation and ensemble Kalman update rules}\label{app:ensemble-kalman}
Here, we provide details on the statistical linearisation procedure to derive the ensemble Kalman conditional noising (EKCN) kernel. The essence of statistical linearisation is to seek a linear approximation to a nonlinear function $\mathcal{A}(x) \approx Ax + b$ that is a best fit in terms of least squares \citep{zheng2024ensemble}, i.e., given an ensemble $\{x^{(j)}\}_{j=1}^J$
\begin{align}
    (A, b) = \argmin_{A, b}\left\{\frac{1}{J}\sum_{j=1}^J\big\|\mathcal{A}(x^{(j)}) - \big(Ax^{(j)} + b\big)\big\|^2\right\}
\end{align}
This gives us
\begin{align}
    A := (C^{xy})^\top (C^{xx})^{-1}, \qquad b := \overline{\mathcal{A}(x)} - A\bar{x},
\end{align}
where
\begin{align}
    &\bar{x} := \frac{1}{J}\sum_{j=1}^J x^{(j)}, \qquad \overline{\mathcal{A}(x)} := \frac{1}{J}\sum_{j=1}^J \mathcal{A}(x^{(j)})\\
    &C^{xx} := \frac{1}{J}\sum_{i,j=1}^J \big(x^{(i)} - \bar{x}\big)\big(x^{(j)} - \bar{x}\big)^\top \qquad C^{xy} := \frac{1}{J}\sum_{i,j=1}^J \big(x^{(i)} - \bar{x}\big)\big(\mathcal{A}(x^{(j)}) - \overline{\mathcal{A}(x)}\big)^\top. \label{eq:empirical-covariances}
\end{align}

A consequence of this is that we can approximate the Jacobian of $\mathcal{A}$ as $D\mathcal{A}(x) \approx (C^{xy})^\top (C^{xx})^{-1}$, which can be computed without explicitly taking derivatives. Thus, we can use this to solve optimisation problems in a derivative-free manner. For example, if we consider the objective
\begin{align}
    U(x) = \frac{1}{2} \|y - \mathcal{A}(x)\|_\Gamma^2,
\end{align}
where $\|x\|_A := x^\top A^{-1} x$,
its gradient can be approximated as
\begin{align}
    \nabla_x U(x) = D^\top \mathcal{A}(x) \Gamma^{-1} \big(\mathcal{A}(x) - y\big) \approx (C^{xx})^{-1} C^{xy} \Gamma^{-1} \big(\mathcal{A}(x) - y\big),
\end{align}
and we can consider gradient descent with this approximation. We can also derive analogues of  more sophisticated solvers such as Levenberg-Marquardt, as we show next.

\subsection{Ensemble Kalman update rule and the Levenberg-Marquardt solver}\label{app:ensemble-kalman}

We closely follow the presentation in \cite[Chapter 13]{sanz2023inverse} for the derivations of the ensemble Kalman variant of the Levenberg-Marquardt (LM) solver. The derivation largely follow from the following simple lemma:

\begin{lemma}[\cite{sanz2023inverse}, Lemma 13.3]\label{lemma:kalman-update}
The following identity holds
\begin{equation}\label{eq:least-squares}
\frac{1}{2}\|y - Ax\|_{\Gamma}^2 + \frac{1}{2}\|x - m\|_{C}^2 = \frac{1}{2}\|x - \mu\|_{\Sigma}^2 + \beta,
\end{equation}
where $\beta$ is a constant independent of $x$, and
\begin{align}
\mu &:= m + K(y - Am), \label{eq:kalman-mu}\\
\Sigma &:= (I - KA)C, \label{eq:kalman-sigma}
\end{align}
where $K$ is the {\bf Kalman gain matrix}, given by
\begin{equation}
K = C A^\top (ACA^\top + \Gamma)^{-1}.
\end{equation}
\end{lemma}

Equations (\ref{eq:kalman-mu})--(\ref{eq:kalman-sigma}) define the {\bf Kalman update rule}, which give us closed form expressions for the solution to the regularised least squares problem, given by the LHS of \eqref{eq:least-squares}, and the associated curvature at that minima. 

The Levenberg-Marquardt algorithm seeks to minimise the data misfit loss
\begin{align}\label{eq:data-misfit}
    \mathcal{J}(x) = \frac{1}{2}\|y - \mathcal{A}(x)\|_{\Gamma}^2,
\end{align}
and for a learning rate $h>0$, proceeds by iterating
\begin{align}\label{eq:lm-iteration}
    x_{n+1} = x_n + g_n(h),
\end{align}
where $g_n(h)$ is a minima of the least squares problem
\begin{align}\label{eq:lm-least-squares}
    g_n(h) = \argmin_v\left\{ \frac{1}{2}\big\|y - \mathcal{A}(x_n) - D\mathcal{A}(x_n)  v\big\|_{\Gamma}^2 + \frac{1}{2h}\big\|v\big\|_{C}^2\right\},
\end{align}
for some PSD matrix $C$. This may be interpreted as minimising $\frac12 \big|y - \mathcal{A}(x_n) - D\mathcal{A}(x_n)  v\big|_{\Gamma}^2$, while restricting the search space of $v$ to a ball $\{v : \|v\|_{C} \leq \delta\}$ for some $\delta$ associated to $h$, i.e., minimise within a {\em trust region}.

Invoking Lemma \ref{lemma:kalman-update}, we get
\begin{align}
    v_n(h) = K(h) (y - \mathcal{A}(x_n)),
\end{align}
where the Kalman gain is given by
\begin{align}\label{eq:lm-kalman-gain}
    K(h) := hC D^\top \mathcal{A}(x_n)\left(hD \mathcal{A}(x_n) \,C\, D^\top \mathcal{A}(x_n) + \Gamma \right)^{-1}.
\end{align}

Now recall that by statistical linearisation, given a cloud of particles $\{x^{(j)}\}_{j=1}^J$, we have that
\begin{align}
    \mathcal{A}(x) &\approx (C^{xy})^\top (C^{xx})^{-1}(x - \bar{x}) + \overline{\mathcal{A}(x)}, \label{eq:A-stat-lin}\\
    D\mathcal{A}(x) &\approx (C^{xy})^\top (C^{xx})^{-1}. \label{eq:DA-stat-lin}
\end{align}
Since $C$ in \eqref{eq:lm-least-squares} is arbitrary, we set $C = C^{xx}$. This implies
\begin{align}
    C^{xy} \stackrel{(\ref{eq:empirical-covariances})}{=} CD^\top\mathcal{A}(x),
\end{align}
and
\begin{align}
    C^{yy} &:= \frac{1}{J}\sum_{i,j=1}^J \big(\mathcal{A}(x^{(i)}) - \overline{\mathcal{A}(x)}\big)\big(\mathcal{A}(x^{(j)}) - \overline{\mathcal{A}(x)}\big)^\top \\
    &\stackrel{(\ref{eq:A-stat-lin})}{=} \frac{1}{J}\sum_{i,j=1}^J (C^{xy})^\top (C^{xx})^{-1} (x^{(i)} - \bar{x})(x^{(j)} - \bar{x})^\top (C^{xx})^{-1} C^{xy} \\
    &\stackrel{(\ref{eq:empirical-covariances})}{=} (C^{xy})^\top (C^{xx})^{-1} C_{xx} (C^{xx})^{-1} C^{xy} \\
    &\stackrel{(\ref{eq:DA-stat-lin})}{\approx} D\mathcal{A}(x)CD^\top\mathcal{A}(x).
\end{align}
Thus, we can approximate the Kalman gain (\ref{eq:lm-kalman-gain}) in a gradient-free manner using ensembles as
\begin{align}\label{eq:lm-kalman-gain-ensemble}
    K(h) \approx h C^{xy} \left(hC^{yy} + \Gamma\right)^{-1} = C^{xy} \left(C^{yy} + h^{-1}\Gamma\right)^{-1}.
\end{align}
In practice, one iterates \eqref{eq:lm-iteration} for an ensemble of particles $\{x_n^{(j)}\}_{j=1}^J$ in parallel and at each time step $n$, the Kalman gain (\ref{eq:lm-kalman-gain-ensemble}) is computed using the ensemble $\{x_n^{(j)}\}_{j=1}^J$.

\subsubsection{Details on the EKCN kernel}\label{app:ekcn-kernel}
\begin{figure}[t]
    \centering
    \includegraphics[width=1.0\textwidth]{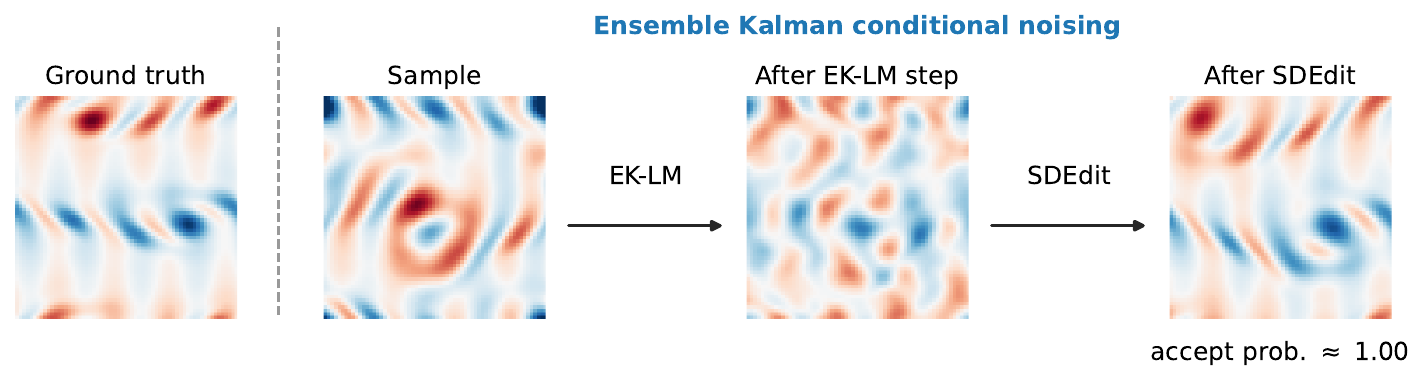}
    \caption{Illustration of the ensemble Kalman conditional noising diffusion waltz (DW-EKCN). This applies a single step of ensemble Kalman Levenberg-Marquardt (EK-LM) update to minimise data misfit, followed by applying SDEdit to project it back onto the data manifold.}
    \label{fig:ekcn-illustration}
\end{figure}

We use the ensemble Kalman variant of the LM update rule to define our ensemble Kalman conditional noising (EKCN) kernel $q(x_t \mid x_0, y)$. We split this into two steps:
\begin{enumerate}
\item For fixed $h>0$, apply a single ensemble Kalman LM update to $x_0$:
\begin{align}\label{eq:eklm-update}
    \tilde{x}_0 = x_0 + K(h) (y - \mathcal{A}(x_0)),
\end{align}
where $K(h)$ is computed using \eqref{eq:lm-kalman-gain-ensemble}.
\item Add noise via the interpolant
\begin{align}
    x_t = \alpha_t \tilde{x}_0 + \beta_t x_1, \quad x_1 \sim p_1.
\end{align}
\end{enumerate}
Combining this with the denoising step in diffusion waltz
\begin{enumerate}[start=3]
  \item Denoise $x_0' \sim p(x_0 \mid x_t)$,
\end{enumerate}
the full conditional noising waltz proposal kernel $Q(x_0, x_0')$ may be understood as first applying an ensemble Kalman update to minimise the data misfit (\ref{eq:data-misfit}) (step 1); however, since without prior regularisation, this is likely to push the particle off-manifold, this is corrected by applying SDEdit \cite{mengsdedit} (steps 2-3), which keeps it on-manifold (see Figure \ref{fig:ekcn-illustration} for an illustration).

In practice, we run $J$ MCMC chains in parallel and the Kalman gain $K(h)$ at each step is computed using the ensemble. However, when the observation dimension is high, the matrix inverse in \eqref{eq:lm-kalman-gain-ensemble} is expensive to compute. Following a standard trick used in ensemble Kalman filters \cite{evensen2003ensemble}, we use the pushthrough identity identity $V (V^T V + \lambda I)^{-1} = (V V^T + \lambda I)^{-1} V$ to reduce this complexity.
Letting $\Gamma = \sigma_y^2 I$, $C^{xy} = U^\top V$ and $C^{yy} = V^\top V$, where
\begin{align}
    U_j = \frac{1}{\sqrt{J}}(x_0^{(j)} - \bar{x}_0), \qquad V_j = \frac{1}{\sqrt{J}}(\mathcal{A}(x_0^{(j)}) - \overline{\mathcal{A}(x_0)}),
\end{align}
we have
\begin{align}
    K(h) &\stackrel{(\ref{eq:lm-kalman-gain-ensemble})}{\approx} U^\top V \left(V^\top V + (\sigma_y^2 / h) I\right)^{-1} \\
    &=  U^\top \left(V V^\top + (\sigma_y^2 / h) I\right)^{-1} V. \label{eq:lm-kalman-gain-ensemble-reduced}
\end{align}
Noting that the matrix inverse in \eqref{eq:lm-kalman-gain-ensemble-reduced} now has size $J \times J$, and since the ensemble size $J$ is a hyperparameter that one can choose freely, the computation of \eqref{eq:lm-kalman-gain-ensemble-reduced} can be made tractable.

We now make a remark that in the computation of the acceptance probability 
\begin{align}
    \alpha = \min\left\{1, \dfrac{p(y \mid x_0')\,q(x_t \mid x_0', y)\,p(x_t \mid x_0)}{p(y \mid x_0)\,q(x_t \mid x_0, y)\,p(x_t \mid x_0')}\right\},
\end{align}
we {\em use the same Kalman gain $K(h)$ in the computation of $q(x_t \mid x_0', y)$ and $q(x_t \mid x_0, y)$} to ensure that the same kernel $q$ is used in both the numerator and denominator. More precisely, given an ensemble $\{x_0^{(j)}\}_{j=1}^J$, we first compute $K(h)$ using this ensemble and compute
\begin{align}
    q(x_t^{(j)} \mid x_0^{(j)}, y) &= \mathcal{N}\Big(x_t^{(j)} \mid \alpha_t \big(x_0^{(j)} + K(h) \big(y - \mathcal{A}(x_0^{(j)})\big)\big), \beta_t^2 C\Big) \label{eq:cond-noise-forward} \\
    q(x_t^{(j)} \mid x_0^{'(j)}, y) &= \mathcal{N}\Big(x_t^{(j)} \mid \alpha_t \big(x_0^{'(j)} + K(h) \big(y - \mathcal{A}(x_0^{'(j)})\big)\big), \beta_t^2 C\Big), \label{eq:cond-noise-reverse}
\end{align}
for {\em the same $K(h)$}, i.e., we do not recompute it in (\ref{eq:cond-noise-reverse}) using the updated samples $\{x_0^{'(j)}\}_{j=1}^J$.

\begin{remark}
    The interacting particle-style update in equations (\ref{eq:cond-noise-forward})–(\ref{eq:cond-noise-reverse}) subtly breaks exactness of the method due to the dependence of the proposal on the law of the particles. Methods exist to overcome this, e.g., splitting particles into two groups and updating one group using information from the other \cite{goodman2010ensemble}; however, in practice, we found that simply using all the ensemble members yield faster convergence and better empirical performance; see Table~\ref{tab:ekcn_comparison}.
\end{remark}

\begin{table}[t]
    \centering
    \begin{tabular}{lccc}
    \toprule
    & Rel L2 $\downarrow$ & CRPS $\downarrow$ & SSR $\rightarrow 1$ \\
    \midrule
    Split-EKCN & $0.463 \pm 0.138$ & $0.216 \pm 0.101$ & $1.36 \pm 0.46$ \\
    EKCN       & {\boldmath$0.435 \pm 0.119$} & {\boldmath$0.208 \pm 0.098$} & {\boldmath$0.95 \pm 0.28$} \\
    \bottomrule
    \end{tabular}
    \caption{Comparison of Split-EKCN and EKCN on the Navier-Stokes high noise + high nonlinearity problem. We run 100 chains in parallel, running 250 MCMC steps in total; metrics are computed using the final states of all chains. For Split-EKCN, we use a 50/50 split of the chains. We find that despite the inexactness, the original EKCN yields better results than the split variant.}
    \label{tab:ekcn_comparison}
\end{table}

\section{Adaptive hyperparameter tuning}
\label{app:adaptive-tuning}

We consider Robbins-Monro method to adaptively tune the hyperparameters $t \in (0, 1)$ (the noising time used in waltz) and $h > 0$ (the Levenberg-Marquardt step size) \citep{andrieu2008tutorial}. This reads
\begin{align}
    \text{logit}(t_{n+1}) &= \mathtt{clip}\big(\text{logit}(t_n) + \eta_n(\alpha_n - \alpha^*)\big), \\
    \log(h_{n+1}) &= \mathtt{clip}\big(\log(h_n) + \eta_n(\alpha_n - \alpha^*)\big), 
\end{align}
where $\alpha^*$ is a target acceptance rate, $\alpha_n$ is the instantaneous acceptance rate, and $\eta_n > 0$ is a (possibly decaying) step-size, all specified by the users. Clipping is applied e.g. to prevent $t$ from being driven down to 0.



In general, we find that for conditional noising waltz, adaptively tuning the hyperparameters starting from high $t, h$ improves the performance. Intuitively, this is because the LM update in \eqref{eq:eklm-update} makes large jumps early in the iteration, requiring a larger noising time $t$ to project the proposal $\tilde{x}_0$ back onto the data manifold. However, as the chains converge, the updates become smaller, requiring smaller $t$. Robbins-Monro automatically drives $t$ down to smaller values as MCMC progresses, as acceptance rates decrease when the chains have converged to high likelihood regions and smaller ``edits" become necessary for higher acceptance.

For the choice of learning rate $\eta_n$, we use either a constant learning rate with hard-thresholding ($t$/$h$ pin at their lower bounds after relaxation) or a decaying learning rate, e.g., $\eta_n = n^{-2/3}$ to ensure reversibility. In our experiments with EKCN waltz, we find that tuning all chains simultaneously with a constant learning rate+thresholding, and using $\alpha_n =$ \emph{the fraction of chains (out of $J$) accepted at step $n$}, to work slightly better than adapting the hyperparameters of each chain separately. For gradient-based conditional noising waltz, we default to a decaying learning rate with independent hyperparameters, using $\alpha_n \in \{0, 1\}$ depending on whether the chain at step $n$ was accepted (1) or rejected (0).

\section{Experimental details}
\label{app:experiment-details}
In this appendix, we provide further details of our experiments in Section \ref{sec:experiments}.

\subsection{Metrics}\label{app:metricx}
To evaluate the performance of the posterior sampling methods, we draw $J$ samples $\{x_{0,j}\}_{j=1}^J$ from the approximate posterior $p(x_0 \mid y)$ produced by each method and compare them against the ground truth $x_0^\dagger$. We report the following metrics, each of which captures a different aspect of sample quality: accuracy of the point estimate, distributional fit, and calibration of the uncertainty.

\paragraph{Relative $\ell_2$ (Rel-$\ell_2$).}
The Rel-$\ell_2$ error measures how close the ensemble mean $\bar{x}_0$ is to the ground truth, normalized by the norm of the ground truth itself. It is a standard measure of reconstruction accuracy and is agnostic to the spread of the posterior samples.
\begin{align}
    \mathtt{RelL2} = \frac{\| \bar{x}_0 - x_0^\dagger\|_{L^2}}{\|x_0^\dagger\|_{L^2}}, \quad \text{where} \quad \bar{x}_0 = \frac{1}{J} \sum_{j=1}^J x_{0,j}
\end{align}
Lower values indicate that the posterior mean is closer to the true signal.

\paragraph{Continuous ranked probability score (CRPS).}
Unlike Rel-$\ell_2$, CRPS is a proper scoring rule that evaluates the full ensemble rather than just its mean. It rewards both accuracy (samples close to $x_0^\dagger$) and sharpness (low spread among samples), while penalizing ensembles that are either biased or overly diffuse.
\begin{align}
   \mathtt{CRPS} =  \frac{1}{J}\sum^{J}_{j=1} \| x_0^{(j)} - x_0^\dagger \|_{L^1} -
   \frac{1}{2J(J-1)}\sum^{J}_{i,j=1}\| x_0^{(i)} - x_0^{(j)} \|_{L^1} .
\end{align}
Lower CRPS values indicate a better-calibrated and more accurate ensemble.

\paragraph{Spread skill ratio (SSR).}
The SSR assesses whether the spread of the posterior ensemble is consistent with its actual error, i.e., whether the uncertainty estimates are well calibrated. The numerator captures the average ensemble variance (spread), while the denominator captures the squared error of the ensemble mean (skill).
\begin{align}
    \mathtt{SSR} =\sqrt{\left(\frac{J + 1}{J}\right) \frac{\frac{1}{J}\sum_{j=1}^J \| x_0^{(j)} - \bar{x}_0\|_{L^2}^2}{\|\frac{1}{J}\sum_{j=1}^J x_0^{(j)} - x_0^\dagger\|_{L^2}^2}},
\end{align}
An SSR close to $1$ indicates that the ensemble spread matches the actual estimation error (i.e., the posterior is well calibrated). Values of $\mathtt{SSR} < 1$ indicate an overconfident (underdispersed) posterior, while $\mathtt{SSR} > 1$ indicates an overdispersed posterior.

\subsection{Posterior accuracy evaluation}
In this section, we consider two experiments to verify the diffusion waltz's ability to recover posteriors accurately. The first example is a low-dimensional checkerboard

\subsubsection{Checkerboard inverse problem}\label{app:checkerboard}
We consider the same setting used in \cite{mammadov2026variational} for the checkerboard inverse problem. For the flow matching velocity, we use a ``closed form" version obtained by importance sampling:

\begin{align}
    b(t, x_t) := &\iint_{\mathbb{R}^2} \left(\dot{\alpha}_t x_0 + \dot{\beta}_t x_1\right) p(x_0, x_1 \mid x_t) \diff x_0 \diff x_1 \\
    &= \frac{1}{Z}\iint_{\mathbb{R}^2} \left(\dot{\alpha}_t x_0 + \dot{\beta}_t x_1\right) p(x_t \mid x_0, x_1)p_0(x_0) p_1(x_1) \diff x_0 \diff x_1 \\
    &= \frac{1}{Z}\iint_{\mathbb{R}^2} \left(\dot{\alpha}_t x_0 + \dot{\beta}_t x_1\right) \delta(x_t - (\alpha_t x_0 + \beta_t x_1)) p_0(x_0) p_1(x_1) \diff x_0 \diff x_1 \\
    &= \frac{1}{Z \beta_t^2}\iint_{\mathbb{R}^2} \left(\dot{\alpha}_t x_0 + \dot{\beta}_t x_1\right) \delta\left(x_1 - \frac{x_t -\alpha_t x_0}{\beta_t}\right) p_0(x_0) p_1(x_1) \diff x_0 \diff x_1 \\
    &= \frac{1}{Z \beta_t^2}\int_{\mathbb{R}^2} \left(\dot{\alpha}_t x_0 + \frac{\dot{\beta}_t(x_t -\alpha_t x_0)}{\beta_t}\right) p_1\left(\frac{x_t -\alpha_t x_0}{\beta_t}\right)p_0(x_0) \diff x_0 \\
    &\approx \frac{1}{Z \beta_t^2} \sum_{n=1}^N \left(\dot{\alpha}_t x_0^{(n)} + \frac{\dot{\beta}_t\big(x_t -\alpha_t x_0^{(n)}\big)}{\beta_t}\right) p_1\left(\frac{x_t -\alpha_t x_0^{(n)}}{\beta_t}\right), \,\, x_0^{(n)} \stackrel{\text{i.i.d.}}{\sim} p_0(x_0),
\end{align}
where we use a Gaussian reference, i.e., $p_1(x) = \mathcal{N}(x \mid 0, I)$, and the normalising constant reads
\begin{align}
    Z &= \iint_{\mathbb{R}^2} p(x_t \mid x_0, x_1) p_0(x_0) p_1(x_1) \diff x_0 \diff x_1 \\
      &= \frac{1}{\beta_t^2}\int_{\mathbb{R}^2} p_1\left(\frac{x_t -\alpha_t x_0}{\beta_t}\right) p_0(x_0) \diff x_0 \\
      &\approx \frac{1}{\beta_t^2} \sum_{m=1}^N p_1\left(\frac{x_t -\alpha_t x_0^{(m)}}{\beta_t}\right), \,\, x_0^{(m)} \stackrel{\text{i.i.d.}}{\sim} p_0(x_0).
\end{align}

Putting this together, we have
\begin{align}
b(t,x_t) \approx \frac{\sum_{n=1}^N \left(\dot\alpha_t x_0^{(n)} + \dot\beta_t\, x_1^{(n)}(x_t)\right) p_1\big(x_1^{(n)}(x_t)\big)}{\sum_{m=1}^N p_1\big(x_1^{(m)}(x_t)\big)}, \qquad x_1^{(n)}(x_t) := \frac{x_t-\alpha_t x_0^{(n)}}{\beta_t}.
\end{align}

For the MFM denoiser, we use self-distillation with the mean flow loss (see \citep{potaptchik2026meta} for details).

For the baseline, we consider MMPS \citep{rozet2024learning} on this problem, which improves over DPS \citep{chung2022diffusion} by taking second order moment into account when approximating the denoiser, i.e., they consider $p(x_0 \mid x_t) \approx \mathcal{N}\big(x_0 \mid \mathbb{E}[x_0 \mid x_t], \mathbb{V}[x_0 \mid x_t]\big)$, where $\mathbb{V}[x_0 \mid x_t]$ is the covariance of $p(x_0 \mid x_t)$, which also admits a closed-form expression in terms of the score/drift. An advantage of MMPS over DPS is that guidance strength is purely controlled by the amount of observation noise, thus no ad-hoc tuning of guidance strength is necessary, making it suitable for this setting.

\subsubsection{Gaussian process regression}
\label{app:gpr}
In the second experiment to verify posterior accuracy, we test conditional noising waltz's ability to recover the posterior in a standard Gaussian process (GP) regression problem. We use a Mat\'ern-5/2 Gaussian prior with lengthscale = 0.1 on a $64 \times 64$ grid and observe $64$ random point locations with observation noise $\sigma_y = 0.1$. We consider (i) gradient-based conditional noising waltz using the Levenberg-Marquardt update rule (DW-LM), and (ii) EKCN diffusion waltz (DW-EKCN). As our guidance-based baseline, we again consider MMPS, in addition to a reference obtained by resampling the true GP posterior, serving as a "best achievable" result. For the conditional noising waltz, we consider adaptive tuning of hyperparameters (Appendix \ref{app:adaptive-tuning}) intialised at $t=0.7$ with decaying step-size (with $\eta_n = n^{-0.6}$) and $t$ clipped to between 0.05 and 0.7. For the Levenberg-Marquardt learning rate, we initialised at $h=1.0$ for DW-LM and $h=0.1$ for DW-EKCN, which lead to better acceptance rates throughout.
To isolate the method, we considered an exact denoiser, obtained by considering the mirror interpolant $p_0 = p_1 = \mathcal{N}(0, \mathcal{C})$ (our GP prior) and using \eqref{eq:exact-denoiser}.

\begin{figure}[H]
    \centering
    \includegraphics[width=1.0\textwidth]{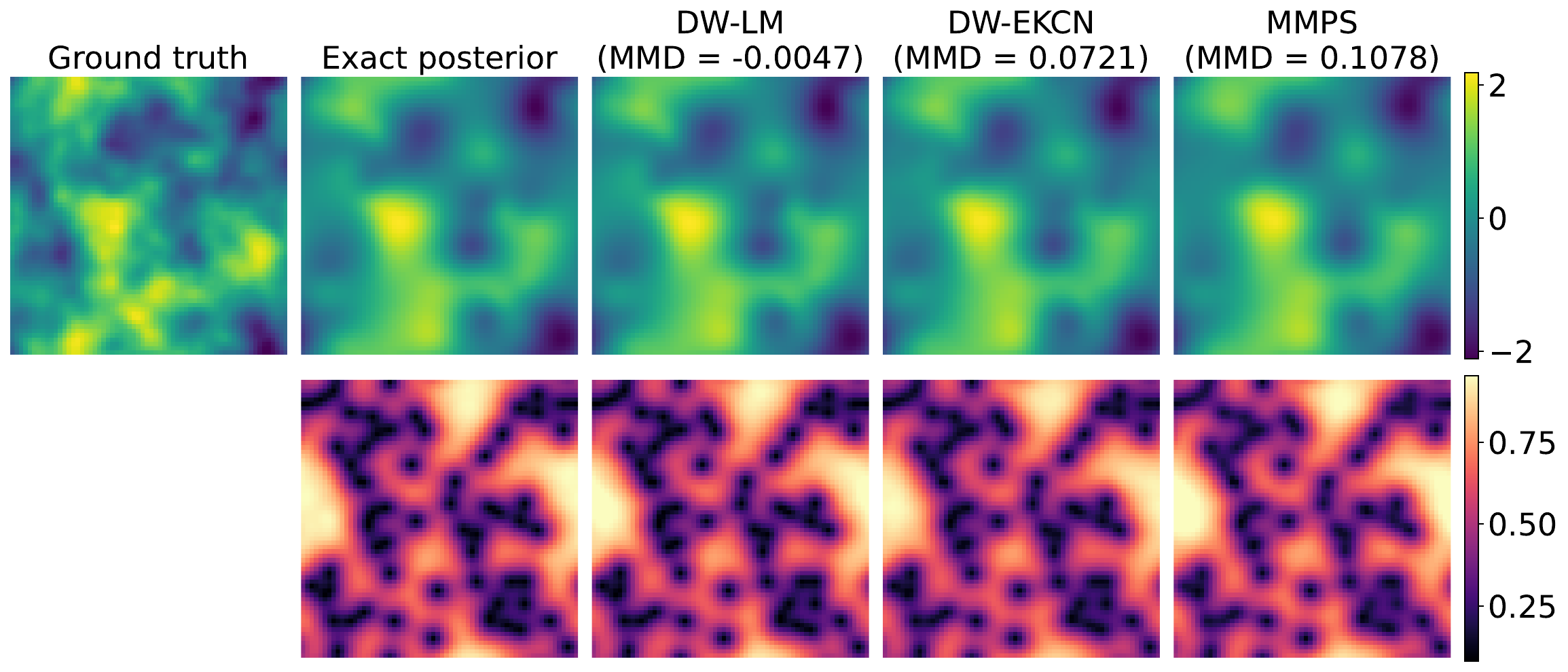}
    \caption{Visualisation of results on Gaussian process regression achieved (a) via exact Gaussian computation, (b) using conditional noising waltz, and (c) MMPS.}
    \label{fig:gp-illustration}
\end{figure} 

We plot the results in Figure~\ref{fig:gp-illustration} and display the corresponding metrics in Table~\ref{tab:gp-metrics}, where we ran $1000$ chains in parallel for a total of $2000$ MCMC steps and used the $1000$ samples at the final step to evaluate results --- in general, we find that due to low acceptance rates once chains converge, it is more effective to run multiple chains in parallel (especially with massive parallelisation enabled by modern GPUs) and use the final ensemble for evaluation rather than running a single long chain and compute statistics from the chain. For MMPS, we also used 1000 independent samples for evaluation.
The metrics used were: relative mean and covariance errors posterior (the latter is computed using the Frobenius norm), MMD \citep{gretton2012kernel} and the sliced Wasserstein distance \citep{bonneel2015sliced}; all computed relative to the exact GP posterior.

While visual results for all methods look similar in Figure~\ref{fig:gp-illustration}, Table~\ref{tab:gp-metrics} shows that both conditional noising waltz methods outperform MMPS on all metrics. In particular, DW-LM achieve near-optimal performance, reaching the accuracy of the GP posterior resampling baseline.
On the other hand, DW-EKCN does not reach this level, following from the fact that it breaks exactness due to the dependence on the law of the ensembles during proposal.
However, despite DW-EKCN's inexactness, the performance is still strong in comparison to MMPS's results.

\begin{table}[H]
    \centering
    \begin{tabular}{lcccc}
        \toprule
        Method & Rel. Mean Err. $\downarrow$ & Rel. Cov. Err. $\downarrow$ & MMD $\downarrow$ & Sliced $W_2$ $\downarrow$ \\
        \midrule
        DW-LM & \textbf{0.0205} & \underline{0.1956} & \textbf{-0.0047}* & \textbf{0.0422} \\
        DW-EKCN & \underline{0.0855} & \textbf{0.1923} & \underline{0.0721} & \underline{0.0896} \\
        MMPS & 0.1352 & 0.2169 & 0.1078 & 0.1202 \\
        \color{gray}
        Ref. (exact samples) & \color{gray} 0.0214 & \color{gray} 0.1957 & \color{gray} -0.0101* & \color{gray} 0.0438 \\
        \bottomrule
    \end{tabular}
    \caption{Quantitative results on the Gaussian regression problem. Covariance error is computed using the Frobenius norm. * displayed MMD is negative as it uses an unbiased estimate.}
    \label{tab:gp-metrics}
\end{table}

Next, we use the exact drift:
\begin{align}
    b(t, x) &= \mathbb{E}[\dot{x}_t \mid x_t=x] \\
    &= \dot{\alpha}_t \mathbb{E}[x_0 \mid x_t=x] + \dot{\beta}_t \mathbb{E}[x_1 \mid x_t=x] \\
    &\stackrel{(\ref{eq:exact-denoiser})}{=} \dot{\alpha}_t \left(\frac{\alpha_t x}{\alpha_t^2 + \beta_t^2}\right) + \dot{\beta}_t \left(\frac{\beta_t x}{\alpha_t^2 + \beta_t^2}\right) \\
    &= \frac{\dot{\alpha}_t\alpha_t + \dot{\beta}_t\beta_t}{\alpha_t^2 + \beta_t^2} x,
\end{align}
to ablate over the number of SDE steps, while isolating the error incurred by the SDE discretisation. In Figure~\ref{fig:gp-sde-steps-ablation}, we display the MMD and the sliced Wasserstein distance of samples obtained from DW-LM with the SDE denoiser, computed against the exact GP posterior. As a reference, we also plot the MMD and sliced Wasserstein distance of DW-LM using the exact denoiser (displayed via dashed lines). As expected, we see that the results on both metrics converge to the exact denoiser's results as we increase the number of SDE step sizes. Near-exact performance is already achieved at around $10 \sim 25$ SDE steps, highlighting the stability of DW-LM to discretisation errors.

\begin{figure}[H]
    \centering
    \begin{subfigure}[t]{0.48\textwidth}
        \centering
        \includegraphics[width=\linewidth]{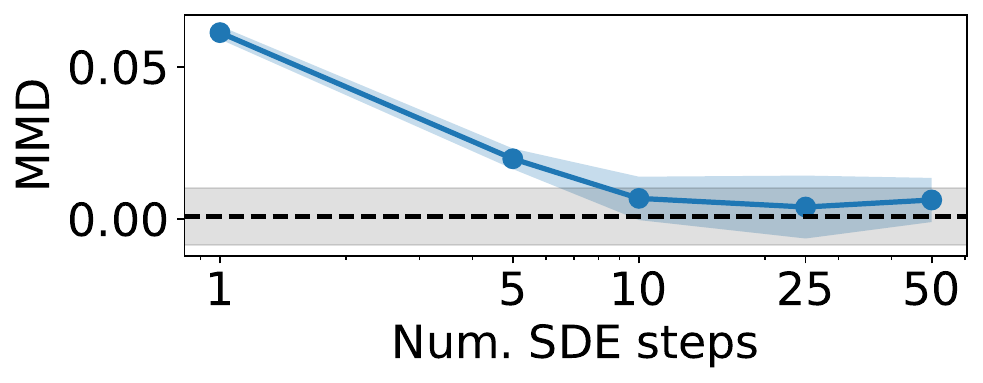}
        \label{fig:first}
    \end{subfigure}
    \hfill
    \begin{subfigure}[t]{0.48\textwidth}
        \centering
        \includegraphics[width=\linewidth]{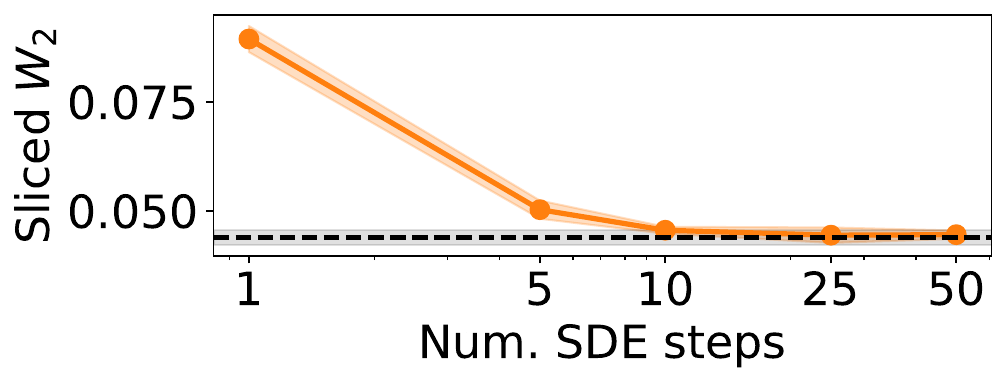}
        \label{fig:second}
    \end{subfigure}
    \caption{Ablation of DW-LM's performance on the number of SDE steps when using a SDE denoiser. We compute the MMD (left) and sliced Wasserstein distance (right) of samples obtained from DW-LM against the ground truth posterior obtained by exact Gaussian computation. We compute results on ten different seeds and display the mean and standard deviation. As a reference, we also display the results using an exact denoiser, displayed in gray.}
    \label{fig:gp-sde-steps-ablation}
\end{figure}

\subsubsection{High dimensional Gaussian mixture benchmark}\label{app:gmm}

We follow the Gaussian mixture benchmark of \citet{cardoso2024monte} where the prior is given by a mixture of $25$ unit-covariance Gaussians in $\mathbb{R}^{d_x}$:
\begin{equation}
  p_0(x_0) = \sum_{k=1}^{25} w_k\, \mathcal{N}(x_0;\, \mu_k, I_{d_x}), \qquad
  \mu_{(i,j)} = (8i, 8j, 8i, 8j, \dots, 8i, 8j), \quad i,j \in \{-2,\dots,2\},
\end{equation}
with weights $w_k \propto \zeta_k^2$, where $\zeta_k \sim \mathcal{N}(0,1)$. Observations are $y = A x_0 + \eta$, $\eta \sim \mathcal{N}(0, \sigma_y^2 I_{d_y})$: here, the forward operator is $A = U \operatorname{diag}(s) V^\top \in \mathbb{R}^{d_y \times d_x}$, where $U, V$ are the singular vectors of a matrix with i.i.d.\ $\mathcal{N}(0,1)$ entries, $s_i \sim \mathcal{U}[0,1]$, and $\sigma_y \sim \mathcal{U}[0, \max_i s_i]$. We consider $d_x \in \{8, 80, 800\}$ and $d_y \in \{1, 2, 4\}$, with $20$ random problem instances (seeds) per pair. An appeal of this problem is that it admits closed-form expressions for the exact posterior, which enables us to evaluate the posterior accuracy of our method. Additionally, it admits an exact expression for the denoiser, which also allows us to isolate our methodology. These are given as follows:

\paragraph{Exact posterior.}
Since the likelihood is linear-Gaussian, the posterior is again a Gaussian mixture with a shared covariance,
\begin{equation}
  p(x_0 \mid y) = \sum_{k=1}^{25} \tilde w_k\, \mathcal{N}(x_0;\, m_k, \Sigma),
\end{equation}
where
\begin{align}
    \Sigma &= I - A^\top S^{-1} A, \qquad S = A A^\top + \sigma_y^2 I_{d_y}, \\
    m_k &= \mu_k + A^\top S^{-1}(y - A\mu_k), \qquad
    \tilde w_k \propto w_k\, \mathcal{N}(y;\, A\mu_k, S).
\end{align}
Reference samples are drawn exactly from this distribution.

\paragraph{Exact denoiser.}
For a Gaussian reference $p_1 = \mathcal{N}(0, I)$, writing $v_t = (1-t)^2 + t^2$, the denoising posterior is the mixture
\begin{align}
  p(x_0 \mid x_t) = \sum_{k=1}^{25} \pi_k(x_t)\, \mathcal{N}\!\Big(x_0;\; \mu_k + \tfrac{1-t}{(1-t)^2 + t^2}\big(x_t - (1-t)\mu_k\big),\; \tfrac{t^2}{(1-t)^2 + t^2} I\Big), \\
  \text{where} \quad \pi_k(x_t) \propto w_k\, \mathcal{N}\big(x_t;\, (1-t)\mu_k,\, (1-t)^2 + t^2 I\big),
\end{align}
which we sample exactly. We also report results where $p(x_0 \mid x_t)$ is sampled approximately by integrating the SDE of Theorem~2 with the exact mixture velocity
\begin{align}
    b(t,x) = \frac{(2t-1)\,x - t\,\bar\mu_t(x)}{(1-t)^2 + t^2}, \quad \text{where} \quad \bar\mu_t(x) = \sum_{k=1}^{25} \pi_k(x)\,\mu_k,
\end{align}
using $50$ Euler--Maruyama steps.

\paragraph{LM waltz with parallel tempering.}
We use the conditional noising waltz with a Levenberg--Marquardt (LM) shift
\begin{equation}
  s_h(x) = A^\top\big(A A^\top + \tfrac{\sigma_y^2}{h} I\big)^{-1}\big(y - Ax\big).
\end{equation}

However, when started from the prior, a single chain stays trapped in the initial mode, as mode switching requires an SDEdit step with $t$ close to $1$. For this reason, we run parallel tempering (PT) over $K = 8$ tempered targets; that is, $p_k \propto p_0\, e^{-\lambda_k U}$ where $U(x) := \frac{1}{2\sigma_y^2}\|Ax - y\|^2$, with $\lambda_1 = 0$ and $\lambda_k = 10^{-5 + 5(k-2)/6}$ for $k = 2, \dots, 8$ (log-spaced from $10^{-5}$ to $1$).

For each level $k$, we tune $(t_k, h_k)$ by Robbins--Monro towards an acceptance rate of $0.3$ (Appendix~\ref{app:adaptive-tuning}). We run $8$ independent PT replicas for a total of $20,000$ MCMC steps, with $5000$ burn-in steps.
during $5{,}000$ burn-in iterations, after which the parameters are frozen. Final results are evaluated on the $\lambda = 1$ trajectories, thinned to $10^4$ samples in total.

Table~\ref{tab:gmm} reports the max-sliced Wasserstein-2 distance ($100$ random projections) between $10^4$ samples and $10^4$ exact posterior samples, as in \citet{cardoso2024monte}. The noise floor is the distance between two independent sets of exact posterior samples. With the exact denoiser, the LM-PT waltz is within or near the noise floor in all settings. It matches or outperforms MCGdiff, with the largest gains at $d_x = 800$. Replacing the exact denoiser by the $50$-step SDE solver degrades accuracy moderately, but the method still clearly outperforms DDRM and DPS.

\begin{table}[t]
  \centering
  \caption{Max-sliced $W_2$ to the exact posterior on the Gaussian mixture benchmark (mean $\pm$ 95\% CI over 20 seeds). $^*$Values reported in \citet[Table~3]{cardoso2024monte}.}
  \label{tab:gmm}
  \small
  \begin{tabular}{rr ccccc c}
    \toprule
    & & \multicolumn{2}{c}{LM-PT waltz (ours)} & & & & \\
    \cmidrule(lr){3-4}
    $d_x$ & $d_y$ & exact denoiser & SDE (50 steps) & MCGdiff$^*$ & DDRM$^*$ & DPS$^*$ & Noise floor \\
    \midrule
    8   & 1 & $\mathbf{1.36 \pm 0.48}$ & $2.05 \pm 0.47$ & $1.43 \pm 0.55$ & $5.88 \pm 1.16$ & $4.86 \pm 1.01$ & $1.06 \pm 0.23$ \\
    8   & 2 & $0.80 \pm 0.27$ & $1.48 \pm 0.75$ & $\mathbf{0.49 \pm 0.24}$ & $5.20 \pm 1.32$ & $5.79 \pm 1.96$ & $0.68 \pm 0.26$ \\
    8   & 4 & $\mathbf{0.24 \pm 0.18}$ & $0.37 \pm 0.39$ & $0.38 \pm 0.25$ & $2.51 \pm 1.29$ & $3.48 \pm 1.52$ & $0.12 \pm 0.06$ \\
    \midrule
    80  & 1 & $\mathbf{1.31 \pm 0.40}$ & $3.21 \pm 1.16$ & $1.39 \pm 0.45$ & $5.64 \pm 1.10$ & $4.98 \pm 1.14$ & $1.28 \pm 0.31$ \\
    80  & 2 & $0.90 \pm 0.34$ & $2.00 \pm 1.06$ & $\mathbf{0.67 \pm 0.24}$ & $7.07 \pm 1.35$ & $5.10 \pm 1.23$ & $0.76 \pm 0.42$ \\
    80  & 4 & $0.31 \pm 0.16$ & $0.63 \pm 0.40$ & $\mathbf{0.28 \pm 0.14}$ & $7.81 \pm 1.48$ & $4.28 \pm 1.26$ & $0.31 \pm 0.17$ \\
    \midrule
    800 & 1 & $\mathbf{1.20 \pm 0.35}$ & $3.08 \pm 1.11$ & $2.40 \pm 1.00$ & $7.44 \pm 1.15$ & $6.49 \pm 1.16$ & $1.13 \pm 0.35$ \\
    800 & 2 & $\mathbf{0.95 \pm 0.29}$ & $1.28 \pm 0.38$ & $1.31 \pm 0.60$ & $8.95 \pm 1.12$ & $6.88 \pm 1.01$ & $0.75 \pm 0.27$ \\
    800 & 4 & $\mathbf{0.16 \pm 0.14}$ & $0.34 \pm 0.31$ & $0.47 \pm 0.19$ & $8.39 \pm 1.48$ & $5.51 \pm 1.18$ & $0.20 \pm 0.21$ \\
    \bottomrule
  \end{tabular}
\end{table}

\begin{figure}[t]
    \centering
    \includegraphics[width=1.0\textwidth]{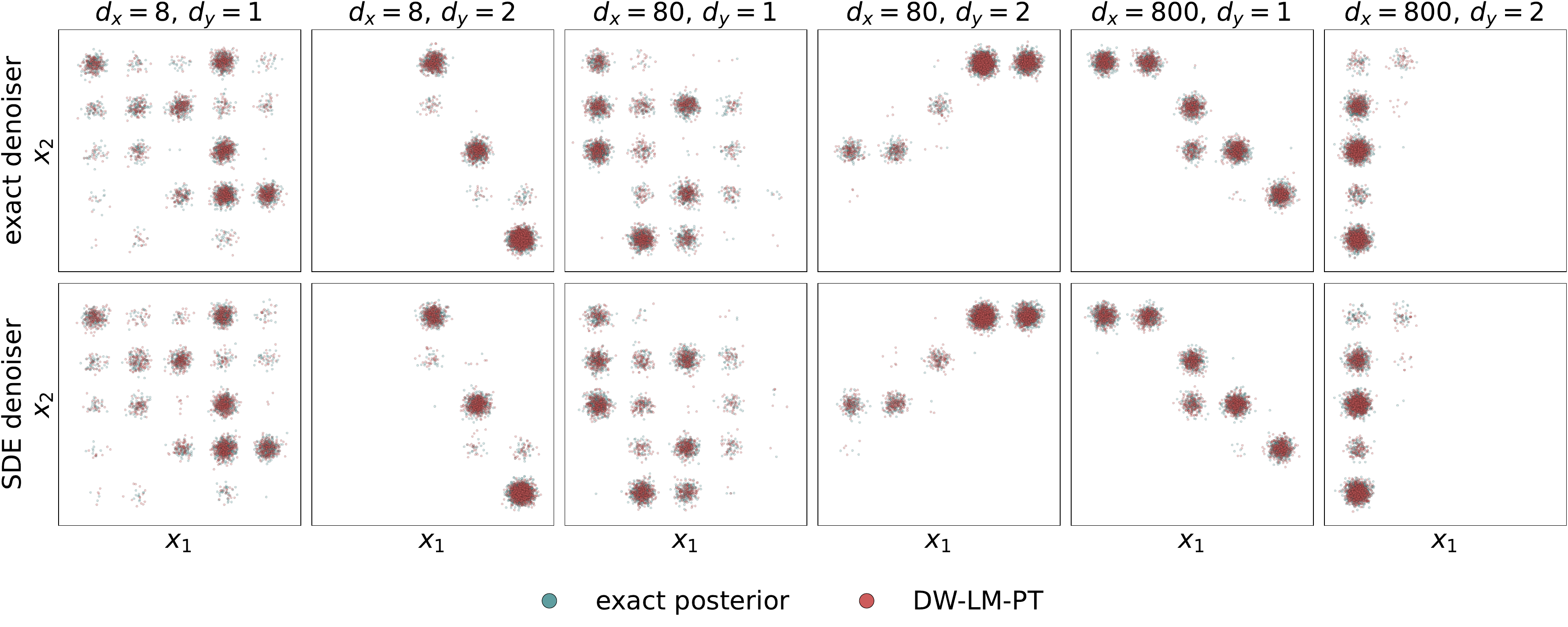}
    \caption{Results on the Gaussian mixture benchmark: first two coordinates of $2{,}000$ samples from the exact posterior (blue) and from the LM waltz with parallel tempering (red), for several $(d_x, d_y)$. We display the results using the exact denoiser in the top row and the SDE denoiser in the bottom.}
    \label{fig:gmm-illustration}
\end{figure} 

\subsection{Benchmarking on FFHQ 256}\label{app:ffhq}
We follow the experimental protocol of DAPS~\citep{zhang2025improving}: for testing we use the first 100 images of the FFHQ $256\times256$ test split.
The prior is the pretrained pixel-space FFHQ diffusion model used by the official codes for DPS and DAPS. All tasks use additive Gaussian noise with $\sigma_y = 0.05$. We consider the following image inverse problems:
\begin{itemize}
    \item \textbf{Super-resolution ($\times4$):} bicubic downsampling to $64\times64$.
    \item \textbf{Box inpainting:} a $128\times128$ box, randomly placed as in DAPS, is masked out.
    \item \textbf{Phase retrieval:} $\mathcal{A}(x) = |\mathcal{F}\mathcal{P}(\tfrac12 x + \tfrac12)|$, where $\mathcal{P}$ zero-pads to $384\times384$ (oversampling factor 2) and $\mathcal{F}$ is the orthonormal 2D DFT.
\end{itemize}
We report PSNR, SSIM, LPIPS and FID (100 samples against the 100 reference images), computed with the DAPS evaluation code. For super-resolution and inpainting, we use one sample per image. For phase retrieval, which is invariant to a $180^\circ$ rotation of the image, we follow DAPS and report the best of four independent samples per image, chosen by PSNR.

We run the conditional noising waltz with a Levenberg--Marquardt (LM) update,
\begin{equation}
    \tilde{x}_0 = x_0 + J^\top\big(JJ^\top + \lambda I\big)^{-1}\big(y - \mathcal{A}(x_0)\big)
    = x_0 + \big(J^\top J + \lambda I\big)^{-1} J^\top\big(y - \mathcal{A}(x_0)\big),
\end{equation}
where $\lambda := \sigma_y^2 / h$ and $J := \nabla\mathcal{A}(x_0)$. We deal with the large matrix inversion as follows.
\begin{itemize}
    \item \textbf{Inpainting:} $J = M$ is a row selection, so $JJ^\top = I$ and therefore the update is just given by $(1+\lambda)^{-1} M^\top(y - Mx_0)$.
    \item \textbf{Super-resolution:} the bicubic operator is separable, $\mathcal{A}(X) = P X P^\top$ per channel where $P \in \mathbb{R}^{64\times256}$ is the downsampling operator. Hence $JJ^\top = (PP^\top)\otimes(PP^\top)$, which we invert exactly using the eigendecomposition of the $64\times64$ matrix $PP^\top$.
    \item \textbf{Phase retrieval:} $JJ^\top$ has no tractable form hence we solve the linear system
    \begin{equation}
    (J^\top J + \lambda I)v = J^\top(y - \mathcal{A}(x_0)),
    \end{equation}
    with 50 iterations of conjugate gradients (CG). This requires only forward evaluations of the Jacobian-vector product $Jv$ and vector-Jacobian product $J^\top w$.
\end{itemize}

\begin{remark}
    For the phase retrieval problem, we found that gradients are very noisy when the chain is initialised randomly. Hence, to initialise the chains, we draw 128 prior samples, apply one ensemble Kalman update followed by SDEdit at $t = 0.6$, and use the four members with the lowest potential as the four chains for each image. The ensemble Kalman + SDEdit preconditioning step gets the initial sample to a basin near the ground truth, which makes gradients more stable. For the inpainting and super-resolution tasks, we initialised from random unconditional samples.
\end{remark}

We report our results in Table~\ref{tab:ffhq}, where the baseline numbers are taken from \citet{zhang2025improving}.
We see that on super-resolution and box inpainting, LM waltz matches or improves on DAPS in PSNR, SSIM and LPIPS, and outperforms DPS on all metrics. It lags behind DAPS slightly in FID, although FID computed from only 100 images is noisy.

On the harder phase retrieval problem, LM waltz improves substantially on DPS but falls short of DAPS. We found that on 37 of the 100 test images, despite the ensemble Kalman + SDEdit warm-starting, the chains converged to poor local modes, with acceptance rate decaying to zero (see Figure~\ref{fig:ffhq-pr-failure}). Removing these failure modes, we find that the metrics approach the performance of DAPS, but still lags behind. We believe this is due to poor mixing after initial convergence and further tuning or applying parallel tempering may help to improve the performance.

\begin{table}[t]
    \centering
    \caption{Results on FFHQ $256$ $\times$4 super-resolution, box inpainting and phase retrieval. Results report average values across 100 test images. Baselines values are taken from \citet{zhang2025improving}.}
    \label{tab:ffhq}
    \begin{tabular}{llcccc}
        \toprule
        Task & Method & PSNR $\uparrow$ & SSIM $\uparrow$ & LPIPS $\downarrow$ & FID $\downarrow$ \\
        \midrule
            SR $\times4$ & DPS        & 25.86 & 0.753 & 0.269 & 81.07 \\
            & DAPS       & 29.07 & 0.818 & 0.177 & \textbf{51.44} \\
            \rowcolor{gray!15}
            & LM waltz   & \textbf{29.22} & \textbf{0.836} & \textbf{0.176} & 63.40 \\
        \midrule
            Box inpainting & DPS        & 22.51 & 0.792 & 0.209 & 61.27 \\
            & DAPS       & \textbf{24.07} & 0.814 & 0.133 & \textbf{43.10} \\
            \rowcolor{gray!15}
            & LM waltz   & 23.38 & \textbf{0.847} & \textbf{0.120} & 47.75 \\
        \midrule
            Phase retrieval & DPS        & 17.64 & 0.441 & 0.410 & 104.52 \\
            & DAPS       & \textbf{30.63} & \textbf{0.851} & \textbf{0.139} & \textbf{42.71} \\
            \rowcolor{gray!15}
            & LM waltz   & 22.07 & 0.634 & 0.328 & 97.47 \\
            \rowcolor{gray!15}
            & LM waltz (failures removed) & 26.29 & 0.760 & 0.212 & 58.55 \\
        \bottomrule
    \end{tabular}
\end{table}

\begin{figure}[H]
    \centering
    \includegraphics[width=1.0\textwidth]{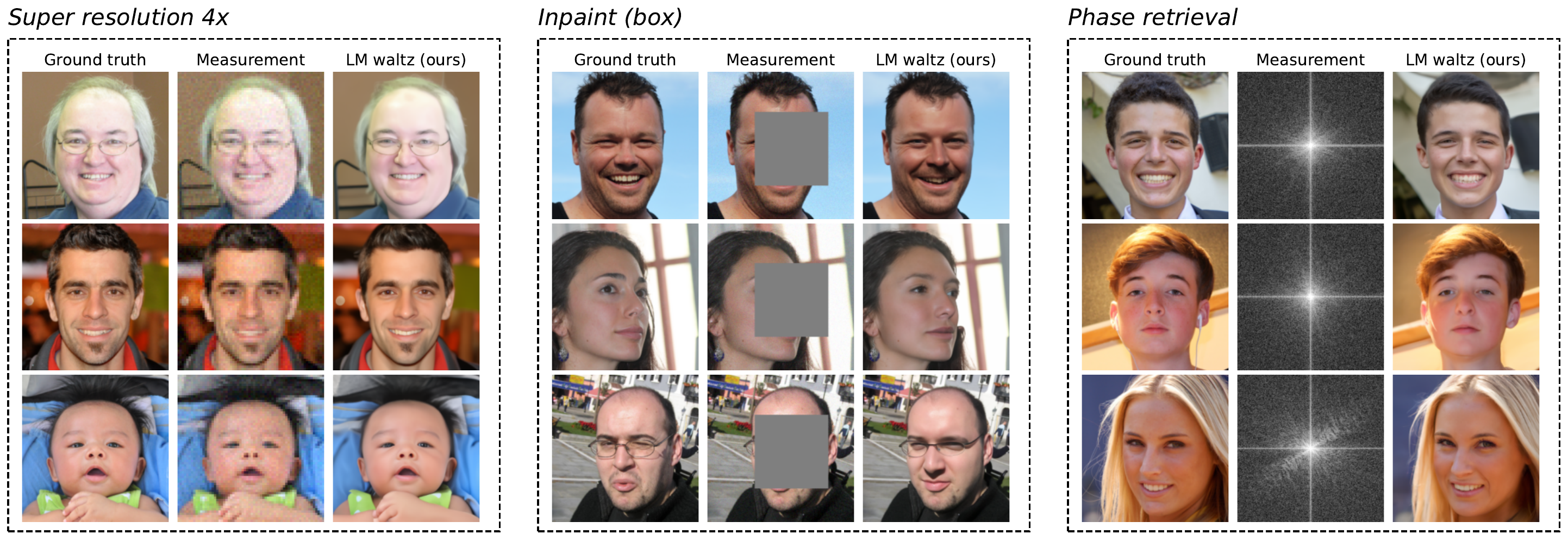}
    \caption{Qualitative results of LM waltz on FFHQ 256. Each row shows the ground truth, the measurement and the final state of a single chain for one test image.}
    \label{fig:ffhq-results}
\end{figure} 

\begin{figure}[H]
    \centering
    \begin{minipage}[b]{0.41\textwidth}
        \centering
        \includegraphics[width=\linewidth]{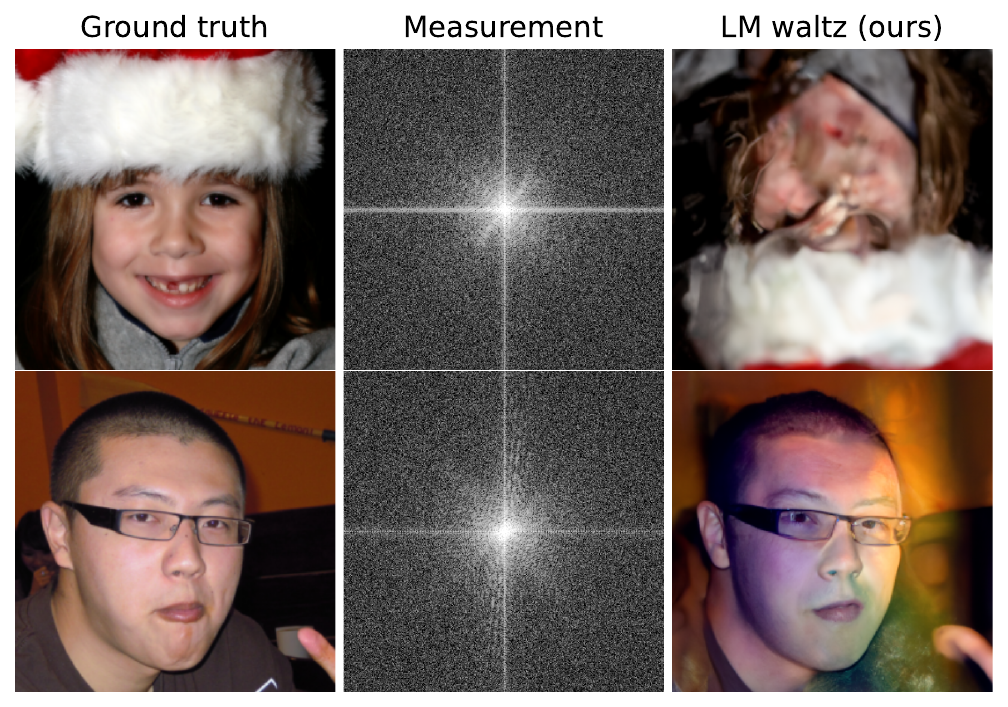}
        \caption{Examples of a failed LM waltz chain on the phase retrieval task.}
        \label{fig:ffhq-pr-failure}
    \end{minipage}
    \hfill
    \begin{minipage}[b]{0.56\textwidth}
        \centering
        \includegraphics[width=\linewidth]{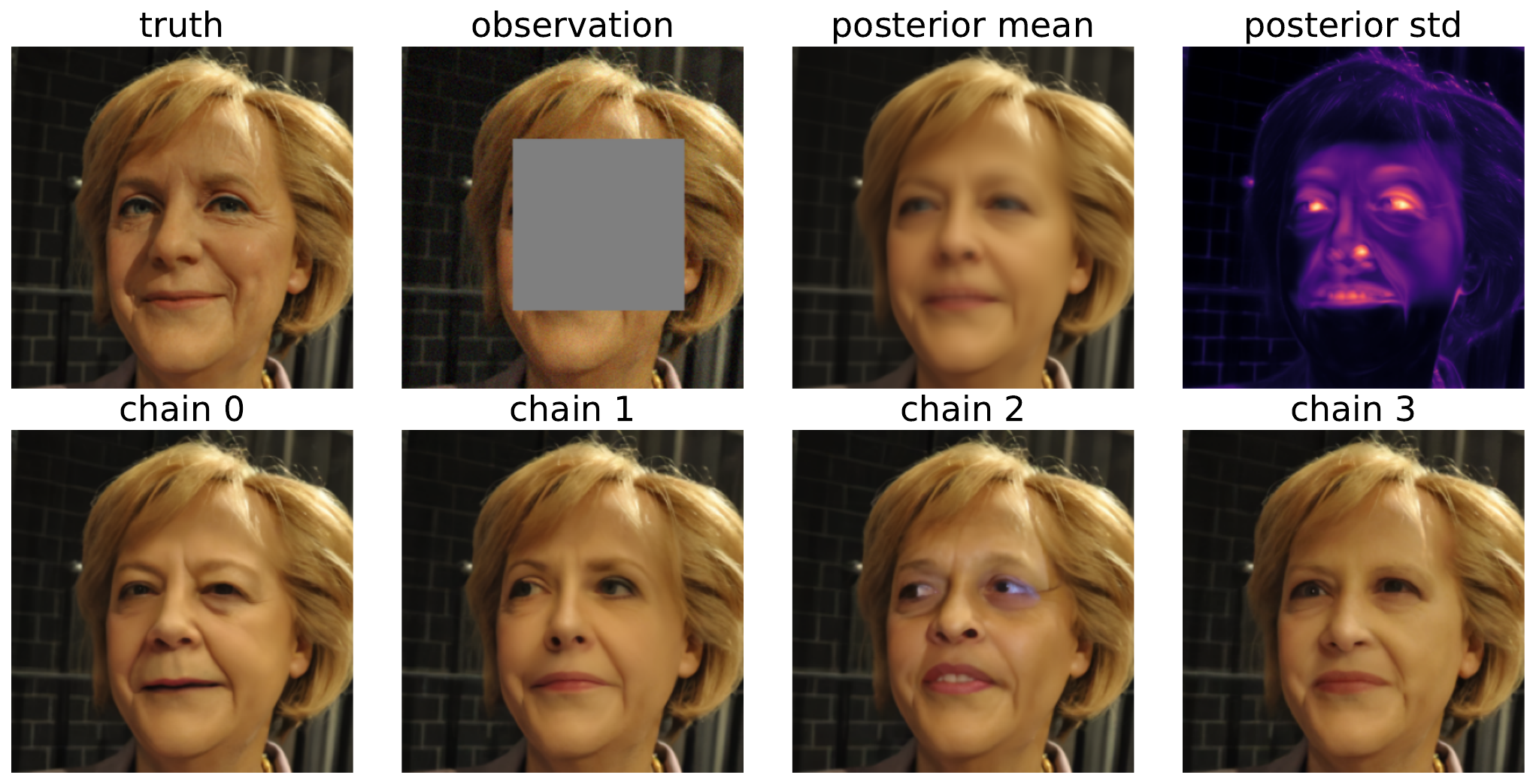}
        \caption{Waltz chains on box inpainting has high variance in the masked region, as expected.}
        \label{fig:ffhq-uncertainties}
    \end{minipage}
\end{figure}

\begin{figure}[t]
    \centering
    \includegraphics[width=1.0\textwidth]{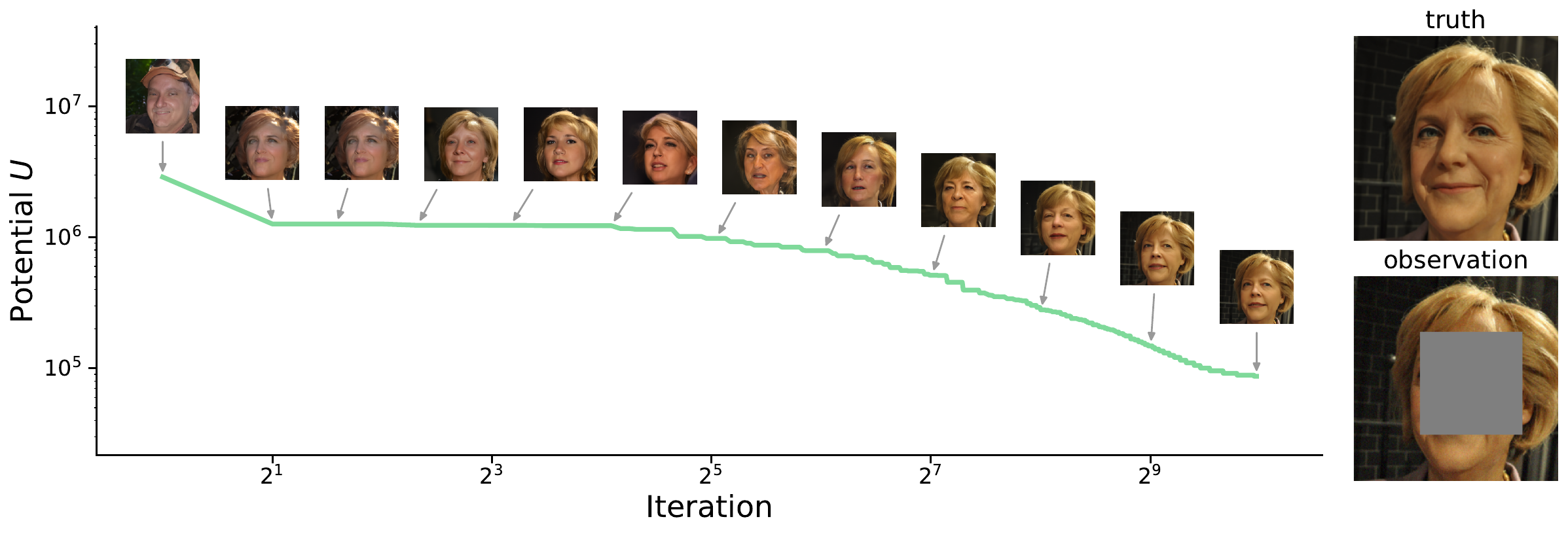}
    \caption{Progression of a LM waltz chain on box inpainting, initialised at a random sample. We observe gradual progression towards the truth as the chain evolves.}
    \label{fig:ffhq-evolution}
\end{figure}
}

\subsection{Navier-Stokes initial condition recovery}\label{app:navier-stokes}
We consider the Navier-Stokes (NS) equation on a 2D torus (vorticity form)
\begin{equation}
    \begin{aligned}
        \partial_t \omega(\boldsymbol{x}, t) + \boldsymbol{u}(\boldsymbol{x}, t) \cdot \nabla \omega(\boldsymbol{x}, t) &= \nu \Delta \omega(\boldsymbol{x}, t) + f(\boldsymbol{x}), & \boldsymbol{x} &\in (0, 2\pi)^2, t \in (0, T] \\
        \nabla \cdot \boldsymbol{u}(\boldsymbol{x}, t) &= 0, & \boldsymbol{x} &\in (0, 2\pi)^2, t \in [0, T] \\
        \omega(\boldsymbol{x}, 0) &= \omega_0(\boldsymbol{x}), & \boldsymbol{x} &\in (0, 2\pi)^2.
    \end{aligned}
    \label{eq:navier-stokes}
\end{equation}
Here, $\boldsymbol{u}(\boldsymbol{x}, t) := (u(\boldsymbol{x}, t), v(\boldsymbol{x}, t))$ is the velocity field, $\omega(\boldsymbol{x}, t) := \frac{\partial v}{\partial x}(\boldsymbol{x}, t) - \frac{\partial u}{\partial y}(\boldsymbol{x}, t)$ is the vorticity field, $\nu$ is the viscosity and $f(\boldsymbol{x})$ is an external forcing.

\paragraph{Inverse problem set up.} The observations for our inverse problem are obtained as follows: First, we solve the NS system for $T$ time units using an in-house pseudo-spectral NS solver with finite-difference time-stepping to obtain $\mathcal{F}_T : \omega_0 \mapsto \omega_T$. Then, we take a spatially strided downsampling $\mathcal{P}_k$ ($\times k$ downsampling), with additive isotropic Gaussian noise scaled relative to the dataset standard deviation $\sigma_0$. Thus the observation model reads
\begin{align}
y = \mathcal{P}_k \circ \mathcal{F}_T(\omega_0) + \sigma_{y}\,\varepsilon, \qquad \varepsilon \sim \mathcal{N}(0, I).
\end{align}

In our experiments, we fix $k = 4$ and consider various choices of $T$ and $\sigma_y$ controlling the degree of nonlinearity and intensity of noise (see Table \ref{tab:regimes})

\begin{table}[htbp]
    \centering
    \caption{Navier-Stokes experimental regimes}
    \begin{tabular}{ccc}
        \toprule
         & Low & High \\
        \midrule
        Nonlinearity & $T = 1$ & $T = 5$  \\
        Noise & $\sigma_y / \sigma_0 = 0.1$ & $\sigma_y / \sigma_0 = 1.0$ \\
        \bottomrule
    \end{tabular}
    \label{tab:regimes}
\end{table}

Our data comes from Navier-Stokes vorticity trajectories ($200$ trajectories of $501$ timesteps at $64\times64$ resolution with Kolmogorov forcing $f(x, y)=-4\cos(4y)$ and Reynolds' number $\text{Re} = 40$) in \citep{li2022learning}. To avoid highly correlated samples, we thin the trajectories by subsampling every $5$ timesteps, giving us $\sim20,000$ snapshots, split by trajectory into $180$ train / $20$ validation trajectories.

\paragraph{Generative prior.}
We use
functional flow matching \cite{kerrigan2023functional}, where we parameterise the flow matching marginal velocity $b_\theta(t, \omega_t)$ by a Fourier Neural Operator (FNO)~\citep{li2020fourier}. The input field $\omega_t$ is concatenated with an explicit 2D positional grid $\boldsymbol{x}$ and a constant channel broadcasting the flow-matching time $t$, then lifted to a hidden width of $64$ channels via a pointwise MLP. This is followed by $4$ Fourier layers, each retaining the lowest $32$ Fourier modes per spatial axis, with GELU activations. The final hidden representation is projected back to the physical output channel via a second pointwise MLP.

We use a linear interpolant $\alpha_t = 1-t$, $\beta_t = t$ and a Mat\'ern Gaussian-1/2 process (GP) reference measure $p_1$ with lengthscale $0.1$. In practice, we sample from the GP using the Karhunen-Lo\`eve expansion
\begin{align}\label{eq:karhunen-loeve}
    \omega_1(\boldsymbol{x}) = \sum_{k \in \mathbb{Z}^2} \sqrt{\lambda_k}\, \xi_k \, e_k(\boldsymbol{x}), \qquad \xi_k \sim \mathcal{N}(0,1) \ \text{i.i.d.},
\end{align}
where $e_k$ are the 2D Fourier modes on the two-torus (i.e., $\sin(2\pi k\boldsymbol{x}), \cos(2\pi k\boldsymbol{x})$) and $\lambda_k$ is the spectral density of the kernel:
\begin{align}
\lambda_k = \sigma^2 \, \frac{2\pi (2\nu)^{\nu+1}}{\ell^{2\nu}} \left(\frac{2\nu}{\ell^2} + |k|^2\right)^{-(\nu+1)}, \qquad k \in \mathbb{Z}^2.
\end{align}

We use the denoising SDE \eqref{eq:consistent-backward-sde-b}, which in the linear interpolant setting, reads
\begin{align}\label{eq:ns-denoising-sde}
    \mathrm{d} \omega_t(\boldsymbol{x}) = \left(\frac{\omega_t(\boldsymbol{x})}{1-t} + 2 b_\theta(t, \omega_t(\boldsymbol{x}))\right) \mathrm{d} t + \sqrt{\frac{2t}{1-t}} \mathrm{d}W_t^C,
\end{align}
solved backwards in time, where $C$ is the Mat\'ern covariance operator and $\{W_t^C\}_{t \in [0, 1]}$ is the $C$-Brownian motion. By Proposition \ref{prop:choice-of-diffusion}, this samples from $p_\theta(\omega_0 \mid \omega_t)$. In practice, we discretise the field $\omega_t$ on a grid of size $N \times N$, whose discretisation we denote by $\boldsymbol{\omega}_t$. We solve \eqref{eq:ns-denoising-sde} using Euler-Maruyama:
\begin{align}\label{eq:denoising-sde-discretised}
    \boldsymbol{\omega}_{n+1} = \boldsymbol{\omega}_{n} - \left(\frac{\boldsymbol{\omega}_{n}}{1-t_n} + 2 \boldsymbol{b}_\theta(t, \boldsymbol{\omega}_{n})\right) \Delta t + \sqrt{\frac{2t_n \Delta t}{1-t_n}} \boldsymbol{\xi}_n^C,
\end{align}
where $\boldsymbol{\xi}_n^C$ are i.i.d. draws from the GP using \eqref{eq:karhunen-loeve}.

\paragraph{Baseline and method details.}
The hyperparameters of the baselines were tuned on five validation examples using grid search to minimise CRPS (except Blade, which used Bayesian optimisation due to the large number of sensitive hyperparameters) and tested on ten examples, unseen during training of the flow matching model or validation. For slower methods such as Blade and ESS-Flow, we used an accurate FNO surrogate models in place of the numerical model to tune the hyperaparameters.
Diffusion waltz was hand-tuned on this validation example, also using the surrogate model. See Table~\ref{tab:ns-hyperparams} for the final hyperparameters used in the experiments and Table~\ref{tab:ns-timings} for the timings.

\begin{table}[htbp]
\centering
\begin{tabular}{ll|ll}
\toprule
\multicolumn{2}{c|}{\textbf{$T=1$}} & \multicolumn{2}{c}{\textbf{$T=5$}} \\
\textbf{Method} & \textbf{Time (s)} & \textbf{Method} & \textbf{Time (s)} \\
\midrule
EKI                    & 36.6    & EKI                    & 123.0 \\
EnKG                   & 57.6    & EnKG                   & 192.4 \\
FK Steering (no-grad) & 22.3    & FK Steering (no-grad) & 91.3 \\
ESS-Flow               & 3395.4 & ESS-Flow          & 10886.4\\
Blade                  & 939.2   & Blade                  & 3110.3 \\
MFM-GF                  & 113.0   & MFM-GF                  & 410.7 \\
\rowcolor{gray!15}
DW-RWMH                & 470.6   & DW-RWMH                & 821.6 \\
\rowcolor{gray!15}
DW-EKCN                & 435.3   & DW-EKCN                & 1857.9 \\
\bottomrule
\end{tabular}
\caption{Mean wall-clock time (100 posterior samples, using the real numerical NS solver) on the Navier-Stokes experiment, for $T=1$ and $T=5$.}
\label{tab:ns-timings}
\end{table}

\paragraph{Single long chain or multiple short chains?}
In our experiments, instead of evaluating using samples taken from a single long chain, we opted to use the final states of multiple short chains run in parallel (concretely, 100 chains in parallel for 250 MCMC steps). We find that the diffusion waltz chains, once they converge, explore the posterior landscape very slowly (i.e. slow mixing). Thus, we  found that running multiple chains in parallel was a more effective approach to explore mode coverage. 
Table~\ref{tab:sampling_comparison} shows an example on the Navier stokes high noise + high nonlinearity problem, where the results of multiple short chain yield stronger metrics at much faster wall-clock time.

\begin{table}[H]
    \centering
    \begin{tabular}{lcccc}
    \toprule
    & Rel L2 $\downarrow$ & CRPS $\downarrow$ & SSR $\rightarrow 1$ & Wall-clock time $\downarrow$ \\
    \midrule
    Single long chain & 0.248 & 0.095 & 0.88 & 2441\,s \\
    Multiple short chains & \textbf{0.235} & \textbf{0.091} & \textbf{1.10} & \textbf{280\,s} \\
    \bottomrule
    \end{tabular}
    \caption{Comparison of sampling strategies. The ``single long chain" example considers 5000 MCMC steps with a 1000 step burn-in; samples are obtained from a thinned chain, taking every 40th state post burn-in. The ``single long chain" example considers $100$ chains running in parallel for $250$ MCMC steps and the metrics are evaluated using the final states.}
    \label{tab:sampling_comparison}
\end{table}

\begin{table}[t]
\centering
\resizebox{\textwidth}{!}{%
\begin{tabular}{l p{4.0cm} p{4.0cm} p{4.0cm} p{4.0cm}}
\toprule
 & \multicolumn{2}{c}{\textbf{Low nonlinearity}} & \multicolumn{2}{c}{\textbf{High nonlinearity}} \\
\cmidrule(lr){2-3} \cmidrule(lr){4-5}
\textbf{Methods} & \textbf{Low noise} & \textbf{High noise} & \textbf{Low noise} & \textbf{High noise} \\
\midrule
EKI &
Num. steps = 50\newline $h$ = 1.0 &
Num. steps = 50\newline $h$ = 1.0 &
Num. steps = 50\newline $h$ = 1.0  &
Num. steps = 50\newline $h$ = 1.0 \\
\midrule
EnKG &
Num. steps = 100\newline $\zeta$ = 1.0 &
Num. steps = 100\newline $\zeta$ = 1.0 &
Num. steps = 100\newline $\zeta$ = 1.0 &
Num. steps = 100\newline $\zeta$ = 1.0 \\
\midrule
FK Steering &
Num. steps = 50\newline $\zeta$ = 0.03\newline Strategy = \texttt{SUM} &
Num. steps = 50\newline $\zeta$ = 0.03\newline Strategy = \texttt{SUM} &
Num. steps = 50\newline $\zeta$ = 0.03\newline Strategy = \texttt{DIFFERENCE} &
Num. steps = 50\newline $\zeta$ = 0.03\newline Strategy = \texttt{DIFFERENCE} \\
\midrule
ESS-Flow &
Num. steps = 250\newline ODE steps = 25 &
Num. steps = 250\newline ODE steps = 25 &
Num. steps = 250\newline ODE steps = 25 &
Num. steps = 250\newline ODE steps = 25 \\
\midrule
Blade &
Num. annealing = 50\newline Num. Langevin = 50\newline SDE steps = 25\newline $\gamma$ = 5.6 \newline $\tau$ = 0.05 \newline
$\rho$ schedule = \texttt{linear} \newline $\rho_{\text{max}}$ = 1.6 \newline $\rho_{\text{min}}$ = 0.002 &
Num. annealing = 50\newline Num. Langevin = 50\newline SDE steps = 25\newline $\gamma$ = 7.6 \newline $\tau$ = 0.2 \newline
$\rho$ schedule = \texttt{linear} \newline $\rho_{\text{max}}$ = 9.3 \newline $\rho_{\text{min}}$ = 0.002 &
Num. annealing = 50\newline Num. Langevin = 50\newline SDE steps = 25\newline $\gamma$ = 27 \newline $\tau$ = 0.05 \newline
$\rho$ schedule = \texttt{linear} \newline $\rho_{\text{max}}$ = 2.5 \newline $\rho_{\text{min}}$ = 0.002 &
Num. annealing = 50\newline Num. Langevin = 50\newline SDE steps = 25\newline $\gamma$ = 4.9 \newline $\tau$ = 0.4 \newline
$\rho$ schedule = \texttt{linear} \newline $\rho_{\text{max}}$ = 5.7 \newline $\rho_{\text{min}}$ = 0.002\\
\midrule
MFM-GF &
MC samples = 10\newline Num. steps = 100\newline Guidance strength = 2.0 &
MC samples = 10\newline Num. steps = 100\newline Guidance strength = 2.0 &
MC samples = 10\newline Num. steps = 100\newline Guidance strength = 2.0 &
MC samples = 10\newline Num. steps = 100\newline Guidance strength = 2.0 \\
\midrule
\hl{DW-RWMH} &
MCMC steps = 250\newline Adaptive MCMC = \texttt{True}\newline $\alpha^*$ = 0.3\newline $\eta_n$ = 0.3\newline$t_{\text{init}}$ = 0.7\newline $t_{\text{bounds}}$ = [0.3, 0.7]&
MCMC steps = 250\newline Adaptive MCMC = \texttt{True}\newline $\alpha^*$ = 0.3\newline $\eta_n$ = 0.3\newline$t_{\text{init}}$ = 0.7\newline $t_{\text{bounds}}$ = [0.3, 0.7]&
MCMC steps = 250\newline Adaptive MCMC = \texttt{True}\newline $\alpha^*$ = 0.3\newline $\eta_n$ = 0.3\newline$t_{\text{init}}$ = 0.7\newline $t_{\text{bounds}}$ = [0.3, 0.7]&
MCMC steps = 250\newline Adaptive MCMC = \texttt{True}\newline $\alpha^*$ = 0.3\newline $\eta_n$ = 0.3\newline$t_{\text{init}}$ = 0.7\newline $t_{\text{bounds}}$ = [0.3, 0.7] \\
\midrule
\hl{DW-EKCN} &
MCMC steps = 250\newline Adaptive MCMC = \texttt{True}\newline $\alpha^*$ = 0.3\newline $\eta_n$ = 0.3\newline$t_{\text{init}}$ = 0.7\newline $h_{\text{init}}$ = 1.0\newline $t_{\text{bounds}}$ = [0.3, 0.7]\newline 
$h_{\text{bounds}}$ = [0.01, 1.0] &
MCMC steps = 250\newline Adaptive MCMC = \texttt{True}\newline $\alpha^*$ = 0.3\newline $\eta_n$ = 0.3\newline$t_{\text{init}}$ = 0.7\newline $h_{\text{init}}$ = 1.0\newline $t_{\text{bounds}}$ = [0.3, 0.7]\newline $h_{\text{bounds}}$ = [0.01, 1.0] &
MCMC steps = 250\newline Adaptive MCMC = \texttt{True}\newline $\alpha^*$ = 0.3\newline $\eta_n$ = 0.3\newline$t_{\text{init}}$ = 0.7\newline $h_{\text{init}}$ = 1.0\newline $t_{\text{bounds}}$ = [0.3, 0.7]\newline $h_{\text{bounds}}$ = [0.01, 1.0] &
MCMC steps = 250\newline Adaptive MCMC = \texttt{True}\newline $\alpha^*$ = 0.3\newline $\eta_n$ = 0.3\newline$t_{\text{init}}$ = 0.7\newline $h_{\text{init}}$ = 1.0\newline $t_{\text{bounds}}$ = [0.3, 0.7]\newline $h_{\text{bounds}}$ = [0.01, 1.0] \\
\bottomrule
\end{tabular}%
}
\caption{Hyperparameters used for each method on the Navier-Stokes experiment.}
\label{tab:ns-hyperparams}
\end{table}

\clearpage

\begin{figure}[t]
    \centering
    \begin{subfigure}{\textwidth}
        \centering
        \includegraphics[width=\textwidth]{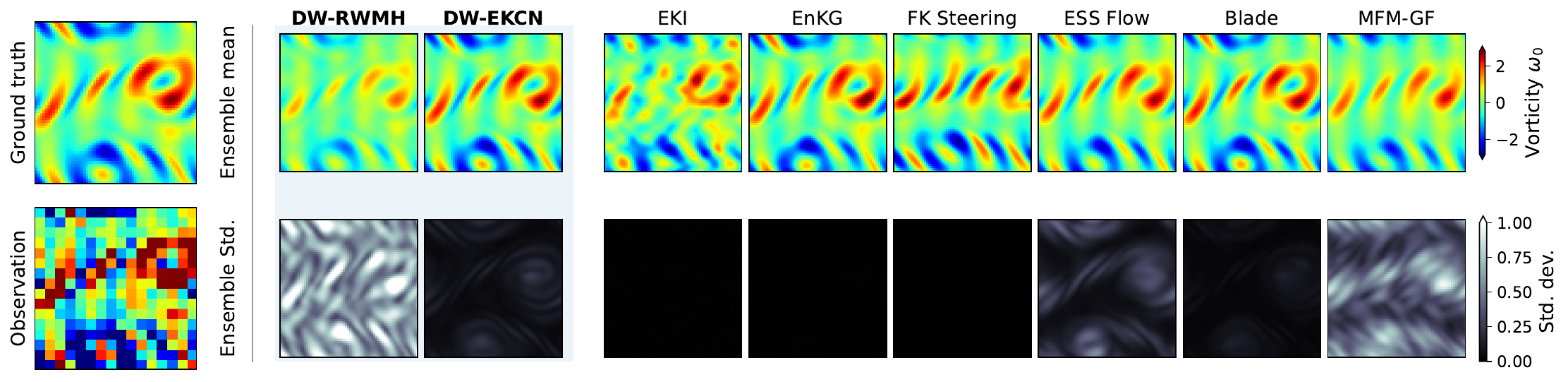}
        \caption{Low nonlinearity ($T=1$) / Low noise ($\sigma_y / \sigma_0 = 0.1$) regime.}
        \label{fig:results-t1-s0.1}
    \end{subfigure}

    \vspace{1em}

    \begin{subfigure}{\textwidth}
        \centering
        \includegraphics[width=\textwidth]{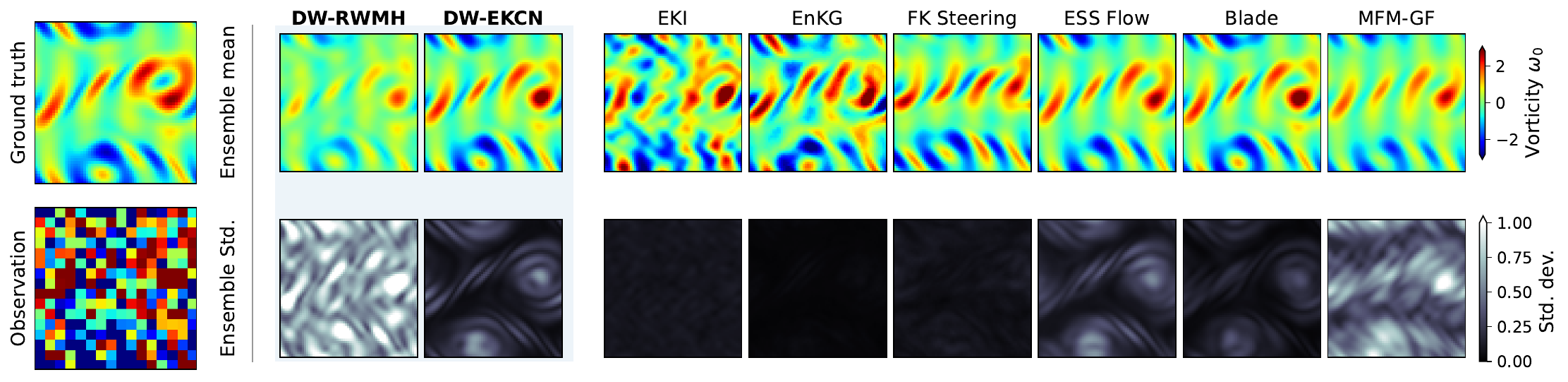}
        \caption{Low nonlinearity ($T=1$) / High noise ($\sigma_y / \sigma_0 = 1.0$) regime.}
        \label{fig:results-t1-s1.0}
    \end{subfigure}

    \vspace{1em}

    \begin{subfigure}{\textwidth}
        \centering
        \includegraphics[width=\textwidth]{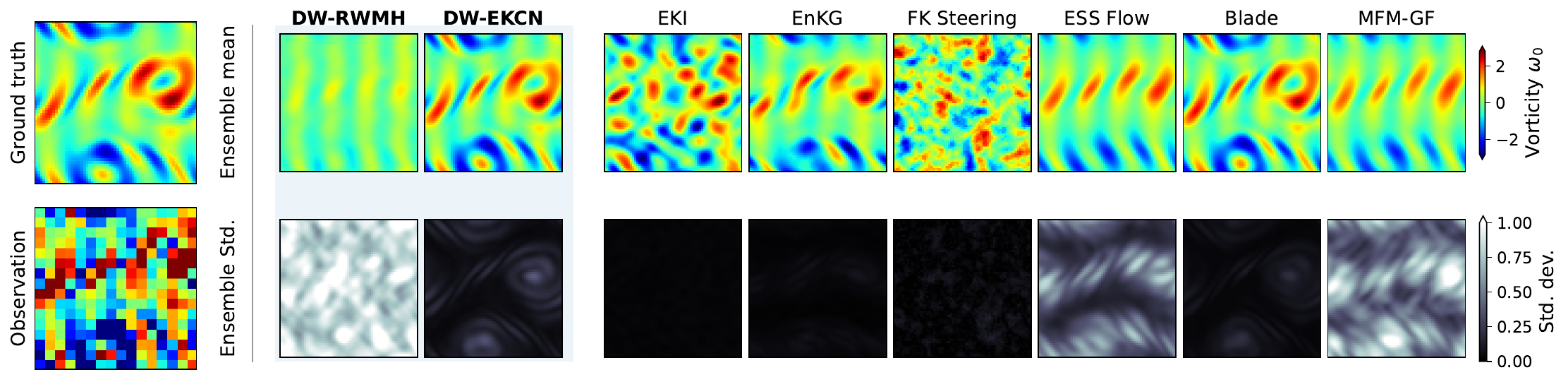}
        \caption{High nonlinearity ($T=5$) / Low noise ($\sigma_y / \sigma_0 = 0.1$) regime.}
        \label{fig:results-t5-s0.1}
    \end{subfigure}

    \vspace{1em}

    \begin{subfigure}{\textwidth}
        \centering
        \includegraphics[width=\textwidth]{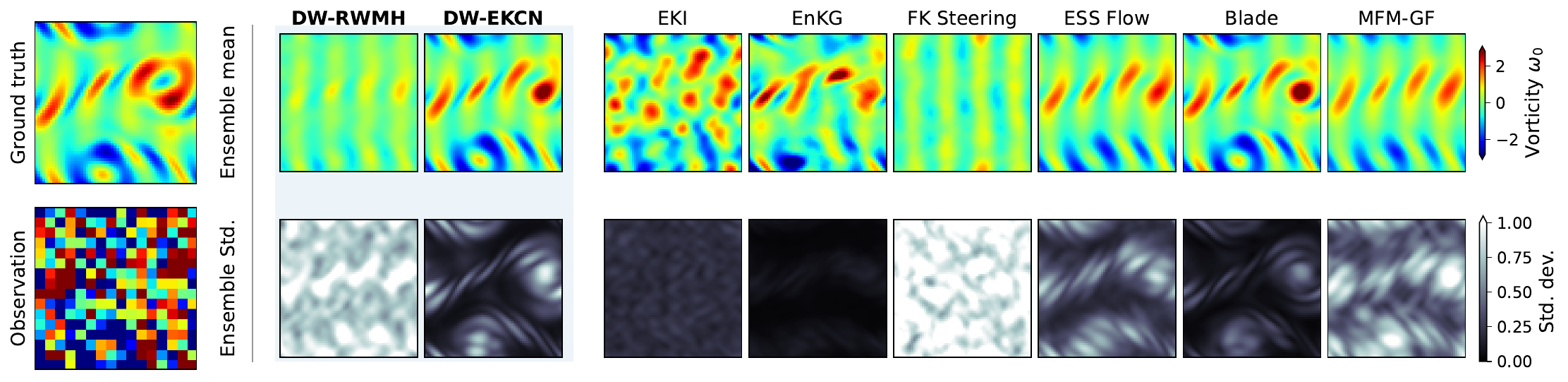}
        \caption{High nonlinearity ($T=5$) / High noise ($\sigma_y / \sigma_0 = 1.0$) regime.}
        \label{fig:results-t5-s1.0}
    \end{subfigure}

    \caption{Comparison across nonlinearity and noise regimes for the Navier–Stokes experiments. EKI, which is a classical method, produce off-manifold results, being an optimizer. EnKG addresses this issue but retains low spread. FK steering, which is based on SMC suffers from particle collapse in most regions and fails to learn anything in the high nonlinearity/high noise regime. On the other hand, MFM-GF yields underconfident results due to particle collapse in likelihood score estimation, yielding biased guidance. Blade and ESS flow yield competitive results. However, inference is slow especially for ESS flow. Comparing the two DW methods, DW-RWMH yields poor results, especially in the highly nonlinear regime due to slow convergence to high likelihood regions. DW-EKCN converges quickly and reconstructs $\omega_0$ accurately with well-calibrated uncertainty.}
    \label{fig:results-navier-stokes-all}
\end{figure}

\newpage

\begin{figure}[H]
    \centering
    \begin{subfigure}[b]{0.48\linewidth}
        \includegraphics[width=\linewidth]{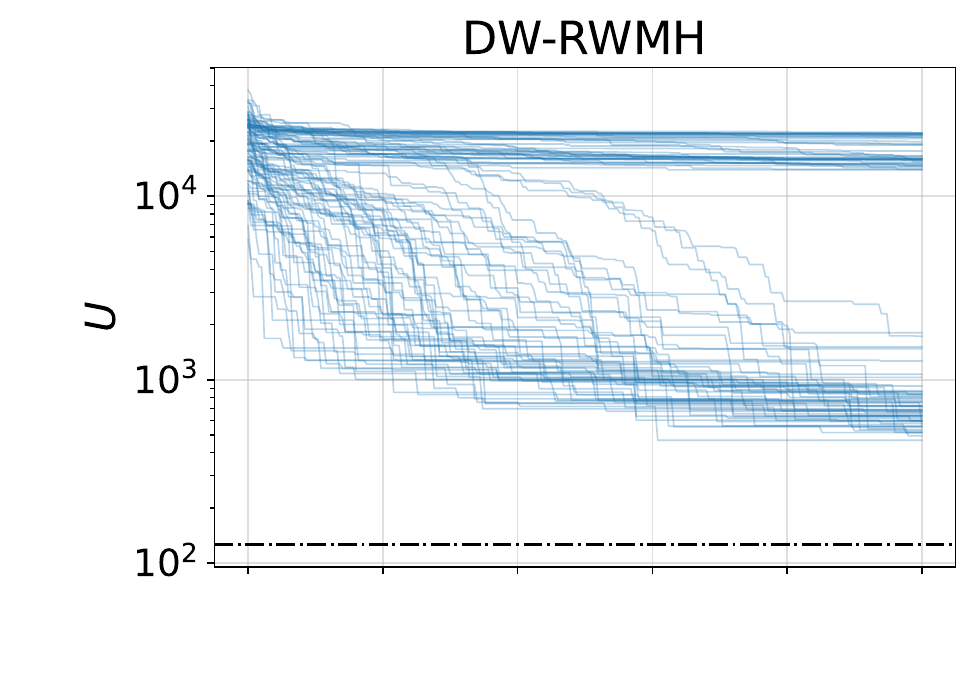}
        \caption{\quad $T=1$, \quad $\sigma_y / \sigma_0=0.1$}
    \end{subfigure}
    \hfill
    \begin{subfigure}[b]{0.48\linewidth}
        \includegraphics[width=\linewidth]{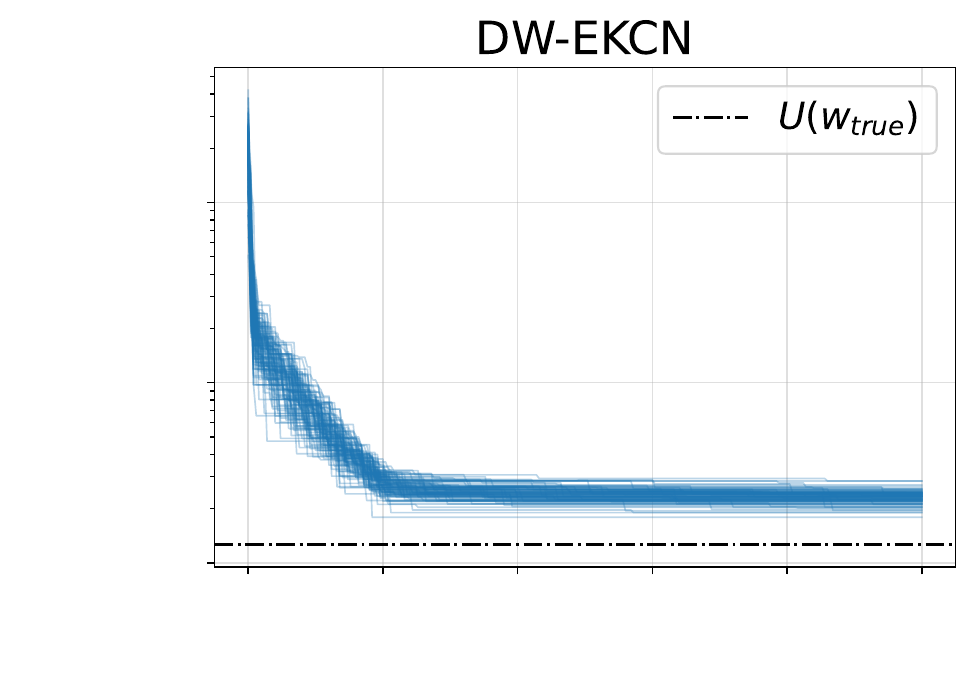}
        \caption{\quad $T=1$, \quad $\sigma_y / \sigma_0=0.1$}
    \end{subfigure}

    \vspace{0.5em}
    \begin{subfigure}[b]{0.48\linewidth}
        \includegraphics[width=\linewidth]{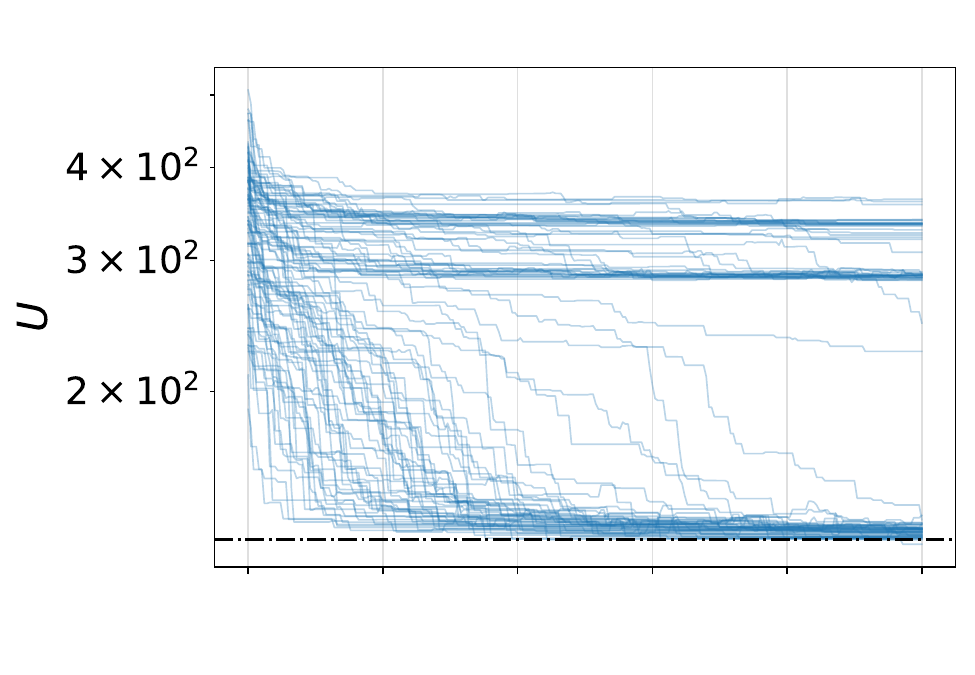}
        \caption{\quad $T=1$, \quad $\sigma_y / \sigma_0=1.0$}
    \end{subfigure}
    \hfill
    \begin{subfigure}[b]{0.48\linewidth}
        \includegraphics[width=\linewidth]{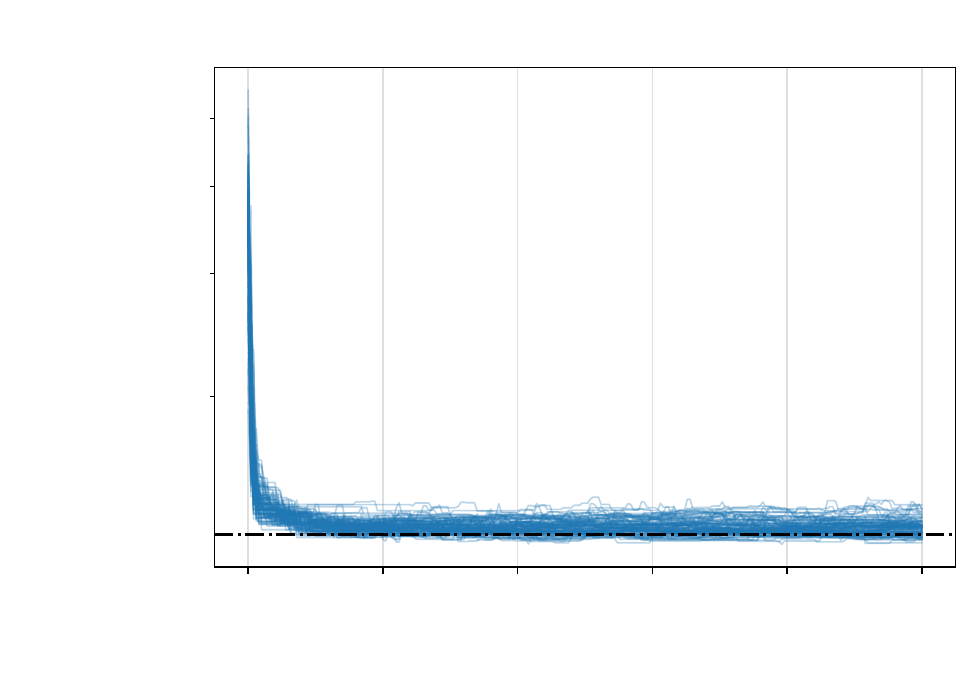}
        \caption{\quad $T=1$, \quad $\sigma_y / \sigma_0=1.0$}
    \end{subfigure}

    \vspace{0.5em}
    \begin{subfigure}[b]{0.48\linewidth}
        \includegraphics[width=\linewidth]{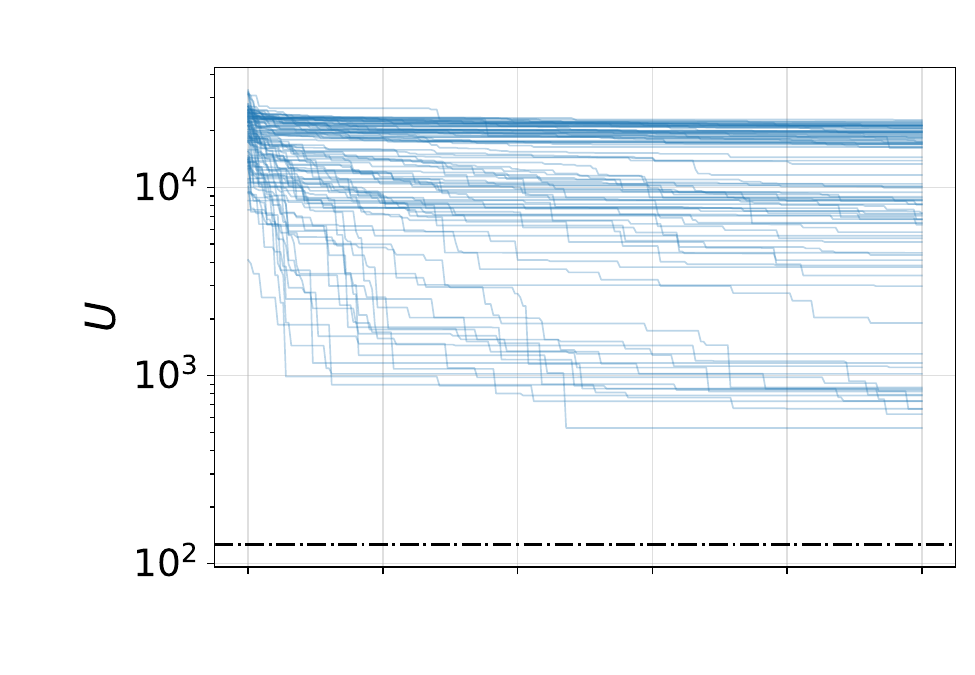}
        \caption{\quad $T=5$, \quad $\sigma_y / \sigma_0=0.1$}
    \end{subfigure}
    \hfill
    \begin{subfigure}[b]{0.48\linewidth}
        \includegraphics[width=\linewidth]{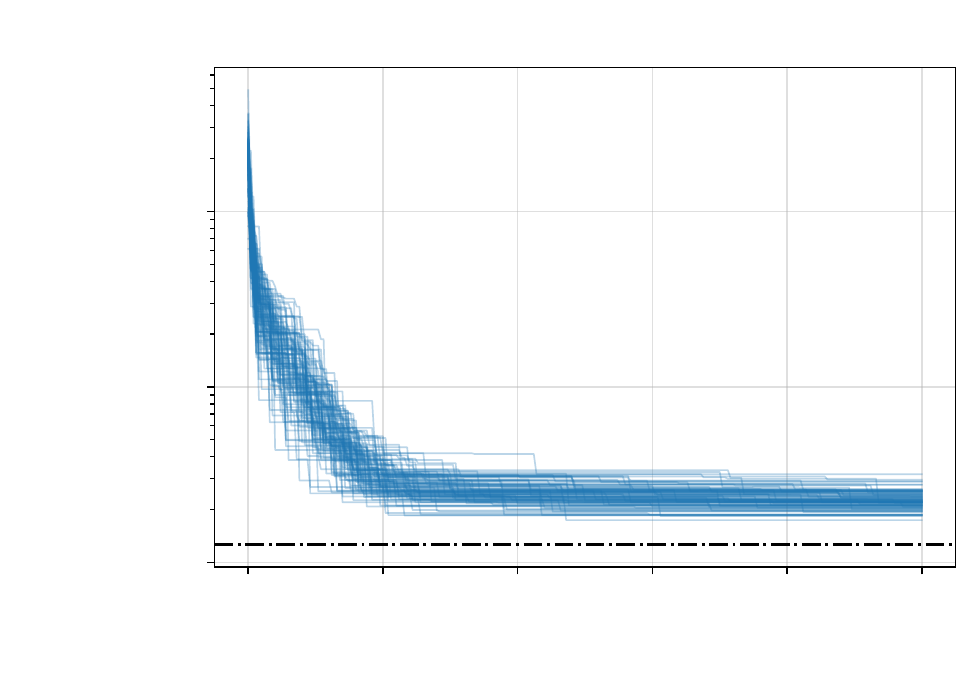}
        \caption{\quad $T=5$, \quad $\sigma_y / \sigma_0=0.1$}
    \end{subfigure}

    \vspace{0.5em}
    \begin{subfigure}[b]{0.48\linewidth}
        \includegraphics[width=\linewidth]{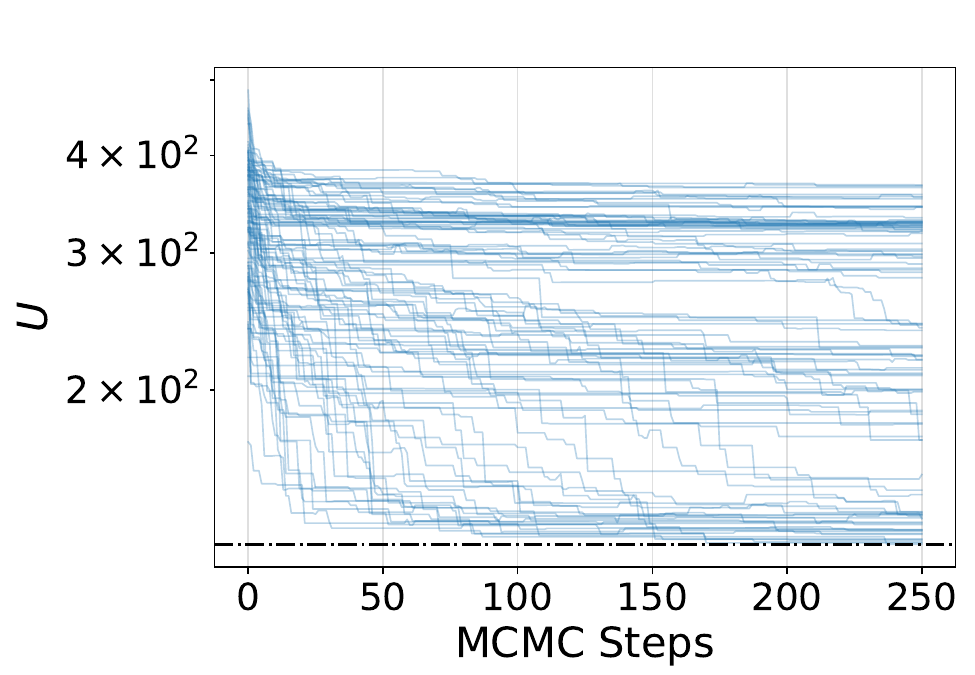}
        \caption{\quad $T=5$, \quad $\sigma_y / \sigma_0=1.0$}
    \end{subfigure}
    \hfill
    \begin{subfigure}[b]{0.48\linewidth}
        \includegraphics[width=\linewidth]{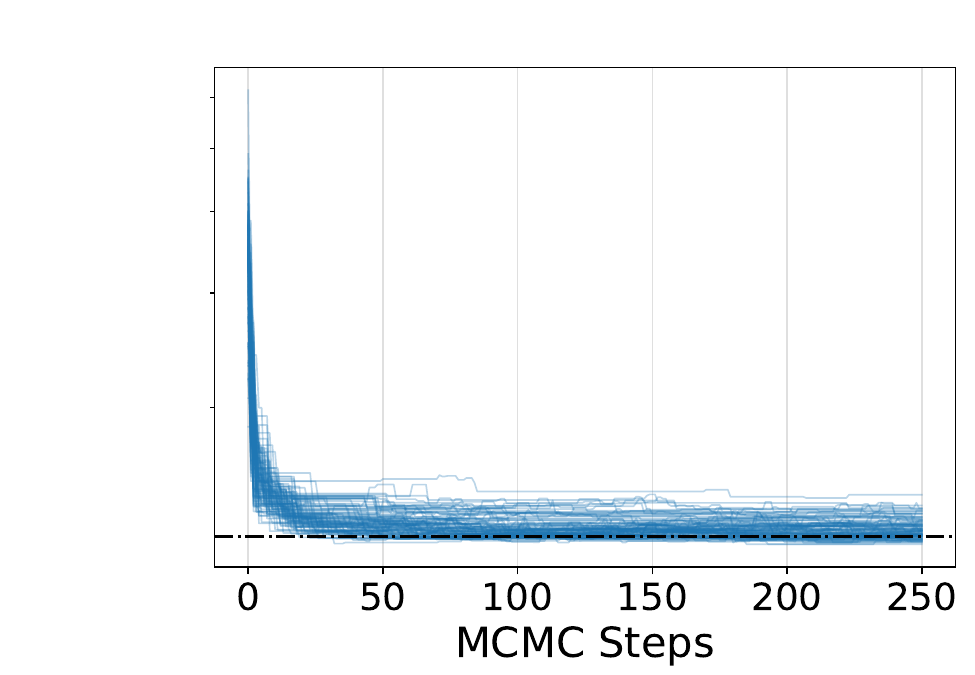}
        \caption{\quad $T=5$, \quad $\sigma_y / \sigma_0=1.0$}
    \end{subfigure}

    \caption{MCMC traces for the potential $U(x_0) := -\log p(y \mid x_0)$. We compare DW-RWMH (left) and DW-EKCN (right), across all four regimes. Many chains in DW-RWMH get stuck, unable to find a path to high likelihood/low potential regions, leading to slow convergence. Conditional noising in DW-EKCN alleviates this problem, leading to rapid convergence within the first 50 steps.}
    \label{fig:ns-mcmc-trace}
\end{figure}

\newpage

\begin{figure}[H]
    \centering
    \begin{subfigure}[b]{0.48\linewidth}
        \includegraphics[width=\linewidth]{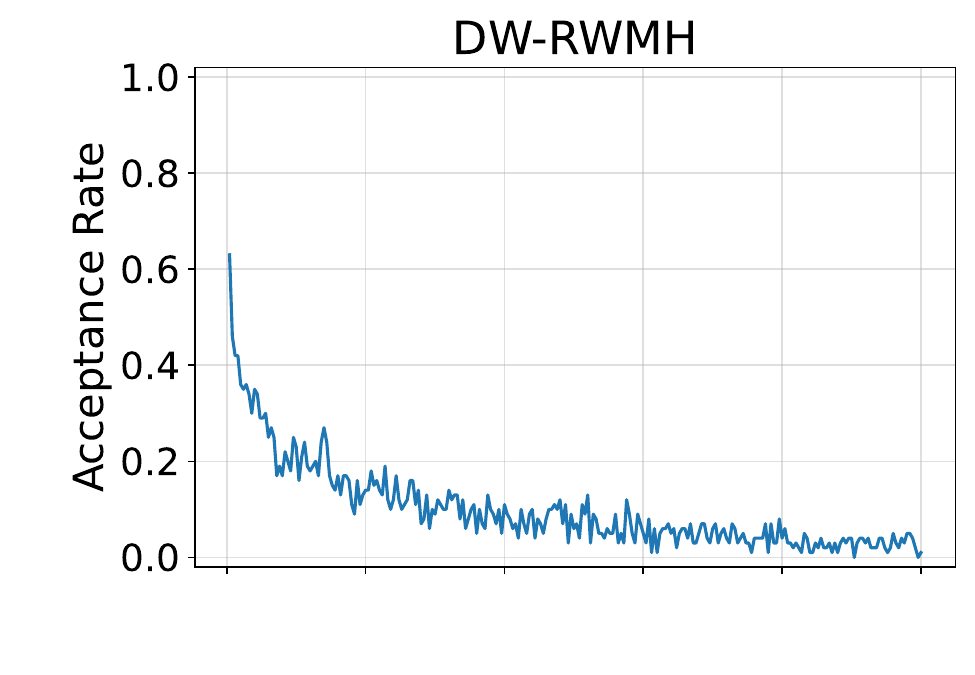}
        \caption{\quad $T=1$, \quad $\sigma_y / \sigma_0=0.1$}
    \end{subfigure}
    \hfill
    \begin{subfigure}[b]{0.48\linewidth}
        \includegraphics[width=\linewidth]{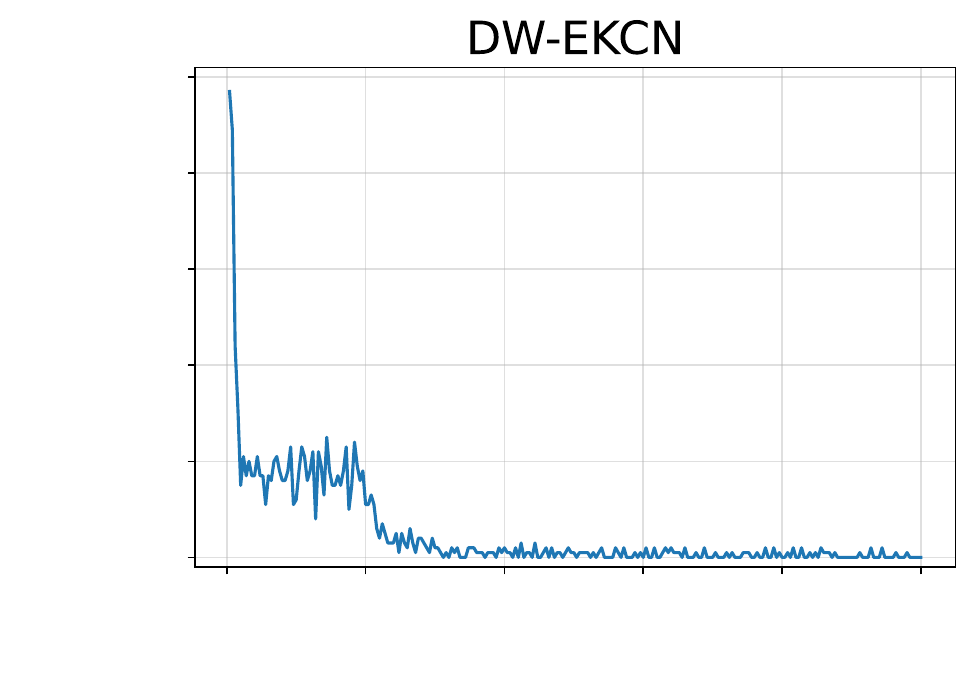}
        \caption{\quad $T=1$, \quad $\sigma_y / \sigma_0=0.1$}
    \end{subfigure}

    \vspace{0.5em}
    \begin{subfigure}[b]{0.48\linewidth}
        \includegraphics[width=\linewidth]{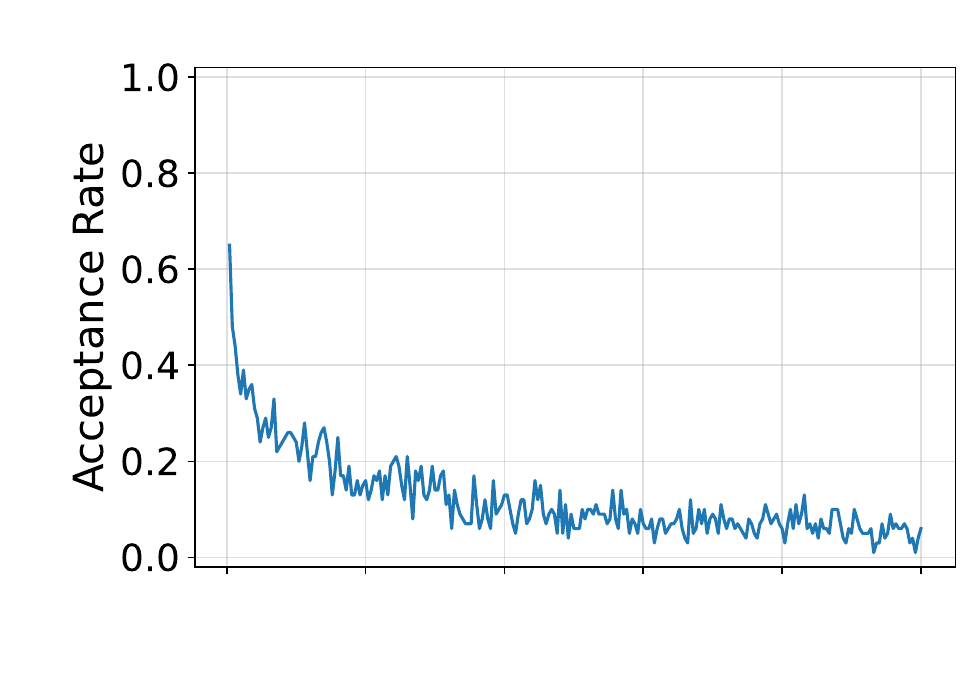}
        \caption{\quad $T=1$, \quad $\sigma_y / \sigma_0=1.0$}
    \end{subfigure}
    \hfill
    \begin{subfigure}[b]{0.48\linewidth}
        \includegraphics[width=\linewidth]{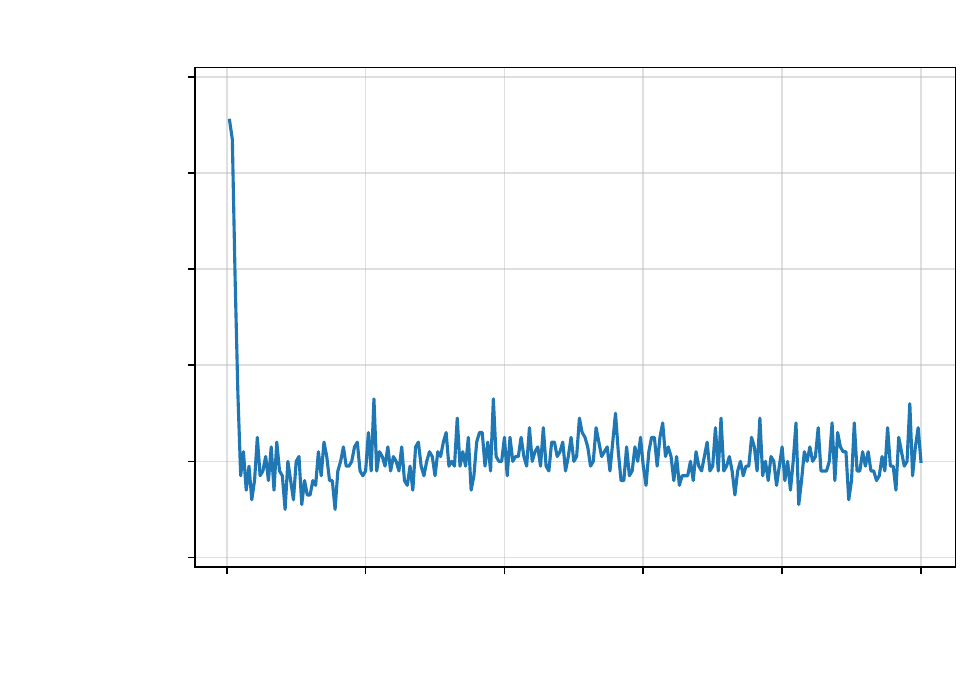}
        \caption{\quad $T=1$, \quad $\sigma_y / \sigma_0=1.0$}
    \end{subfigure}

    \vspace{0.5em}
    \begin{subfigure}[b]{0.48\linewidth}
        \includegraphics[width=\linewidth]{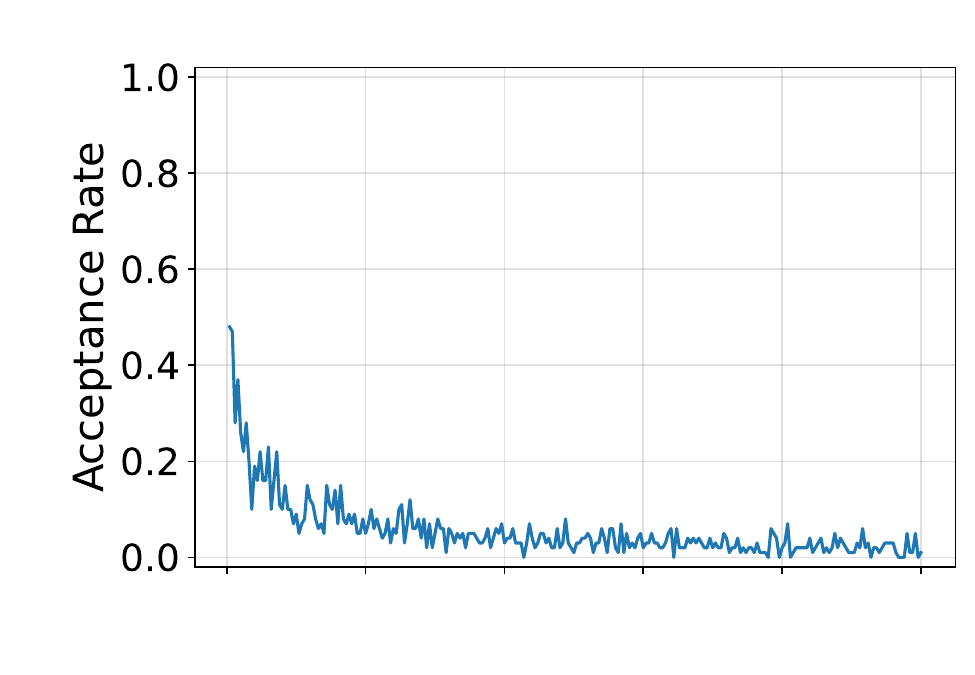}
        \caption{\quad $T=5$, \quad $\sigma_y / \sigma_0=0.1$}
    \end{subfigure}
    \hfill
    \begin{subfigure}[b]{0.48\linewidth}
        \includegraphics[width=\linewidth]{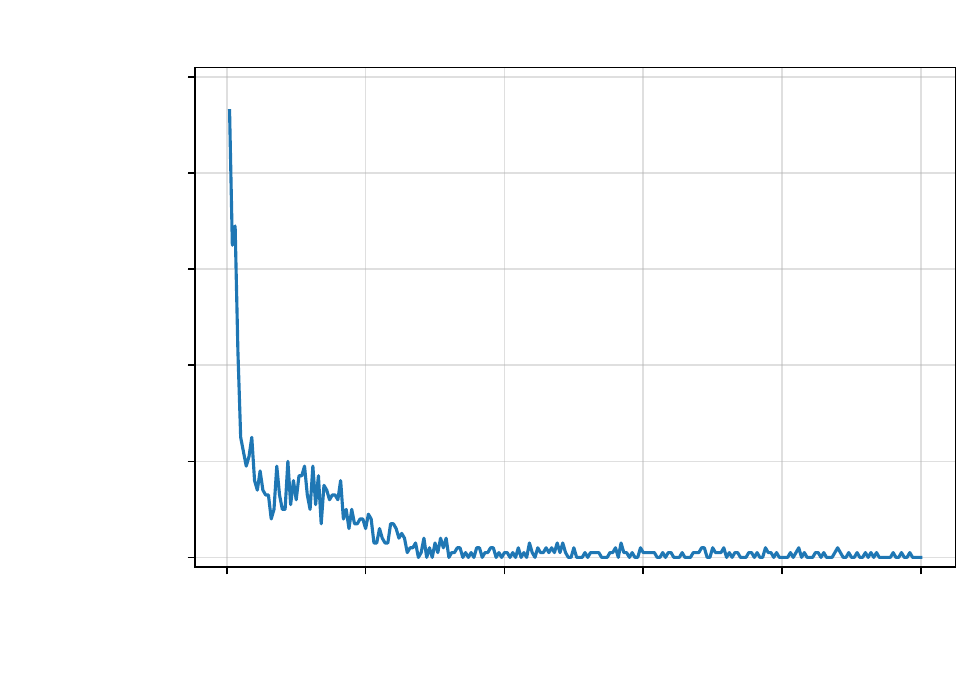}
        \caption{\quad $T=5$, \quad $\sigma_y / \sigma_0=0.1$}
    \end{subfigure}

    \vspace{0.5em}
    \begin{subfigure}[b]{0.48\linewidth}
        \includegraphics[width=\linewidth]{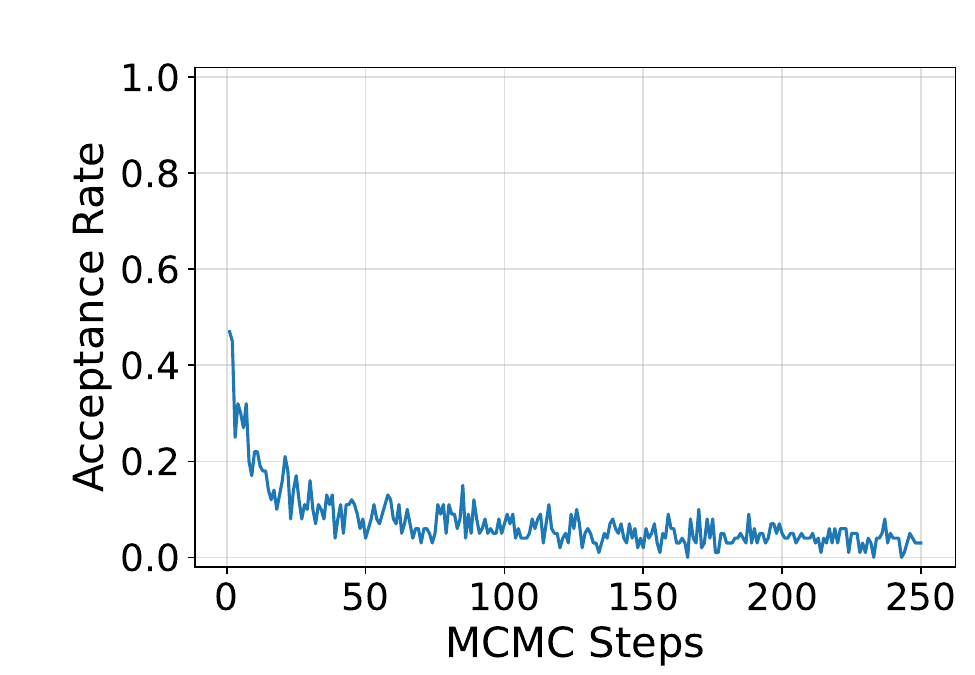}
        \caption{\quad $T=5$, \quad $\sigma_y / \sigma_0=1.0$}
    \end{subfigure}
    \hfill
    \begin{subfigure}[b]{0.48\linewidth}
        \includegraphics[width=\linewidth]{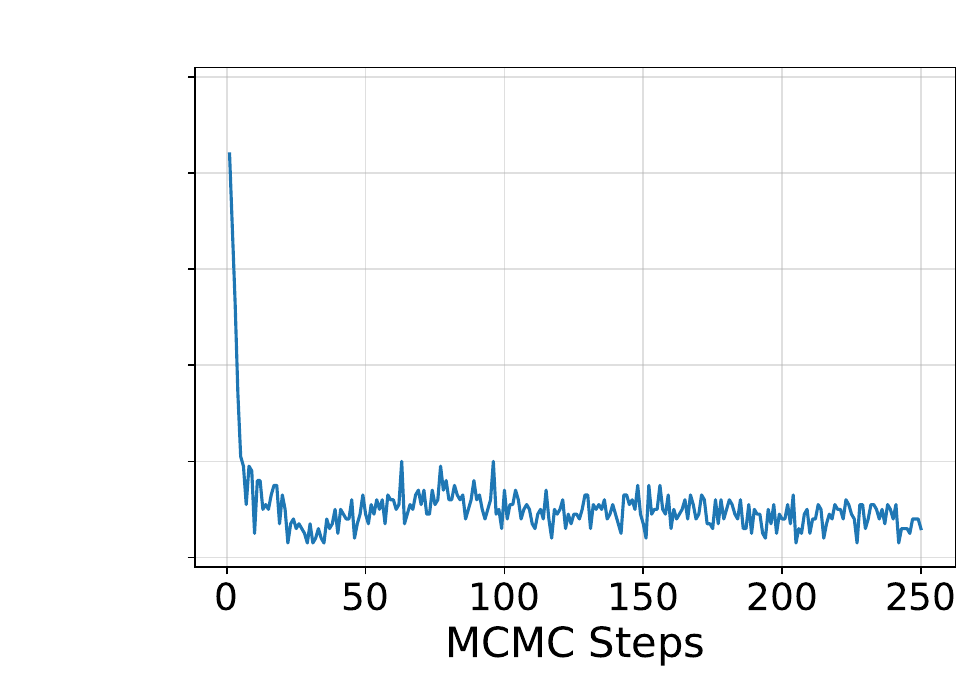}
        \caption{\quad $T=5$, \quad $\sigma_y / \sigma_0=1.0$}
    \end{subfigure}

    \caption{Instantaneous acceptance rates for DW-RWMH (left) and DW-EKCN (right), across all four regimes. DW-RWMH shows steady decay with MCMC steps. In the low noise regime, DW-EKCN has high acceptance rates initially, fluctuates around $20\%$ while the chains converge, then fluctuations between $0 \sim 5\%$. In the high noise regime, acceptance rate is high initially, then immediately relaxes to $10 \sim 20\%$.}
    \label{fig:ns-acc-rate}
\end{figure}

\clearpage

\subsection{Darcy flow inversion.}\label{app:darcy-details}
\begin{figure}[h]
    \centering
    \includegraphics[width=1.0\textwidth]{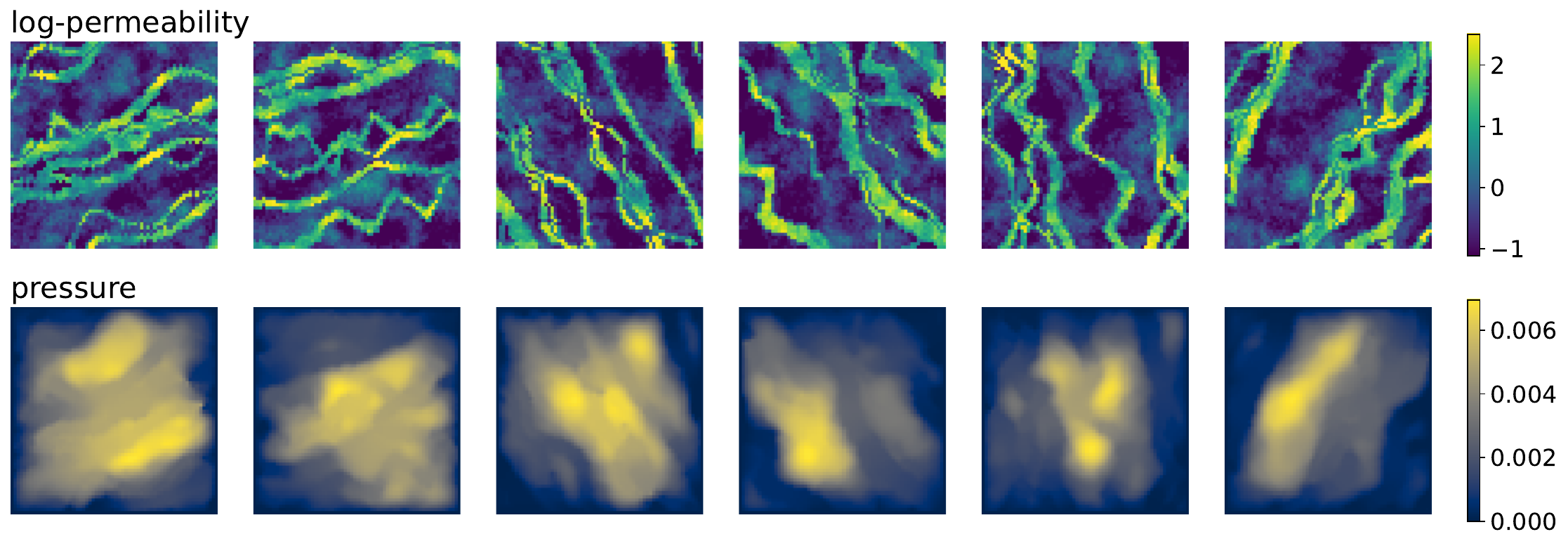}
    \caption{Examples of the channelised log-permeability fields from \cite{seabra2026integrating} (top row) and the corresponding pressure fields (bottom row) obtained by solving (\ref{eq:darcy-pde})--(\ref{eq:darcy-ic}).}
    \label{fig:darcy-samples}
\end{figure}

Darcy flow is described by the system
\begin{align}\label{eq:darcy-pde}
-\nabla \cdot \big(e^{\kappa(x)} \nabla u(x)\big) &= f(x), \quad x \in \Omega \\
u(x) &= g(x), \quad x \in \partial \Omega. \label{eq:darcy-ic}
\end{align}
where $\kappa(x)$ is the log-permeability field and $u(x)$ is the pressure field. Following the setting in \cite{li2020fourier}, we set $f(x) \equiv 1$ and $g(x) \equiv 0$ on a unit square $\Omega = [0, 1] \times [0, 1]$. Since \cite{li2020fourier} uses a Gaussian-derived permeability field, which makes the inverse problem easy to solve using traditional methods, we use a more complex permeability dataset from \cite{seabra2026integrating}, consisting of realistic channelised fields (see Figure~\ref{fig:darcy-samples} for samples of log-permeability fields from this dataset, alongside corresponding pressure fields). All samples have resolution $64 \times 64$.

\paragraph{Inverse problem set up.}
For $y$, we use random point observations of the pressure field, that is, we sample $M=256$ random points $\{x_m\}_{m=1}^M$ from our square domain $\Omega$ and take $y \in \mathbb{R}^M$, where
\begin{align}
    y_m = u(x_m) + \varepsilon_m, \quad \varepsilon_m \stackrel{\text{i.i.d.}}{\sim} \mathcal{N}(0, \sigma_y^2 I), \quad m = 1, \ldots, M.
\end{align}
For the observation noise, we take $\sigma_y = \text{\texttt{1e-3}}$.

\paragraph{Adjoint model and gradients.}
Since the LHS of \eqref{eq:darcy-pde} is given by a self-adjoint operator, we can deduce the adjoint model easily: For any loss functional $J[u]$, the adjoint model of \eqref{eq:darcy-pde} reads
\begin{align}\label{eq:darcy-adjoint}
    -\nabla \cdot \big(e^{\kappa(x)} \nabla A(x)\big)
    = \frac{\delta J}{\delta u}(x), \quad x \in \Omega,
    \qquad
    A(x) = 0, \quad x \in \partial\Omega.
\end{align}

In particular, choosing $J$ to be the data misfit $J[u] = \frac{1}{2\sigma_y^2} \sum_{m=1}^M \|y_m - u(x_m)\|^2$, we get
\begin{align}\label{eq:darcy-adjoint-concrete}
    &-\nabla \cdot \big(e^{\kappa(x)} \nabla A(x)\big)
    = \sum_{m=1}^M \frac{u(x_n) - y_n}{\sigma_y^2}\, \delta(x - x_n), \quad x \in \Omega, \\
    &A(x) = 0, \quad x \in \partial\Omega.
\end{align}

The gradient $\delta J / \delta \kappa = (\delta J / \delta u)(\delta u / \delta \kappa)$ can be computed as:
\begin{equation}
    \frac{\delta J}{\delta \kappa} = - e^{\kappa(x)} \nabla u(x) \cdot \nabla A(x).
\end{equation}

We use central difference scheme on a regular $64 \times 64$ grid to solve the forward model (\ref{eq:darcy-pde}) and the adjoint (\ref{eq:darcy-adjoint-concrete}) numerically.

\paragraph{Generative prior.} For the generative model, we use a U-Net backbone with channels $(32, 64, 128, 256)$ and self-attention layers in and around the bottleneck, to model the flow matching velocity $b_\theta(t, x)$. This is trained on the log-permeability data from \cite{seabra2026integrating} using the conditional flow matching loss (\ref{eq:fm-objective}), with linear interpolant coefficients $\alpha_t = 1-t$, $\beta_t = t$.

\paragraph{Baseline and method details.}
The hyperparameters of the baselines were tuned on a single validation example using Bayesian optimisation to minimise CRPS and tested on ten examples unseen during training of the flow matching model or validation. Diffusion waltz was hand-tuned on this validation example using short runs of 20 MCMC steps. The final hyperparameters of the baselines are displayed in Table~\ref{tab:darcy-hyperparams} and for diffusion waltz in Table~\ref{tab:darcy-dw-hyperparams}. For each method (excluding LM, which is an optimiser), we use 128 samples to compute the metrics. For diffusion waltz, similar to PnP-DM and Blade, we run $128$ chains in parallel and compute the metrics using samples at the final step. The timings of the methods are shown in Table~\ref{tab:darcy-timings}. In contrast to Navier-Stokes, Blade (and related methods DAPS and PnP-DM) runs much faster than DW. This is due to the hyperparameters learned during the validation step yielding low annealing and Langevin steps, giving conservative, prior reverting results. DW-AdCN is slower here because each step builds the full observation Jacobian for every chain, using a serial CPU solver looped over all $128$ chains. Since the chains do not interact, this cost is embarrassingly parallel and could be cut by distributing the chains across CPU cores or nodes.


\begin{table}[H]
\centering
\begin{minipage}{0.64\textwidth}
\centering
\resizebox{\textwidth}{!}{%
\begin{tabular}{lc@{\hspace{2em}}lc}
\toprule
\textbf{Methods/Parameters} & \textbf{Value} & \textbf{Methods/Parameters} & \textbf{Value} \\
\midrule
\textbf{DPS} & & \textbf{DAPS} & \\
Num. steps                     & 1000   & Annealing steps & 15 \\
Guidance strength $\zeta$      & 24,000 & Langevin steps  & 12 \\
                               &        & ODE steps       & 25 \\
                               &        & Learning rate   & \texttt{1e-4} \\
                               &        & Noise level $\tau$ & 0.25 \\
\midrule
\textbf{LM} & & \textbf{EKI} & \\
Max steps                      & 250   & Max steps      & 250 \\
Early stopping                 & \texttt{True}  & Early stopping & \texttt{True} \\
Tolerance                      & \texttt{1e-3} & Tolerance & \texttt{1e-3} \\
\midrule
\textbf{PnP-DM} & & \textbf{Blade} & \\
Annealing steps                & 10    & Annealing steps & 10 \\
Langevin steps                 & 10    & Langevin steps  & 13 \\
SDE steps               & 100   & ODE steps       & 25 \\
Learning rate                  & 0.006 & Guidance scale $\gamma$   & 165 \\
Noise level $\tau$             & 0.02  & Noise level $\tau$ & 0.056 \\
\midrule
\textbf{pCN-Langevin} & & \textbf{FK Steering (gradient) / TDS} & \\
Mat\'ern smoothness $\nu$      & 0.5   & Num. steps             & 99 \\
Mat\'ern lengthscale $\ell$    & 0.02  & Guidance scale $\zeta$ & \texttt{1.08e-3} \\
Initialise from MAP            & \texttt{True}  & Strategy               & \texttt{DIFFERENCE} \\
Initial proposal step          & \texttt{1e-3} & Resampling interval & 40 \\
Target acceptance rate         & 0.5   & & \\
Burn-in steps                  & 200   & & \\
Thinning                       & 10    & & \\
\bottomrule
\end{tabular}%
}
\caption{Hyperparameters used for each baseline method in the Darcy flow experiments. We use 100 samples for all methods (excluding LM, which is an optimisation method).}
\label{tab:darcy-hyperparams}
\end{minipage}
\hfill
\begin{minipage}{0.33\textwidth}
\centering
\resizebox{\textwidth}{!}{%
\begin{tabular}{lc}
\toprule
\textbf{Method} & \textbf{Mean time (s)} \\
\midrule
\multicolumn{2}{l}{\color{gray} Traditional} \\
LM                       & 30.6 \\
EKI*                     & 1811.0 \\
pCN-Langevin             & 170.5 \\
\midrule
\multicolumn{2}{l}{\color{gray} Plug-and-play} \\
DPS           & 11413.4 \\
DAPS                     & 2081.2 \\
PnP-DM                   & 1172.2 \\
Blade*                   & 327.6 \\
TDS                      & 1359.7 \\
\midrule
\multicolumn{2}{l}{\color{gray} Diffusion waltz (ours)} \\
DW-EKCN*                 & 2560.8 \\
DW-AdCN$^\S$             & 9889.5 \\
\bottomrule
\end{tabular}%
}
\caption{Mean wall-clock time to generate 100 posterior samples (except LM). * indicates methods that are derivative-free.}
\label{tab:darcy-timings}
\end{minipage}
\end{table}

\begin{table}[H]
\centering
\begin{tabular}{ll|ll}
\toprule
\multicolumn{2}{c|}{DW-EKCN} & \multicolumn{2}{c}{DW-AdCN} \\
\textbf{Parameter} & \textbf{Value} & \textbf{Parameter} & \textbf{Value} \\
\midrule
MCMC steps            & 250            
& MCMC steps          & 250 \\
Num chains            & 128            
& Num chains          & 128 \\
$t_{\text{init}}$              & 0.7          & $t_{\text{init}}$               & 0.8 \\
$h_{\text{init}}$               & 1.0         & $h_{\text{init}}$              & 1.0 \\
$\alpha^*$          & 0.3            & $\alpha^*$          & 0.3 \\
$\eta_n$                 & 0.3            
& $\eta_n$                 & $n^{-0.6}$    \\
$t_{\text{bounds}}$            & [0.05, 0.7]  & $t_{\text{bounds}}$            & [0.05, 0.8]    \\
$h_{\text{bounds}}$            & [0.01, 1.0]  & $h_{\text{bounds}}$            & [0.001, 1.0]    \\
\bottomrule
\end{tabular}
\caption{Hyperparameters used for DW-EKCN and DW-AdCN on the Darcy flow experiment.}
\label{tab:darcy-dw-hyperparams}
\end{table}

\newpage

\begin{figure}[H]
    \centering
    \includegraphics[width=1.0\textwidth]{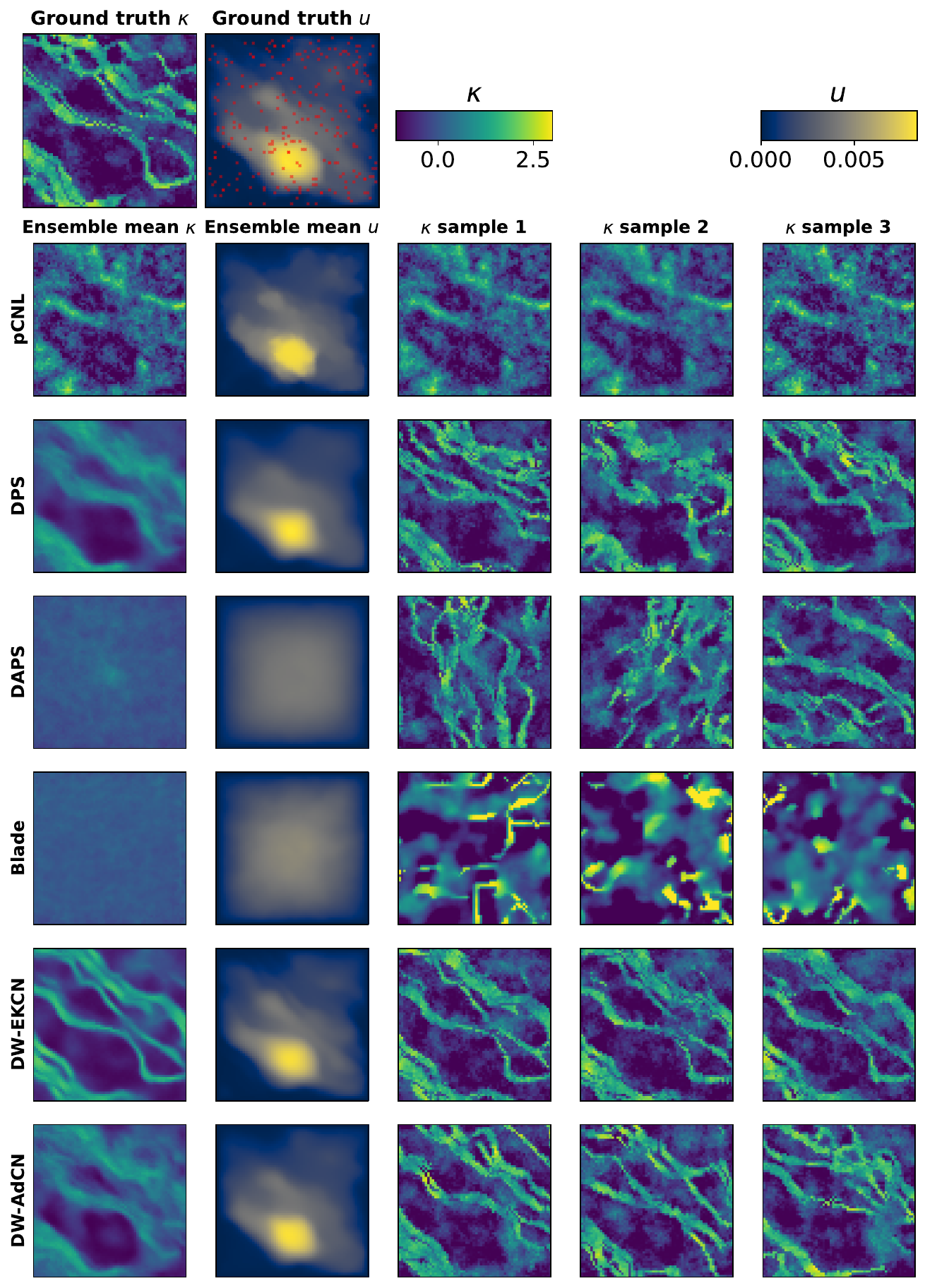}
    \caption{Result visualisations of diffusion waltz and baseline methods on the Darcy flow inversion problem. Traditional method such as pCN-Langevin, which use a Gaussian process prior, struggle due to prior mismatch; methods relying on Langevin sampling (DAPS, Blade) are unstable on this task, leading to conservative hyperparameters during tuning and therefore underconfident predictions. A well-tuned DPS is competitive here, however it is outperformed by the adjoint-based conditional noising waltz (DW-AdCN), producing better calibrated uncertainties. The gradient-free ensemble-Kalman waltz (DW-EKCN) produce plausible looking fields, however, is underdispersed, likely due to its inexactness.}
    \label{fig:darcy-comparisons}
\end{figure}

\newpage

\paragraph{Further comparisons with DPS.}
To further evaluate the improvements we observe with DW-AdCN over DPS (the most competitive baseline on this problem), we compared their results at a matched number of forward and adjoint solves in Table~\ref{tab:solves_comparison}. This shows that even after 200 forward/adjoint evaluations, DW-AdCN outperforms DPS at 2,000 forward/adjoint evaluations consistently (in wall clock times, this is $\sim$ 65 mins vs 190 mins).

\begin{table}[H]
    \centering
    \footnotesize
    \setlength{\tabcolsep}{3pt}
    \begin{tabular}{lcccccc}
    \toprule
    & \multicolumn{2}{c}{Rel $\ell_2$ $\downarrow$}
    & \multicolumn{2}{c}{CRPS $\downarrow$}
    & \multicolumn{2}{c}{SSR $\rightarrow 1$} \\
    \cmidrule(lr){2-3} \cmidrule(lr){4-5} \cmidrule(lr){6-7}
    \# solves
    & DW-AdCN & DPS & DW-AdCN & DPS & DW-AdCN & DPS \\
    \midrule
    100  & $0.817 \pm 0.040$ & diverged          & $0.423 \pm 0.029$ & diverged          & $1.032 \pm 0.069$ & diverged \\
    200  & $0.786 \pm 0.045$ & $0.871 \pm 0.045^\dagger$ & $0.401 \pm 0.031$ & $0.452 \pm 0.035^\dagger$ & $1.009 \pm 0.068$ & $1.009 \pm 0.140^\dagger$ \\
    600  & $0.766 \pm 0.050$ & $0.820 \pm 0.046$ & $0.387 \pm 0.034$ & $0.420 \pm 0.033$ & $0.996 \pm 0.069$ & $0.924 \pm 0.067$ \\
    1000 & $0.766 \pm 0.050$ & $0.813 \pm 0.045$ & $0.387 \pm 0.034$ & $0.416 \pm 0.033$ & $1.001 \pm 0.069$ & $0.927 \pm 0.065$ \\
    2000 & $0.766 \pm 0.050$ & $0.811 \pm 0.045$ & $0.387 \pm 0.034$ & $0.415 \pm 0.033$ & $1.001 \pm 0.069$ & $0.925 \pm 0.065$ \\
    \bottomrule
    \end{tabular}
    \caption{DW-AdCN vs.\ DPS as a function of the number of forward/adjoint solves on the Darcy inverse problem, reported as mean $\pm$ standard deviation over ten test examples with 128 samples.
    ``diverged'' means DPS produced non-finite samples or the solver failed on every example.
    $^\dagger$DPS diverged on two of the ten examples; mean $\pm$ standard deviation over the remaining eight.}
    \label{tab:solves_comparison}
\end{table}

\subsection{3D inverse design.}\label{app:3d-inv-design}
In this experiment, we consider a 3D inverse design task of generating jet engine bracket designs with a target physical property. For the generative backbone, we use TRELLIS.2 \citep{xiang2026native}, an open-source, open-weight frontier model for 3D generative tasks. We fine-tune TRELLIS.2 with LoRA \citep{hu2021lora} on the SimJEB dataset \citep{whalen2021simjeb}, consisting of diverse jet engine bracket designs. We fine tune conditionally with independent CFG dropout against mass and ``category" labels from the original dataset.

A challenge with TRELLIS.2 is that geometry generation operates in multiple stages:
\begin{itemize}
    \item In the first stage, 3D latents $z_0$ are generated using a flow matching prior $p_\theta(z_0)$ that get decoded to a \emph{sparse structure (SS)}: a 3D voxel grid where only voxels intersecting the surface are active, determining the structure of the geometry to be generated. As only active voxels are stored, these discrete encodings vary in shape depending on occupancy.
    \item In the second stage, a second flow matching model is used to generate the {\em structured latents (SLat)} $x_0 \sim p_\theta(x_0 \mid z_0)$, which is a set of vectors that live on the active voxels determined by the SS, generated in the first stage.
    \item Finally, the SLats are decoded to an \emph{O-voxel representation}, which can be be converted to a mesh with various attributes of interest, such as colour, texture and opacity (here, we are only interested in generating the mesh itself).
\end{itemize}

Without loss of generality, we may identify the generated mesh with its corresponding SLat $x_0$, as the process of decoding to a mesh is deterministic. Thus, we slightly abuse notation and use $x_0$ to denote both the SLat and the generated mesh.

\paragraph{Mesh post-processing.}
TRELLIS.2 is able to generate meshes with fine-details and internal structures. However, to achieve this flexibility, guarantees on manifoldness were deliberately relaxed, preventing immediate computation of basic geometric quantities such as volume (and consequently, mass), or use in simulation. We therefore postprocess raw TRELLIS.2 outputs by converting to an unsigned distance field and extracting a manifold surface via dual contouring, a common approach in data preprocessing for geometry model training.


In general, our post-processing method is stochastic, thus we may think about this step as generating $\tilde{x}_0 \sim p(\tilde{x}_0 \mid x_0)$, where $\tilde{x}_0$ is the post-processed mesh and $x_0$ is the SLat/original mesh. However, to simplify discussions, we will still use $x_0$ to denote our post-processed mesh. Thus, in our following discussions, $x_0 \sim p_\theta(x_0 \mid z_0)$, in reality means sampling $\tilde{x}_0 \sim \int p(\tilde{x}_0 \mid x_0) p_\theta(x_0 \mid z_0) \diff x_0$.

\paragraph{Inverse problem set-up}
We formulate our inverse design problem as an inverse problem $p(x_0 \mid y) \propto \mathcal{N}(y \mid \mathcal{A}(x_0), \sigma_y^2I)p_0(x_0)$, where $y = 0.3$kg is our target mass, $\sigma_y = 0.01$kg is the tolerance, and $\mathcal{A}(x_0)$ computes the mass of our mesh $x_0$. $p_0(x_0)$ is the distribution of the jet engine bracket designs from the ``beam" category, which we approximate using our aforementioned LoRA fine-tuned TRELLIS.2 model conditioned on this class without CFG rescaling. We note that diffusion waltz does not apply directly to this setting as $x_0$ is generated in two-stages using TRELLIS.2. However, there is a straightforward modification that adapts to this setting, which we describe next.

\paragraph{RWMH waltz for TRELLIS.2}
We now propose a slight extension of RWMH waltz that makes sampling from $p(x_0 \mid y)$ possible with TRELLIS.2's two-stage design. The crux is to construct an extended proposal $Q\big((x_0, z_0), (x_0', z_0')\big)$ such that it is reversible with respect to the joint prior $p_\theta(x_0, z_0) = p_\theta(x_0 \mid z_0) p_\theta(z_0)$. Thus, in this joint space, the MH acceptance ratio simplifies again, to a humble likelihood ratio
\begin{align}
    \frac{p(x_0', z_0' \mid y)Q\big((x_0', z_0'), (x_0, z_0)\big)}{p(x_0, z_0 \mid y)Q\big((x_0, z_0), (x_0', z_0')\big)} = \frac{p(y \mid x_0')\cancel{p_\theta(x_0', z_0')Q\big((x_0', z_0'), (x_0, z_0)\big)}}{p(y \mid x_0) \cancel{p_\theta(x_0, z_0) Q\big((x_0, z_0), (x_0', z_0')\big)}} = \frac{p(y \mid x_0')}{p(y \mid x_0)}.
\end{align}

The extended proposal $Q\big((x_0, z_0), (x_0', z_0')\big)$ that we use is constructed as follows (we note below that the prior $p_\theta(z_0)$ determining the SS is a flow matching model with linear interpolant schedules $\alpha_t = 1-t$, $\beta_t = t$):
\begin{enumerate}
    \item Add noise $z_t \sim (1-t) z_0 + t z_1$, where $z_1 \sim \mathcal{N}(0, I)$.
    \item Denoise $z_0' \sim p_\theta(z_0' \mid z_t)$.
    \item Sample $x_0' \sim p_\theta(x_0' \mid z_0')$.
\end{enumerate}
We can easily demonstrate that this kernel is reversible with respect to our joint prior $p_\theta(x_0', z_0')$: denoting by $q(z_0, z_0')$ the SDEdit-style transition kernel in steps 1-2, we have
\begin{align}
    p_\theta(x_0, z_0)Q\big((x_0, z_0), (x_0', z_0')\big) &= \Big(p_\theta(x_0 \mid z_0)p_\theta(z_0)\Big) \Big(p_\theta(x_0' \mid z_0') q(z_0, z_0')\Big) \\
    &= \Big(q(z_0, z_0') p_\theta(z_0)\Big) \Big(p_\theta(x_0' \mid z_0') p_\theta(x_0 \mid z_0)\Big) \\
    &= \Big(q(z_0', z_0) p_\theta(z_0')\Big) \Big(p_\theta(x_0' \mid z_0') p_\theta(x_0 \mid z_0)\Big) \\
    &= \Big( p_\theta(x_0' \mid z_0') p_\theta(z_0')\Big)\Big(p_\theta(x_0 \mid z_0)q(z_0', z_0)\Big) \\
    &= p_\theta(x_0', z_0')Q\big((x_0', z_0'), (x_0, z_0)\big),
\end{align}
where we used the reversibility of the SDEdit kernel $q(z_0, z_0')$ with respect to the prior $p_\theta(z_0)$ in the third line. Thus, reversibility holds and we may use this proposal alongside the MH acceptance probability $\min\{1, p(y \mid x_0')/p(y \mid x_0)\}$ to sample exactly from $p(x_0 \mid y)$.

\paragraph{Baselines.}
As this is a non-differentiable objective, we benchmark against EnKG \cite{zheng2024ensemble} and ESS-Flow \cite{kalaivanan2025ess}, as well as CFG \citep{ho2022classifier}, which is commonly used in inverse design problems. Both EnKG and ESS-Flow update a state over the SS latent $z_0$, assuming a deterministic map to the target $y$. However, our forward model $\mathcal{A}(x_0)$ is defined on the second stage latent $x_0$, which is sampled from the first via $x_0 \sim p(x_0 \mid z_0)$. We therefore compute $\hat{x}_0 = \mathbb{E}[x_0 \mid z_0]$ using Tweedie's formula to obtain the expected mass for a given $z_0$, motivated by the fact that volume is dominated by the frequency structure captured by $z_0$. This gives reasonable mass values but low quality geometry, so we resample $x_0$ for the final states $z_0$ to obtain high quality samples, at the cost of introducing noise. For hyperparameters, we swept the EnKG guidance strength $\zeta \in \{0.5, 1, 1.5, 2, 3\}$, the CFG guidance scale $\omega \in \{1.5, 2, 2.5, 5, 7.5\}$, and the RWMH waltz noise level $t_{\text{start}} \in \{0.8, 0.825, 0.85, 0.875, 0.9\}$. We observed that the low frequency structures captured by the TRELLIS.2 sparse structure flow model are determined early in the diffusion trajectory; at our selected level of $t_{\text{start}} = 0.875$, each proposal only changes about half as many voxels as an independent draw (Figure~\ref{fig:sparse-structure}).

\begin{table}[H]
\centering
\begin{minipage}[c]{0.54\textwidth}
\centering
\includegraphics[width=\linewidth]{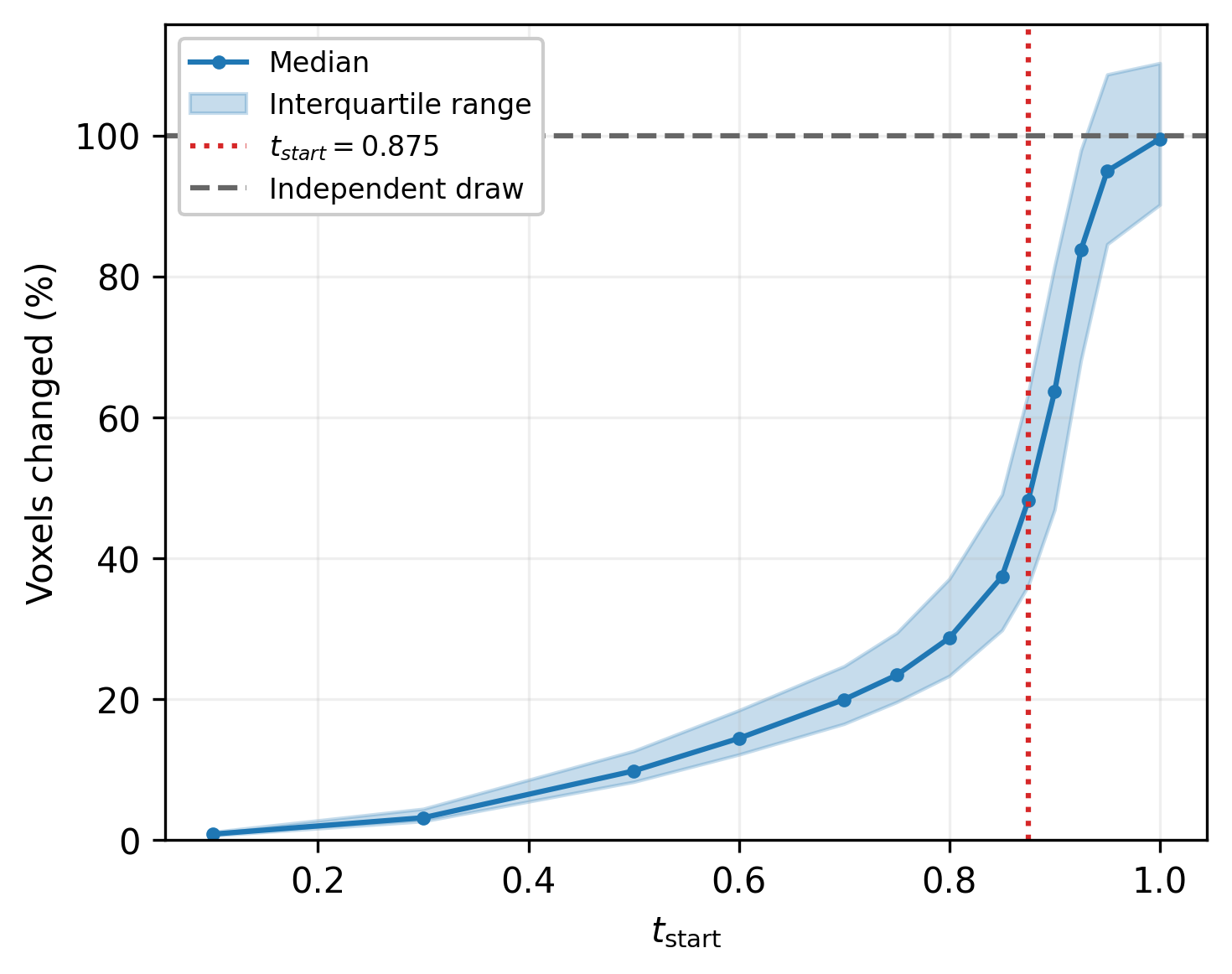}
\captionof{figure}{Voxels added or removed by one proposal as a percentage of an independent draw, against the waltz noise level $t_{\text{start}}$.}
\label{fig:sparse-structure}
\end{minipage}%
\hfill
\begin{minipage}[c]{0.42\textwidth}
\centering
\resizebox{0.8\textwidth}{!}{%
\begin{tabular}{lc}
\toprule
\textbf{Method/Parameter} & \textbf{Value} \\
\midrule
\textbf{Rejection Sampling} & \\
Proposals & 10,000 \\
\midrule
\textbf{CFG} & \\
Samples & 500 \\
Guidance scale $w$ & 2.5 \\
\midrule
\textbf{EnKG} & \\
Ensemble size & 21 \\
Num samples & 10 \\
Update $t_{min}$, $t_{max}$ & {0.05, 0.8} \\
Guidance strength $\zeta$ & 2 \\
\midrule
\textbf{ESS-Flow} & \\
Max $\mathcal{A}(x_0)$ evaluations & 250 \\
Num chains & 96 \\
Max shrinks & 12 \\
\midrule
\textbf{DW-RWMH} & \\
MCMC steps & 250 \\
Num chains & 96 \\
$t_{start}$ & 0.875 \\
\bottomrule
\end{tabular}%
}
\caption{Hyperparameters used in the 3D inverse design experiment.}
\label{tab:3did-hyperparams}
\end{minipage}
\end{table}



\end{document}